\documentclass[11pt]{article}
\PassOptionsToPackage{hyphens}{url}
\usepackage[preprint]{acl}
\usepackage{amsmath,amssymb}

\usepackage{newtxtext,newtxmath}
\usepackage[T1]{fontenc}
\usepackage{microtype}
\usepackage{graphicx}
\usepackage{booktabs}
\usepackage{array}
\usepackage{multirow}
\usepackage{xcolor}
\usepackage{colortbl}
\usepackage{url}
\usepackage{etoolbox}
\usepackage{placeins}
\usepackage{enumitem}
\usepackage{adjustbox}
\setlist{nosep,leftmargin=*}
\usepackage[skins,breakable]{tcolorbox}
\usepackage{stfloats}



\definecolor{posbg}{HTML}{EDF6F4}
\definecolor{negbg}{HTML}{FDF2F2}
\definecolor{refbg}{HTML}{F3F4F6}
\definecolor{passcol}{HTML}{0F766E}

\definecolor{boxtitle}{HTML}{2B4C7E}
\definecolor{boxback}{HTML}{F4F6F9}
\newtcolorbox{promptbox}[1]{enhanced,breakable,colback=boxback,colframe=boxtitle,
  coltitle=white,fonttitle=\bfseries\small,title={#1},boxrule=0.6pt,arc=1.5mm,
  left=4pt,right=4pt,top=3pt,bottom=3pt,fontupper=\small}
\newtcolorbox{promptboxsolid}[2][]{enhanced,colback=boxback,colframe=boxtitle,
  coltitle=white,fonttitle=\bfseries\small,title={#2},boxrule=0.6pt,arc=1.5mm,
  left=4pt,right=4pt,top=3pt,bottom=3pt,fontupper=\small,#1}

\newcommand{\codeid}[1]{{\small\nolinkurl{#1}}}
\newcommand{\Bstar}{\ensuremath{\mathrm{B}^*}}

\newcommand{\figtwo}{figures/fig2_cost_accuracy_plain.pdf}

\title{What Do Extra LLM Calls Buy? A Break-Even Analysis of\\
Voting, Discussion, and Cascades in Financial Numerical QA}

\author{Haoxuan Zhu\textsuperscript{1} \quad Guofeng He\textsuperscript{1} \quad
Ruolin Peng\textsuperscript{2} \quad Ziyue Tang\textsuperscript{2} \\
\bfseries Xuan Zhang\textsuperscript{3} \quad Yi Chang\textsuperscript{3} \quad
Zhenkun Zhou\textsuperscript{1,*} \\[2pt]
\normalfont \textsuperscript{1}School of Artificial Intelligence \quad
\textsuperscript{2}School of Economics \\
\normalfont \textsuperscript{3}School of Management and Engineering \\
\normalfont Capital University of Economics and Business, Beijing, China \\[2pt]
\normalfont \textsuperscript{*}Corresponding author: \href{mailto:zhenkun@cueb.edu.cn}{\nolinkurl{zhenkun@cueb.edu.cn}}}

\hypersetup{
  pdftitle={What Do Extra LLM Calls Buy? A Break-Even Analysis of Voting, Discussion, and Cascades in Financial Numerical QA},
  pdfauthor={Haoxuan Zhu, Guofeng He, Ruolin Peng, Ziyue Tang, Xuan Zhang, Yi Chang, Zhenkun Zhou}
}

\begin{document}
\maketitle
\begin{abstract}
Voting, multi-agent discussion, and cheap-first cascades trade API cost for accuracy in large language model (LLM)
applications. Prior comparisons count calls or tokens, or price errors only for model and cascade choice, yet a
deployment pays both for API calls and for fixing remaining errors. We price both in US dollars on financial
numerical question answering. Five LLMs answer 1,047 FinQA and 695 TAT-QA questions with single calls,
three-sample voting, and two-round discussion, and we test agreement-gated cascades frozen on FinQA dev.
Extra calls mainly help break ties: tie-fallback voting stays within about 1.0 point of its first
draw, and discussion fixes wrong majorities on at most 1.6\% of questions. Among questions with at least
two valid wrong draws, 63.5--100\% yield a majority for the same wrong answer.
On FinQA, all three prespecified cascades capped at 30\% of baseline cost fail the
non-inferiority test with a 3-point margin under the primary and post-hoc scorers. Two pass a sensitivity check
based on FinQA's execution metric. At \$0.56 per error, one percentage point of accuracy is worth about five
times the API savings of each cascade. For GLM plurality and discussion, FinQA break-even gains
(0.14--0.65 points) are smaller than the estimated minimum detectable effects across both datasets (2.1--2.8 points).
\end{abstract}

\section{Introduction}

\begin{figure*}[t]
  \centering
  \includegraphics[width=\textwidth]{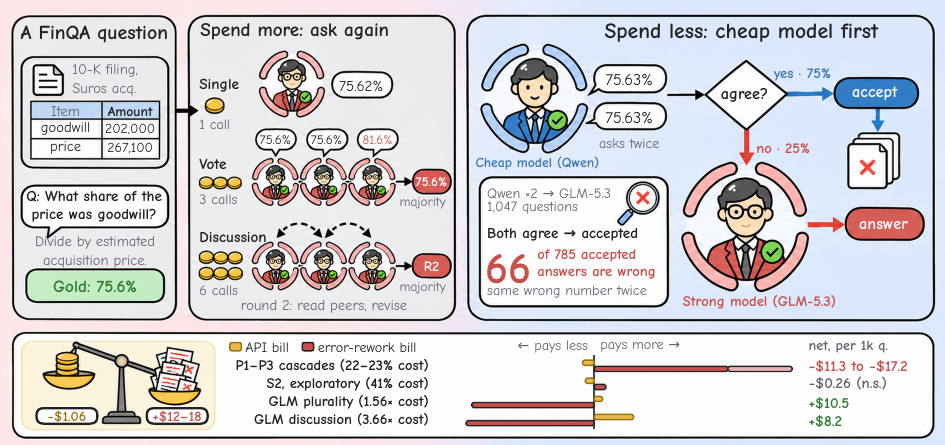}
  \caption{Left and middle: FinQA dev item \codeid{HOLX/2007/page_129.pdf-2} asks what share of the Suros purchase price was goodwill
  (reference: 202,000/267,100); GLM's vote samples were 75.6\%, 75.6\%, and 81.6\%, the last using the initial 248,100 price.
  Right: exploratory cascade S2 for this item; on the main split, Qwen's two samples agree on 785 items, 66 of them wrong.
  Bottom: change in API spend and error-rework cost per 1,000 questions vs.\ GLM single (post-hoc L2, \$0.56/error,
  Section~\ref{sec:netvalue}). The balance shows P1--P3. S2 has a zero-crossing net-value interval. The GLM voting and discussion estimates are sensitive to scoring and remain uncertain under the two-sided audit.}
  \label{fig:overview}
\end{figure*}

A common way to improve LLM accuracy is to ask more than once.
Self-consistency samples several answers and takes the majority \citep{wang2023selfconsistency,li2024moreagents};
multi-agent debate has instances critique each other's answers over rounds \citep{du2024debate,chen2024reconcile}.
Both multiply the bill. A cascade instead starts with a cheap model and escalates only when the cheap answer looks
unreliable \citep{chen2024frugalgpt,yue2024mot}.
Equal-budget studies question whether debate beats voting \citep{smit2024mad,zhang2025stopovervaluing,wang2024rethinking},
with budgets counted in samples or tokens. Economic evaluation on MATH prices errors in dollars and finds that a strong
single model often beats cascades once a mistake costs as little as \$0.10, but it does not cover voting or discussion
\citep{zellinger2025economic}. Agreement is also a weak correctness signal: samples repeat the same wrong
answer within a model \citep{tan2025consistent,kim2026agreement} and across models \citep{kim2025correlated}, and on FinQA
15--23\% of answers on which eight resamples agree are wrong \citep{wang2026confidently}.

A deployment pays twice: for API calls and for fixing errors. We price both on financial numerical QA (FinQA, \citealt{chen2021finqa}; TAT-QA, \citealt{zhu2021tatqa}), where
answers are numbers with a measurable rework cost. Five LLMs from five providers (input prices spanning $17\times$)
answer 1,047 FinQA test items once, via three-sample voting, or via two-round discussion (Figure~\ref{fig:overview});
we evaluate 160 agreement-gated cascades, select five on dev before the main test-set cascade analysis, and transfer the same protocol
and frozen rules to 695 TAT-QA arithmetic items.

Pricing both API spend and remaining errors reveals a shared-error ceiling paired with asymmetric economics.
\textbf{Extra calls mainly break ties.} Tie-fallback voting stays within 0.7 pt of the matched first draw on FinQA
(1.0 pt on TAT-QA); GLM's voting gain comes from how ties and invalid draws are aggregated (strict 84.7\%, tie fallback 89.8\%, plurality 90.5\%). Discussion flips wrong majorities on $\le 1.6\%$ of items and gains mainly by resolving round-1 ties.
\textbf{Error stakes break symmetry between spending less and spending more.} On FinQA, all three prespecified
30\%-cap cascades fail the $-3$-point non-inferiority test under both the prespecified and post-hoc scorers.
Under post-hoc scoring at our base rework stakes (\$0.56/error), these cascades lose \$11--\$17 per 1,000 questions,
while a 50\%-cap exploratory cascade saves only \$0.81 in API spend per 1,000 questions (worth 0.14 accuracy points).
Under post-hoc scoring, plurality voting---which also recovers invalid or empty draws---and discussion on GLM gain
2.0--2.1 pt over standalone GLM, but a blind two-sided audit of 240 test items does not confirm these gains.
On TAT-QA, a 1-point cheap--strong gap lets the frozen cascades hold accuracy, though the three primary cascades exceed 30\%
of GLM's halved cost and the shared-error ceiling remains.

Our contributions are:
(1) A USD-denominated comparison of voting, discussion, and cascades under one protocol across five models on 1,047 FinQA
and 695 TAT-QA items, extending error-cost accounting \citep{zellinger2025economic} from model and cascade choice to
peer consensus.
(2) A break-even analysis showing that one FinQA accuracy point equals nearly 7$\times$ the API savings of the 50\%-cap
cascade at base stakes, and that economic break-even margins for GLM plurality and discussion on FinQA ($0.14$--$0.65$ pt) are far smaller than benchmark minimum
detectable effects (MDEs, $2.1$--$2.8$ pt), so the differences that decide deployment cost fall below what these test sets resolve.
(3) Evidence that repeated wrong answers \citep{kim2025correlated,tan2025consistent} extend to free-form financial numbers
across providers, with reference-program replay attributing 323 of 836 testable errors to operand retrieval or to sign,
scale, and formula slips.

\section{Related Work}

\paragraph{Sampling and multi-agent collaboration.}
Self-consistency takes majority votes over sampled paths \citep{wang2023selfconsistency,li2024moreagents};
Adaptive-Consistency and ESC stop on agreement \citep{aggarwal2023adaptive,li2024esc}.
\citet{chen2024compound} model non-monotonic vote scaling via difficulty heterogeneity, and
\citet{snell2025testtime} map test-time compute versus scale limits without verifiers.
Multi-agent debate critiques peers over rounds \citep{du2024debate,chen2024reconcile}, yet under equal budgets often
fails to beat self-consistency \citep{smit2024mad,zhang2025stopovervaluing,wang2024rethinking}, and intrinsic revision
rarely fixes reasoning errors \citep{huang2024selfcorrect}.
We add logged USD costs (cached and uncached) and round-level transitions.

\paragraph{Consistent but wrong.}
Self-consistent errors persist with scale and evade common detectors
\citep{tan2025consistent}; no rule that reads only the answer distribution can always separate right from wrong majorities
\citep{kim2026agreement}; and errors correlate across hundreds of models and providers \citep{kim2025correlated}.
\citet{wang2026confidently} probes hidden states to flag such errors on FinQA and TAT-QA. We price this failure under voting, discussion, and cascades.

\paragraph{Model cascades and routing.}
FrugalGPT learns cascade scores \citep{chen2024frugalgpt}; cascades also use token uncertainty, self-verification, or
agreement \citep{gupta2024cascades,aggarwal2024automix,yue2024mot}. RouteLLM and EquiRouter select models before
generation \citep{ong2025routellm,lai2026equirouter}; \citet{dekoninck2025unified} unify routing and cascading.
We extend dollar-denominated evaluation to voting and discussion \citep{kapoor2025agents,zellinger2025economic}.

\paragraph{Financial numerical QA.}
FinQA and TAT-QA pair tables with text for arithmetic QA \citep{chen2021finqa,zhu2021tatqa,srivastava2024financial}.
Prior work uses program-of-thought prompting and critic agents \citep{chen2023pot,finder2025,fatemi2024finqaagents}.
FinMAN cascades reasoning stages, MoCA-Agent verifies programs, and BudgetVerify allocates verification
\citep{liu2025finman,abdallah2026moca,jenq2026budgetverify}. We replay reference programs to trace operand errors.

\section{Experimental Setup}
\label{sec:setup}

\subsection{Data}
FinQA dev (883 questions) is used to choose the baseline and cascade rules.
The FinQA test set has 1,147 questions.
We exclude 100 test items inspected during piloting before freezing. The remaining 1,047 form the \emph{main split}.
For cross-dataset transfer, we evaluate all 699 arithmetic test questions of TAT-QA (MIT license), focusing on the 695
questions complete across all five models and three methods (App.~\ref{app:tatqa}).

\subsection{Models}
We use five models from five providers: qwen3.8-flash (Qwen), deepseek-flash (DeepSeek), glm-5.3 (GLM),
kimi-k3.1-pro (Kimi) and gpt-6.1-sol (GPT), ordered by input price; all calls were made in November 2026.
Each model runs at its minimum API reasoning setting, fixed across Single, Vote, and Discussion.
Qwen and DeepSeek disable thinking (temperature 0 single, 0.7 vote/discussion; 512-token cap), whereas GLM, Kimi
(4,096-token cap), and GPT (1,024-token cap) require low reasoning effort (provider-default/1.0 temperature). Truncated
answers count as empty (App.~\ref{app:settings}, Table~\ref{tab:prices}).

\subsection{Methods}
All methods share one prompt and one JSON output format: the final number and an object of the operands the model
says it used (App.~\ref{app:prompts}).
\begin{itemize}
  \item \textbf{Single}: one call.
  \item \textbf{Vote}: three independent calls; the answer is the strict majority after number normalization. On FinQA,
  \begin{equation}
  \hat y_{\mathrm{vote}}=\begin{cases} y & \text{if } |\{k\le 3:\ y_k\equiv y\}|\ge 2,\\ \varnothing & \text{otherwise,}\end{cases}
  \label{eq:vote}
  \end{equation}
  where $\equiv$ means exact equality of normalized FinQA answers. TAT-QA groups normalized answers by agreement with the earliest cluster member using its numerical tolerance (App.~\ref{app:tatqa}). Post-hoc voting variants handle ties and invalid draws separately (App.~\ref{app:review-sensitivity}).
  If no two valid answers agree, the question has no answer ($\varnothing$).
  \item \textbf{Discussion}: three agents answer independently; each then reads the three first-round answers and
  operands, recomputes, and answers again.
  Round 2 is aggregated by the same majority rule and falls back to round 1 whenever round 2 has no valid majority (Eq.~(\ref{eq:discuss}), App.~\ref{app:formal}).
\end{itemize}

\subsection{Scoring and Cost}
L0 (0.5\% relative tolerance, 0.01 near zero, percent/unit matching) is the sole prespecified
\emph{confirmatory scorer}. We also report \emph{post-hoc L2} to account for FinQA gold errors and format
variation. L2 combines an independent two-annotator audit of 200 main-split items (183 where all five models agreed
against L0 and 17 other L0-wrong items with multi-model agreement, $196/200$ agreement, Cohen's
$\kappa=0.961$) with a uniform rule for unrounded outputs, percent conversions, and unit scales.
L2 raises GLM single from 64.66\% to 88.54\% (+250 items: +175 from the audit, then +75 from the format rule);
Table~\ref{tab:adjudication} traces L0, L1 (audit only), and L2.

For question set $Q$ and method $m$, $\mathrm{Acc}(m)=|Q|^{-1}\sum_{i\in Q} I_{m,i}$ and mean cost
$\bar c(m)=|Q|^{-1}\sum_{i\in Q} c_{m,i}$ use API costs $c_{m,i}$ computed from the logged tokens for calls in $\mathcal{C}_{m,i}$
(App.~\ref{app:formal}, Eq.~(\ref{eq:acc-cost})) in USD (6.6929 CNY/USD).

\section{Cascade Design and Test}
\label{sec:cascade}

\paragraph{Rule family.}
A cascade is a chain of two or three models $(m_1,\dots,m_L)$ in increasing order of input price.
Every level except the last answers several times and checks one signal $s_\ell\in\{0,1\}$; if $s_\ell=1$, its answer
is kept, otherwise the question escalates.
Let $y_1, y_2, y_3$ be the three independent vote samples at that level and $O_k$ the $k$-th reported numeric operand multiset:
\begin{equation}
\medmuskip=2mu\thinmuskip=1.5mu
\begin{gathered}
s_{A2}=\mathbf{1}[y_1\equiv y_2],\; s_{A3}=\mathbf{1}[\text{all pairs agree}],\\
s_{M3}=\mathbf{1}[\exists k\neq l:\,y_k\equiv y_l],\\
s_{O3}=s_{A3}\mathbf{1}[O_1=O_2=O_3],
\end{gathered}
\label{eq:signals}
\end{equation}
M3 keeps the majority answer. An invalid answer among the two draws for A2 or three draws for A3, M3, and O3 forces escalation.
The last level gives a single answer or a vote ($20$ chains $\times$ $4$ signals $\times$ $2$ final methods $=160$ rules).
For each question, the cascade stops at $\ell^*=\min\{\ell:\ s_\ell=1\}$ (or $L$ if none passes), outputs
$\hat y=\hat y_{m_{\ell^*}}$, and incurs cost $c_{\mathrm{casc}}=\sum_{\ell\le\ell^*} c_{m_\ell}$.
Because every level reuses logged calls, all rules are evaluated offline.

\paragraph{Baseline and rule selection.}
Discussion was not run on dev (Table~\ref{tab:dev}), so dev selection covers single and vote methods only.
The baseline \Bstar{} is the most accurate fixed method on dev, GLM single (566/883, 64.10\%).
For the \emph{primary test}, we keep agreement-gated rules with dev cost $\le 30\%$ of \Bstar{} (9 of 160) and pick the top
three in accuracy (P1--P3). Two \emph{secondary tests} pick one rule each on dev: S1 is the most accurate rule cheaper than
Kimi single (tested for accuracy superiority over \Bstar{}), and exploratory S2 is the most accurate under 50\% of \Bstar{}'s cost (tested for
non-inferiority, App.~\ref{app:prior}). These secondary tests form a separate family.

\paragraph{Test.}
We test non-inferiority $H_0:\ \mathrm{Acc}(r)-\mathrm{Acc}(\mathrm{B}^*)\le-\delta$ with $\delta=3$ pt \citep{wellek2010equivalence}
and cost cap $\bar c(r)\le\kappa\,\bar c(\mathrm{B}^*)$ ($\kappa=0.3$ for P1--P3, $\kappa=0.5$ for exploratory S2; for S1, $\delta=0$ and cap is
Kimi single; App.~\ref{app:formal}, Eq.~(\ref{eq:noninf})).
We use a one-sided paired bootstrap with 20,000 resamples \citep{efron1993bootstrap} and within-family Holm
adjustment at $\alpha = 0.05$ \citep{holm1979simple}; a rule passes when it meets both the accuracy criterion and the point-estimate cost cap.
The rules and \Bstar{} are frozen on dev before the main test-set cascade analysis (Apps.~\ref{app:freeze}--\ref{app:prior}).

\section{Results}

\begin{figure*}[t]
  \centering
  \includegraphics[width=\textwidth]{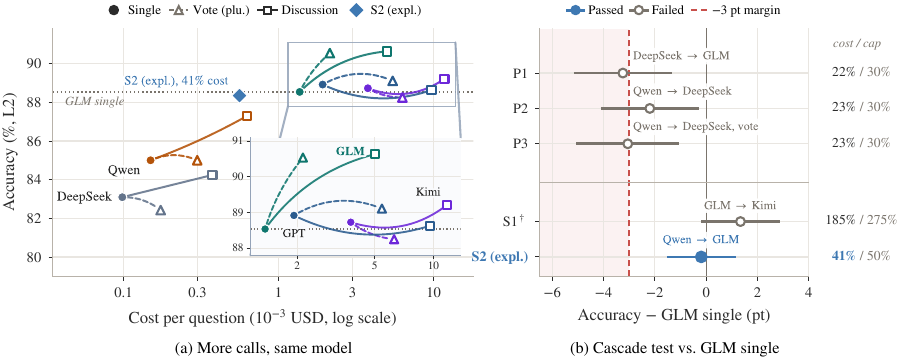}
  \caption{Cost and accuracy on the 1,047-question main split under post-hoc L2.
  (a) Each dot is a model's single answer; lines go to three-sample plurality voting (dashed, triangle) and
  Eq.~(\ref{eq:discuss}) two-round discussion (solid, square). The dotted line marks GLM single (88.5\%). The blue diamond is
  exploratory cascade S2 at 41\% of GLM single's cost; the oracle (95.8\%) is above the axis.
  (b) L2 accuracy difference of each cascade rule from GLM single with paired-bootstrap 95\% intervals. The right column
  gives each rule's cost relative to GLM single and its cost cap; all rules meet their cap under cached billing. Primary rules P1--P3
  fail the $-3$-point non-inferiority test; exploratory S2 passes under both L0 and L2. $^\dagger$S1 is tested for superiority and
  fails. Pass/fail decisions use one-sided Holm-adjusted $p$-values (Table~\ref{tab:routes}).}
  \label{fig:cost-accuracy}
\end{figure*}

\begin{table}[t]
\centering\footnotesize
\setlength{\tabcolsep}{2.8pt}
\begin{adjustbox}{max width=\linewidth}
\begin{tabular}{llrrrrrr}
\toprule
Model & Method & Correct & Acc. (\%) & Tie fb.$^\dagger$ & Plu.$^\ddagger$ & Cost & $\times$single \\
\midrule
Qwen & Single & 890 & 85.00 & -- & -- & 0.15 & 1.00$\times$ \\
 & Vote & 850 & 81.18 & 84.53 & 85.00 & 0.30 & 2.00$\times$ \\
 & Discussion & 914 & 87.30 & -- & -- & 0.63 & 4.19$\times$ \\
\midrule
DeepSeek & Single & 870 & 83.09 & -- & -- & 0.10 & 1.00$\times$ \\
 & Vote & 836 & 79.85 & 81.95 & 82.43 & 0.17 & 1.77$\times$ \\
 & Discussion & 882 & 84.24 & -- & -- & 0.37 & 3.80$\times$ \\
\midrule
\rowcolor{refbg}\textbf{GLM} & \textbf{Single} & \textbf{927} & \textbf{88.54} & -- & -- & \textbf{1.37} & \textbf{1.00$\times$} \\
 & Vote & 887 & 84.72 & 89.78 & 90.54 & 2.14 & 1.56$\times$ \\
 & Discussion & 949 & 90.64 & -- & -- & 5.00 & 3.66$\times$ \\
\midrule
Kimi & Single & 929 & 88.73 & -- & -- & 3.76 & 1.00$\times$ \\
 & Vote & 918 & 87.68 & 87.77 & 88.25 & 6.29 & 1.67$\times$ \\
 & Discussion & 934 & 89.21 & -- & -- & 11.69 & 3.10$\times$ \\
\midrule
GPT & Single & 931 & 88.92 & -- & -- & 1.92 & 1.00$\times$ \\
 & Vote & 930 & 88.83 & 88.83 & 89.11 & 5.44 & 2.83$\times$ \\
 & Discussion & 928 & 88.63 & -- & -- & 9.65 & 5.02$\times$ \\
\bottomrule
\end{tabular}
\end{adjustbox}
\caption{Fixed methods on the 1,047-question main split under post-hoc L2. Cost is mean per question in $10^{-3}$ USD at official list prices (6.6929 CNY/USD; total USD/CNY spend in Table~\ref{tab:cost}); the last column is cost relative to the same model's single answer. Bold row: the most accurate fixed method on dev (GLM single), used as baseline B$^*$. Discussion uses Eq.~(\ref{eq:discuss}) round-1 fallback on any non-majority round~2. $^\dagger$Tie fb.: three-way tie returns agent~1. $^\ddagger$Plu.: earliest valid leader even with $<3$ valid draws. Per-question oracle (cheapest correct fixed method for each question): 1,003/1,047 (95.80\%).}
\label{tab:fixed}
\end{table}

\subsection{Spending More Buys Repetition}
\label{sec:fixed}
\paragraph{Strict voting penalizes abstention; plurality recovers invalid/split draws.}
With three-way ties broken by the first draw (\emph{tie fallback}), voting shifts accuracy by only $-0.10$ to $+0.67$
points over the matched first sample across all five models (App.~\ref{app:review-sensitivity},
Table~\ref{tab:vote-sensitivity}). Strict majority abstains on ties and trails single answers by 0.10--3.82 points at
1.56--2.83$\times$ cost (Table~\ref{tab:fixed}). \emph{Plurality}---returning the earliest valid leader even with $<3$
valid draws---recovers invalid/split items (GLM: 84.72\% strict $\to$ 89.78\% tie-fb $\to$ 90.54\% plurality, $+2.01$ pt
over single and $+1.43$ pt over first draw at 1.56$\times$ cost); 5-model plurality reaches 90.93\% (952/1,047, $+2.39$ pt
at $5.34\times$ cost, \$7.30 vs.\ \$1.37 $\times 10^{-3}$/q).

\paragraph{Discussion adds at most 2.3 points for 3--5$\times$ cost.}
Discussion shifts accuracy by $-0.29$ to $+2.29$ pt (Qwen 87.30\%, DeepSeek
84.24\%, GLM 90.64\%, Kimi 89.21\%, GPT 88.63\%) at 3.10--5.02$\times$ cost (Table~\ref{tab:fixed},
Figure~\ref{fig:cost-accuracy}a); GLM discussion adds 2.10 pt at 3.66$\times$ cost, barely exceeding GLM plurality.

\paragraph{Model choice dominates method choice.}
Kimi single costs $38\times$ DeepSeek single (\$3.76 vs.\ \$0.10 $\times 10^{-3}$/q) for $+5.64$ pt (88.73\% vs.\ 83.09\%);
GLM single (88.54\%) is within 0.4 pt of Kimi (88.73\%) and GPT (88.92\%) at 36\% and 71\% of their respective costs. Single answers span 5.83 pt,
leaving 7.26 pt of oracle headroom (95.80\%, 1,003/1,047) above GLM single.

\subsection{Discussion Settles Ties, Not Errors}
\label{sec:discussion}
\begin{table}[t]
\centering\footnotesize
\setlength{\tabcolsep}{3.2pt}
\begin{adjustbox}{max width=\linewidth}
\begin{tabular}{lrrrrrrr}
\toprule
 & & \multicolumn{2}{c}{$\rightarrow$ correct} & \multicolumn{2}{c}{correct $\rightarrow$} & & \\
\cmidrule(lr){3-4}\cmidrule(lr){5-6}
Model & $n$ & W & $\varnothing$ & W & $\varnothing$ & $\varnothing\rightarrow$W & Net \\
\midrule
Qwen & 1,047 & 17 & 46 & 0 & 1 & 36 & +62 \\
DeepSeek & 1,047 & 15 & 34 & 2 & 0 & 30 & +47 \\
GLM & 1,047 & 12 & 64 & 2 & 4 & 8 & +70 \\
Kimi & 1,047 & 2 & 8 & 0 & 1 & 7 & +9 \\
GPT & 1,046 & 2 & 1 & 2 & 0 & 2 & +1 \\
\bottomrule
\end{tabular}
\end{adjustbox}
\caption{Round-1 to round-2 changes in discussion (FinQA main split, post-hoc L2). Each round is aggregated by majority on its own; W = wrong answer, $\varnothing$ = no valid majority. Net = round-2 correct minus round-1 correct (before Eq.~(\ref{eq:discuss}) fallback retains the C$\rightarrow\varnothing$ items). GPT has one question with a missing second round. Full $3\times3$ transitions are in Table~\ref{tab:transitions-full} (App.~\ref{app:full}).}
\label{tab:transitions}
\end{table}

Table~\ref{tab:transitions} aggregates each round independently. Wrong-to-correct flips are rare: 17, 15, 12, 2, and 2 of
1,047 items ($\le 1.6\%$). Gains come from resolving round-1 no-majority items (46 Qwen, 34 DeepSeek, 64 GLM), while round
2 also turns empty items wrong (36 Qwen, 30 DeepSeek) and breaks 1--6 correct majorities; round-1 fallback
retains C$\rightarrow\varnothing$ items (App.~\ref{app:full}). Reading peers breaks ties, not
wrong consensus \citep{huang2024selfcorrect}.

\subsection{Self-Agreement Flags Likely Errors}
\label{sec:signals}
\begin{table}[t]
\centering\footnotesize
\setlength{\tabcolsep}{2.4pt}
\begin{adjustbox}{max width=\linewidth}
\begin{tabular}{lrrrr}
\toprule
Model & A2 & A3 & M3 & O3 \\
\midrule
Qwen & \begin{tabular}[t]{@{}r@{}}+25.8 (75)\\[-1.5pt]\textcolor{black!60}{\scriptsize [19.9, 32.0]}\end{tabular} & \begin{tabular}[t]{@{}r@{}}+23.5 (66)\\[-1.5pt]\textcolor{black!60}{\scriptsize [18.5, 28.8]}\end{tabular} & \begin{tabular}[t]{@{}r@{}}+43.7 (90)\\[-1.5pt]\textcolor{black!60}{\scriptsize [34.0, 53.0]}\end{tabular} & \begin{tabular}[t]{@{}r@{}}+23.8 (62)\\[-1.5pt]\textcolor{black!60}{\scriptsize [19.0, 28.7]}\end{tabular} \\
\addlinespace[2.5pt]
DeepSeek & \begin{tabular}[t]{@{}r@{}}+24.3 (74)\\[-1.5pt]\textcolor{black!60}{\scriptsize [18.3, 30.5]}\end{tabular} & \begin{tabular}[t]{@{}r@{}}+18.9 (65)\\[-1.5pt]\textcolor{black!60}{\scriptsize [13.8, 24.2]}\end{tabular} & \begin{tabular}[t]{@{}r@{}}+55.8 (91)\\[-1.5pt]\textcolor{black!60}{\scriptsize [45.5, 64.6]}\end{tabular} & \begin{tabular}[t]{@{}r@{}}+18.1 (60)\\[-1.5pt]\textcolor{black!60}{\scriptsize [13.3, 23.0]}\end{tabular} \\
\addlinespace[2.5pt]
GLM & \begin{tabular}[t]{@{}r@{}}+7.1 (70)\\[-1.5pt]\textcolor{black!60}{\scriptsize [2.7, 11.9]}\end{tabular} & \begin{tabular}[t]{@{}r@{}}+8.6 (57)\\[-1.5pt]\textcolor{black!60}{\scriptsize [4.6, 12.8]}\end{tabular} & \begin{tabular}[t]{@{}r@{}}+15.5 (91)\\[-1.5pt]\textcolor{black!60}{\scriptsize [7.6, 25.1]}\end{tabular} & \begin{tabular}[t]{@{}r@{}}+9.7 (52)\\[-1.5pt]\textcolor{black!60}{\scriptsize [5.9, 13.7]}\end{tabular} \\
\addlinespace[2.5pt]
Kimi & \begin{tabular}[t]{@{}r@{}}+25.9 (86)\\[-1.5pt]\textcolor{black!60}{\scriptsize [18.5, 34.0]}\end{tabular} & \begin{tabular}[t]{@{}r@{}}+22.3 (82)\\[-1.5pt]\textcolor{black!60}{\scriptsize [15.9, 29.3]}\end{tabular} & \begin{tabular}[t]{@{}r@{}}+70.9 (96)\\[-1.5pt]\textcolor{black!60}{\scriptsize [55.7, 80.7]}\end{tabular} & \begin{tabular}[t]{@{}r@{}}+16.9 (73)\\[-1.5pt]\textcolor{black!60}{\scriptsize [11.9, 22.4]}\end{tabular} \\
\addlinespace[2.5pt]
GPT & \begin{tabular}[t]{@{}r@{}}+49.8 (94)\\[-1.5pt]\textcolor{black!60}{\scriptsize [37.4, 61.2]}\end{tabular} & \begin{tabular}[t]{@{}r@{}}+46.3 (93)\\[-1.5pt]\textcolor{black!60}{\scriptsize [34.7, 57.4]}\end{tabular} & \begin{tabular}[t]{@{}r@{}}+78.8 (97)\\[-1.5pt]\textcolor{black!60}{\scriptsize [63.1, 86.5]}\end{tabular} & \begin{tabular}[t]{@{}r@{}}+33.2 (89)\\[-1.5pt]\textcolor{black!60}{\scriptsize [24.4, 42.6]}\end{tabular} \\
\bottomrule
\end{tabular}
\end{adjustbox}
\caption{Consistency signals on the FinQA main split (post-hoc L2). Each cell: accuracy of an independent single answer when the signal passes minus when it fails (points), and in parentheses the share of questions where it passes (\%). Brackets: 95\% Newcombe score interval for the difference; every lower bound is above zero. Signals are computed from the model's own vote samples.}
\label{tab:signals}
\end{table}

Table~\ref{tab:signals} compares independent single-answer accuracy when each consistency signal passes versus fails.
All 20 model--signal pairs separate right from wrong under L2 (every Newcombe 95\% lower bound $>0$),
with gaps from $+7.1$ pt (GLM A2) to $+78.8$ pt (GPT M3). However, M3 passes on 89.8--96.9\% of items, leaving small
failing sets (32--107 items) and low escalation rates; A2 and O3 escalate more often.

\subsection{Spending Less Rarely Holds Accuracy}
\label{sec:cascade-results}
\begin{table*}[t]
\centering\footnotesize
\setlength{\tabcolsep}{4pt}
\begin{adjustbox}{max width=\linewidth}
\begin{tabular}{lllrlrlrrc}
\toprule
Rule & Chain & Signal & Acc. (\%) & $\Delta$ vs.\ B$^*$ (pt) [95\% CI] & Holm $p$ & Cost (\% of B$^*$) [95\% CI] & Cap & Esc.\ (\%) & Pass \\
\midrule
\multicolumn{10}{l}{\emph{L0 (prespecified scorer)}} \\
P1 & DeepSeek $\rightarrow$ GLM & M3 & 62.85 & $-$1.81 [$-$3.72, +0.10] & 0.335 & 22.3 [20.4, 24.2] & 30 & 8.9 & -- \\
P2 & Qwen $\rightarrow$ DeepSeek & M3 & 62.08 & $-$2.58 [$-$4.58, $-$0.57] & 0.679 & 22.7 [22.1, 23.2] & 30 & 10.2 & -- \\
P3 & Qwen $\rightarrow$ DeepSeek (vote) & M3 & 61.32 & $-$3.34 [$-$5.44, $-$1.24] & 0.679 & 23.2 [22.6, 23.8] & 30 & 10.2 & -- \\
S1$^\dagger$ & GLM $\rightarrow$ Kimi & M3 & 64.57 & $-$0.10 [$-$1.72, +1.53] & 0.563 & 185.0 [178.3, 191.8] & 275 & 9.4 & -- \\
\rowcolor{posbg}S2 (expl.) & Qwen $\rightarrow$ GLM & A2 & 63.51 & $-$1.15 [$-$2.67, +0.38] & 0.017 & 40.9 [38.1, 43.8] & 50 & 25.0 & \textcolor{passcol}{\checkmark} \\
\midrule
\multicolumn{10}{l}{\emph{Post-hoc L2}} \\
P1 & DeepSeek $\rightarrow$ GLM & M3 & 85.29 & $-$3.25 [$-$5.16, $-$1.34] & 1.000 & 22.3 [20.4, 24.2] & 30 & 8.9 & -- \\
P2 & Qwen $\rightarrow$ DeepSeek & M3 & 86.34 & $-$2.20 [$-$4.11, $-$0.29] & 0.604 & 22.7 [22.1, 23.2] & 30 & 10.2 & -- \\
P3 & Qwen $\rightarrow$ DeepSeek (vote) & M3 & 85.48 & $-$3.06 [$-$5.06, $-$1.05] & 1.000 & 23.2 [22.6, 23.8] & 30 & 10.2 & -- \\
S1$^\dagger$ & GLM $\rightarrow$ Kimi & M3 & 89.88 & +1.34 [$-$0.19, +2.87] & 0.050 & 185.0 [178.3, 191.8] & 275 & 9.4 & -- \\
\rowcolor{posbg}S2 (expl.) & Qwen $\rightarrow$ GLM & A2 & 88.35 & $-$0.19 [$-$1.53, +1.15] & $<$0.001 & 40.9 [38.1, 43.8] & 50 & 25.0 & \textcolor{passcol}{\checkmark} \\
\bottomrule
\end{tabular}
\end{adjustbox}
\caption{Cascade analysis on the 1,047-question main split under prespecified L0 (top) and post-hoc L2 (bottom, same rules). B$^*$ = GLM single (64.66\% under L0, 88.54\% under L2; \$1.37$\times10^{-3}$ / 9.15$\times10^{-3}$ CNY per question). Final stage is single unless marked (vote). Primary rules P1--P3 test $-3$-point non-inferiority under a 30\% cost cap; secondary rules form a separate family: $^\dagger$S1 tests superiority under the cost of Kimi single, exploratory S2 tests non-inferiority under a 50\% cap. Intervals: paired bootstrap, 20,000 resamples; $p$: one-sided, Holm-adjusted within each family ($1.000$ reflects Holm truncation at 1). Esc.\ = share of questions escalated to the second model.}
\label{tab:routes}
\end{table*}

\paragraph{Pre-registered 30\%-cap cascades fail; exploratory S2 holds at 41\% cost.}
Table~\ref{tab:routes} and Figure~\ref{fig:cost-accuracy}b compare the five selected rules with \Bstar{}
(GLM single: 64.66\% under L0, 88.54\% under L2). Under cached billing, P1--P3 meet the 30\% cap (22--23\%) yet fail the 3-point non-inferiority test under \emph{both} scorers: $-3.34$ to $-1.81$ pt under L0 (Holm $p \ge 0.335$) and $-3.25$ to $-2.20$ pt
under L2 ($p \ge 0.604$). P1 (DeepSeek$\to$GLM, M3) drops 3.25 pt ($[-5.16, -1.34]$) under L2 because M3
accepts $\sim$91\% of cheap answers. Exploratory S2 (Qwen$\to$GLM, A2) escalates 25.0\% at 40.9\% cost
and passes ($-1.15$ pt under L0, $p=0.017$; $-0.19$ pt under L2, $p<0.001$). S1 fails the L2 superiority test ($+1.34$ pt, $p=0.0502$).
Under FinQA's official execution-result comparison, P1 fails again while P2 and P3 pass (Table~\ref{tab:execution-ref}).

\paragraph{Accuracy-ordered cascades and feature routing.}
Excluding inverted Qwen$\to$DeepSeek chains via L2-accuracy dev ordering (App.~\ref{app:dev},
Table~\ref{tab:cascades-extended}A) leaves P1 best $\le 30\%$ cost, trails GLM single up to 70\% dev cap ($-0.38$ to
$-0.67$ pt), and yields strictly positive net-value CIs only above 100\% GLM cost.
A 1-call logistic router learns to escalate from a single cheap answer using question, table, and Qwen
operand-grounding features from FinQA dev. At 30.0\% cost, it escalates 17.9\% of items and reaches 88.92\% ($+0.38$ pt,
$[-1.24, +1.91]$), beating 3-call M3 cascades by 2.6--3.6 pt with zero-crossing net value
($+\$3.1$ per 1,000 questions, $[-\$6.0,+\$11.7]$, Table~\ref{tab:cascades-extended}B).

\subsection{Why Agreement Misses Errors}
\label{sec:headroom}
\paragraph{Error correlation and wrong-answer concentration.}
Letting $e_{m,i}=1-I_{m,i}$, cross-model single-answer error correlation under L2 is $\phi=0.45$--$0.57$ across
non-Kimi/GPT pairs and $\phi=0.75$ between Kimi and GPT (91 jointly wrong items; Table~\ref{tab:errors}), vs.\ $0.71$--$0.90$
under L0. Within-model vote correlation is higher still ($\phi_{\mathrm{within}}=0.640$--$0.942$ under L2).
Rather than scattering across unrelated numbers, wrong draws concentrate on identical errors (App.~\ref{app:formal},
Table~\ref{tab:wrong-concentration}): on FinQA items with $\ge 2$ valid wrong vote draws, models form a \emph{wrong majority}
on 63.5\% (Qwen) to 98.9\% (GPT) of items (76.2--100.0\% on TAT-QA), and across model pairs, 27.6--69.7\% of valid joint
single errors (52.4--82.9\% on TAT-QA) output the exact same wrong number.

\begin{figure}[t]
  \centering
  \includegraphics[width=0.95\columnwidth]{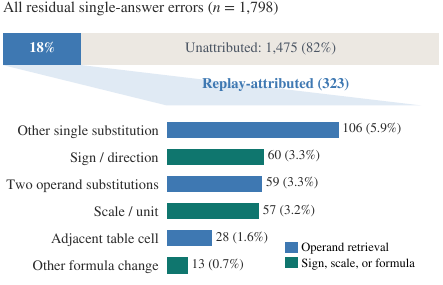}
  \caption{Replay evidence for 1,798 residual single-answer errors across five models (main split; percentages use all 1,798 errors). The 323 reproduced errors fall into operand retrieval (blue) and sign, scale, or formula errors (teal). The unattributed group includes untestable errors and testable errors the replay did not reproduce.}
  \label{fig:error-attribution}
\end{figure}

\paragraph{Operand-replay evidence.}
On FinQA main, 1,798 single answers remain wrong after rounding-aware replay (861 fail reference/context checks; 101 lack a
usable number). Replaying reference programs with reported operands reproduces 323/836 testable errors (38.6\%, or 18.0\% of
all 1,798 errors), partitioned into 106 other single substitutions, 28 adjacent table cells, 59 two-operand replacements, 60 sign/direction errors, 57 scale/unit errors, and 13 other formula changes (Figure~\ref{fig:error-attribution}; App.~\ref{app:errors}). Across model pairs, 16--23 jointly wrong pairs match single substitutions,
and in 15--22 both replace the same slot with the same wrong value (Figure~\ref{fig:overview}, App.~\ref{app:errors}).

\subsection{CoT, Reasoning Mode and Heterogeneous Discussion}
\label{sec:ablations}
On a frozen 300-question subset (App.~\ref{app:ablations}, Table~\ref{tab:ablation300}, Figure~\ref{fig:ablation300}),
zero-shot CoT raises single-answer cost 1.57--1.84$\times$. Single-answer accuracy changes by $+2.00$ pt for Qwen
and DeepSeek, $-1.33$ pt for GPT, and $-5.00$ pt for GLM (mostly output-format failures, App.~\ref{app:ablations}).
Native Thinking raises single-answer cost 1.4--4.9$\times$ ($+0.33$ to $+3.67$ pt, adjusted $p\ge 0.64$).
Heterogeneous Thinking discussion reaches 87.33\% versus 88.00\% for GPT single, with zero W$\rightarrow$C flips. CoT also raises the point estimates of cross-model error correlation (App.~\ref{app:ablations}), so longer reasoning does not diversify errors.

\subsection{Transfer to TAT-QA}
\label{sec:tatqa}
\begin{table}[t]
\centering\footnotesize
\setlength{\tabcolsep}{2.5pt}
\begin{tabular*}{\linewidth}{@{\extracolsep{\fill}}lrrrrr}
\multicolumn{6}{@{}l}{\emph{(a) Fixed methods}} \\
\toprule
Model & Single & Tie fb. & Plu. & Disc. & Cost ($10^{-3}$ USD) \\
\midrule
Qwen & 87.34 & 87.63 & 87.77 & 89.64 & 0.09 \\
DeepSeek & 86.62 & 86.62 & 86.91 & 86.62 & 0.09 \\
\rowcolor{refbg}\textbf{GLM} & \textbf{88.35} & 88.49 & 90.36 & 91.22 & \textbf{0.63} \\
Kimi & 90.36 & 91.37 & 92.09 & 91.08 & 2.43 \\
GPT & 89.93 & 90.22 & 90.65 & 90.65 & 1.68 \\
\bottomrule
\end{tabular*}

\vspace{5pt}
\begin{tabular*}{\linewidth}{@{\extracolsep{\fill}}lrrrc}
\multicolumn{5}{@{}l}{\emph{(b) Frozen FinQA cascades}} \\
\toprule
Cascade & Acc. (\%) & $\Delta$ vs.\ \Bstar{} & Cost (\% \Bstar{}) & Pass \\
\midrule
P1 & 87.77 & $-$0.58 & 34.0\% & -- \\
P2 & 89.06 & +0.72 & 43.9\% & -- \\
P3 & 88.78 & +0.43 & 44.6\% & -- \\
\rowcolor{posbg}S1 & 90.65 & +2.30 & 272.3\% & \textcolor{passcol}{\checkmark} \\
\rowcolor{posbg}S2 (expl.) & 89.35 & +1.01 & 47.8\% & \textcolor{passcol}{\checkmark} \\
\bottomrule
\end{tabular*}
\caption{TAT-QA transfer on the 695-question complete split (T2 scorer; oracle 667/695 = 95.97\%). Top: accuracy (\%) and single-answer cost in $10^{-3}$ USD. Bottom: frozen FinQA cascades against GLM single (\Bstar{}); P1--P3 pass accuracy non-inferiority under T2 but fail the 30\% cost cap, while S1 and exploratory S2 pass (full tables in App.~\ref{app:tatqa}).}
\label{tab:tatqa-main}
\end{table}

Applying the same collection protocol and frozen cascade rules to the 695 complete TAT-QA items, scored under T2, shows how a narrower weak--strong gap shifts cascades without
breaking the shared-error bottleneck (Table~\ref{tab:tatqa-main}; oracle 95.97\%).
Tie-fallback voting stays within $-0.43$ to $+1.01$ pt of the first draw ($\phi_{\mathrm{within}}=0.627$--$0.914$), whereas
plurality reaches 90.36\% (GLM), 92.09\% (Kimi, $+1.73$ pt), and 91.94\% (5-model). Discussion gains 0.00--$+2.88$ pt
(GLM 91.22\%) while W$\rightarrow$C flips stay $\le 1.6\%$ (1--11 items), resolving round-1 ties (GLM 26, Qwen 13).
Because Qwen single trails GLM single by only 1.01 pt on TAT-QA (vs.\ 3.54 pt on FinQA) while GLM's cost halves
(\$0.63$\times 10^{-3}$/q), P1--P3 pass T2 accuracy non-inferiority ($-0.58, +0.72, +0.43$ pt; $p\le 0.017$) yet fail the
30\% cost cap (34.0--44.6\%); exploratory S2 passes at 47.8\% cost ($+1.01$ pt, $p<0.001$) and S1 passes T2 superiority ($+2.30$ pt,
$p=0.006$, 272.3\% of GLM single cost against a Kimi single cap of 386\%; fails T0). Cross-model $\phi$ stays 0.50--0.68, and replay attributes 205/399 (51.4\%) single
errors, led by 126/205 (61.5\%) sign/direction errors (Table~\ref{tab:tatqa-attribution}).
\section{What an Error Costs}
\label{sec:netvalue}
{\renewcommand{\arraystretch}{0.88}\begin{table*}[t]
\centering\footnotesize
\setlength{\tabcolsep}{3.5pt}
\begin{adjustbox}{max width=\linewidth}
\begin{tabular}{lrrrr@{\;\;}lr@{\;\;}lr@{\;\;}l}
\toprule
Method & $\Delta$Acc. & $\Delta$Cost & Break-even $h$ & \multicolumn{6}{c}{$\Delta$NV [95\% CI]} \\
\cmidrule(lr){5-10}
 & (pt) & ($10^{-3}$ USD) & (USD/error) & \multicolumn{2}{c}{$k_{\mathrm{err}}=1$} & \multicolumn{2}{c}{$k_{\mathrm{err}}=5$} & \multicolumn{2}{c}{$k_{\mathrm{err}}=20$} \\
\midrule
\rowcolor{refbg}GLM single & +0.00 & +0.00 & ref. & 0 & (ref.) & 0 & (ref.) & 0 & (ref.) \\
GLM tie fallback & +1.24 & +0.77 & $>0.062$ & +4.2 & [$-$2.3, +10.7] & +6.2 & [$-$2.9, +15.3] & +13.7 & [$-$5.2, +32.5] \\
\rowcolor{posbg}GLM plurality & +2.01 & +0.77 & $>0.038$ & +7.3 & [+1.1, +13.4] & \textbf{+10.5} & \textbf{[+1.9, +19.1]} & +22.6 & [+4.8, +40.3] \\
\rowcolor{posbg}GLM discussion & +2.10 & +3.64 & $>0.17$ & +4.8 & [$-$1.0, +10.6] & \textbf{+8.2} & \textbf{[+0.1, +16.3]} & +20.8 & [+4.1, +37.5] \\
5-model plurality & +2.39 & +5.94 & $>0.25$ & +3.6 & [$-$2.5, +9.8] & +7.5 & [$-$1.1, +16.0] & +21.8 & [+4.1, +39.6] \\
\rowcolor{negbg}P1 cascade & $-$3.25 & $-$1.06 & $<0.033$ & $-$12.0 & [$-$19.6, $-$4.3] & $-$17.2 & [$-$27.9, $-$6.4] & $-$36.7 & [$-$58.9, $-$14.5] \\
\rowcolor{negbg}P2 cascade & $-$2.20 & $-$1.06 & $<0.048$ & $-$7.8 & [$-$15.4, $-$0.1] & $-$11.3 & [$-$22.0, $-$0.6] & $-$24.5 & [$-$46.7, $-$2.3] \\
\rowcolor{negbg}P3 cascade & $-$3.06 & $-$1.05 & $<0.034$ & $-$11.2 & [$-$19.2, $-$3.5] & $-$16.1 & [$-$27.4, $-$5.4] & $-$34.5 & [$-$57.8, $-$12.3] \\
Exploratory S2 & $-$0.19 & $-$0.81 & $<0.42$ & +0.0 & [$-$5.3, +5.4] & $-$0.3 & [$-$7.8, +7.2] & $-$1.4 & [$-$17.0, +14.1] \\
\bottomrule
\end{tabular}
\end{adjustbox}
\caption{Net value relative to GLM single on the main split ($10^{-3}$ USD/q; $h = V(0.9 + 0.1\,k_{\mathrm{err}})$, $V = \$0.40$). GLM discussion uses Eq.~(\ref{eq:discuss}); tie fallbacks and pluralities are post hoc. Break-even $h$: beats GLM single only if errors cost $<$/$>$ this threshold. Bold entries mark base-scenario ($k_{\mathrm{err}}=5$) intervals strictly above zero. Results use post-hoc L2. All 32 methods: Table~\ref{tab:netvalue-all}.}
\label{tab:netvalue}
\end{table*}
}

Let $V$ be manual answering cost per question, $d$ the share of AI errors caught by review, and $k_{\mathrm{err}}$ the
uncaught-error loss in multiples of $V$. Then $h(d)=V[\,d+(1-d)\,k_{\mathrm{err}}\,]$. Under equal review cost and detection rates, and excluding false-rejection costs (App.~\ref{app:netvalue}),
$\Delta\mathrm{NV}_i = h(d)(I_{Ai}-I_{Bi})-(c_{Ai}-c_{Bi})$, yielding the break-even cost per error
\begin{equation}
 h^* = \frac{\bar c(A)-\bar c(B)}{\mathrm{Acc}(A)-\mathrm{Acc}(B)}.
\label{eq:breakeven-h}
\end{equation}
Seven students solved FinQA dev items in a median 1.13 min ($V=\$0.40$ at \$21.30/h, App.~\ref{app:human}).
The base scenario ($d=0.9$, $k_{\mathrm{err}}=5$) gives $h=\$0.56$. The pooled detection rate in a small source-review
study (10/13 errors, 76.9\%, 95\% CI $[49.7,91.8]\%$) gives $h=\$0.77$ at the same $k_{\mathrm{err}}$
(App.~\ref{app:netvalue}).

\begin{figure}[t]
  \centering
  \includegraphics[width=0.76\columnwidth]{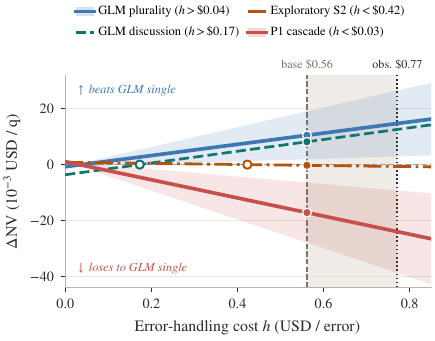}
  \caption{Net value vs.\ GLM single across error cost $h$ (L2 main split; 95\% CIs for GLM plurality and P1).
  Band spans \$0.56 and \$0.77 stakes; markers: base values; legend: $h^*$.}
  \label{fig:nv-sensitivity}
\end{figure}

\paragraph{One accuracy point dwarfs cascade savings.}
At $d=0.9$, one accuracy point is worth \$5.62 per 1,000 questions. Under L2, P1--P3 save about \$1.06 in API
spend per 1,000 questions but drop 2.20--3.25 pt, losing \$11.3--\$17.2 in net value (95\% CIs below zero).
Exploratory S2 saves \$0.81 in API spend per 1,000 questions, yielding net value $-\$0.26$ ($[-\$7.8,+\$7.2]$, $h^*=\$0.42$).
TAT-QA P2, P3, and exploratory S2 also have net-value intervals spanning zero
(Figure~\ref{fig:nv-sensitivity}, Tables~\ref{tab:netvalue}, \ref{tab:netvalue-all}, \ref{tab:tatqa-netvalue}).

\begin{figure}[t]
  \centering
  \includegraphics[width=0.76\columnwidth]{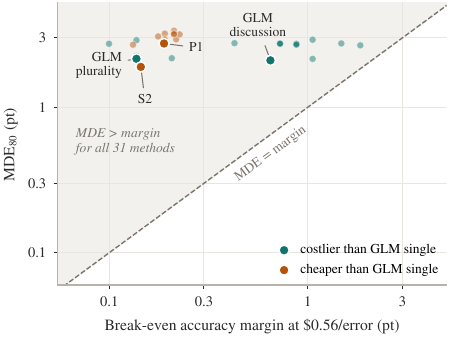}
  \caption{Break-even accuracy margin vs.\ 80\%-power MDE for 31 FinQA methods vs.\ GLM single (L2 main split,
  log axes). Teal methods cost more (must gain $\ge$ margin); amber methods cost less (may lose $\le$
  margin). All 31 lie in the shaded $\text{MDE}>\text{margin}$ region.}
  \label{fig:margin-mde}
\end{figure}

\paragraph{Small break-even gains are hard to detect.}
At $h=\$0.56$, GLM plurality and discussion break even at $0.14$ and $0.65$ pt on FinQA. Following \citet{card-etal-2020-little},
we estimate the minimum detectable accuracy effect (MDE) at 80\% power and two-sided $\alpha=0.05$ from
paired item outcomes. For $D_i=I_{Ai}-I_{Bi}$ and disagreement rate $\hat q=\overline{D_i^2}$,
\begin{equation}
 \mathrm{MDE}_{80}\approx 2.80\sqrt{\frac{\hat q-\bar D^2}{n-1}}.
\end{equation}
Against GLM single, plurality and discussion disagree on 65 and 62 of 1,047 FinQA items (MDEs 2.15 and
2.10 pt), and 44 and 48 of 695 TAT-QA items (2.67 and 2.78 pt). For all 31 FinQA methods, the MDE exceeds the break-even margin by 1.4--27$\times$
(Figure~\ref{fig:margin-mde}). Powering a FinQA comparison for GLM plurality's 0.14-pt margin would take roughly
240 times as many items.
GLM plurality's $+2.01$ pt and discussion's $+2.10$ pt
(Table~\ref{tab:netvalue}) are near these detection limits, and a blind two-sided audit of 240 main-split items leaves both gains uncertain. For the 852-item sampling frame, their gains over GLM single are $+0.79$ pt ($[-2.5,+4.0]$) and $+2.32$ pt
($[-0.8,+5.6]$), with net-value intervals spanning zero (App.~\ref{app:twosided}).
Under T2, TAT-QA has positive net-value intervals for GLM discussion, Kimi tie-fallback and plurality, five-model plurality,
and S1 (Table~\ref{tab:tatqa-netvalue}).

\section{Discussion and Conclusion}
\label{sec:guidance}

In our financial numerical QA experiments, extra calls primarily resolve ties and recover invalid outputs.
Models repeat the same wrong values and operands (Figure~\ref{fig:overview}), so shared mistakes can persist through
voting and discussion and pass agreement gates. On FinQA, primary cascades lose net value at base
error cost while model choice moves accuracy 5.8 pt.
Break-even gains (0.14--0.65 pt) fall below test-set MDEs (2.10--2.78 pt), so cost-aware evaluations should set
margins from error costs and compare against independent verification \citep{chen2023pot,fatemi2024finqaagents}.

\section*{Limitations}
Our evaluation covers FinQA and TAT-QA with three vote samples, two discussion rounds, and agreement-gated cascades
(plus a dev operand-grounding check on FinQA).
On TAT-QA, no dev set was collected (transferring the frozen FinQA rules directly), the 50-item format check leaves the released gold unchanged, four items were blocked by provider content filters (leaving 695 complete items), and DeepSeek
calls were logged during daytime peak hours ($2\times$ list price; main tables report unified off-peak pricing).
CoT, native Thinking, and heterogeneous-discussion ablations run on a 300-question FinQA subset (Thinking excludes GLM
and Kimi), and deep neural routers or dedicated neural verifiers remain untested. Because L2 was frozen after observing test
logs, L0 remains the sole prespecified confirmatory scorer. The 200-item audit targeted L0-wrong consensus cases, and the separate two-sided audit covers an 852-item sampling frame (App.~\ref{app:twosided}). Model configurations reflect November 2026 provider defaults, and
error-cost parameters derive from small student samples. FinQA is public; a perturbation check on DeepSeek shows a non-significant 2.9-point drop (App.~\ref{app:contamination}).

\section*{Ethics Statement}
We use the public FinQA and TAT-QA datasets (both MIT license) for research evaluation only. Reviewers in the source-based review study
were campus student volunteers unacquainted with the authors, paid 70 CNY (\$10.46) per hour and reported only in
aggregate after written informed consent. Institutional ethics approval covers both human-participant studies (the
independent-answer timing study and the multi-form source-based review study).

{\setlength{\emergencystretch}{1em}\bibliography{references}}

\begin{thebibliography}{41}
\providecommand{\natexlab}[1]{#1}

\bibitem[{Abdallah et~al.(2026)Abdallah, Elmadany, Al~Natour, Cavusoglu,
  Jatowt, and Abdul-Mageed}]{abdallah2026moca}
Abdelrahman Abdallah, AbdelRahim~A. Elmadany, Sameh Al~Natour, Hasan Cavusoglu,
  Adam Jatowt, and Muhammad Abdul-Mageed. 2026.
\newblock \href {https://doi.org/10.18653/v1/2026.emnlp-main.478}
  {{MoCA-Agent}: A market-of-claims code agent for financial and numerical
  reasoning}.
\newblock In \emph{Proceedings of the 2026 Conference on Empirical Methods in
  Natural Language Processing}, pages 10980--11009.

\bibitem[{Aggarwal et~al.(2024)Aggarwal, Madaan, Anand, Potharaju, Mishra,
  Zhou, Gupta, Rajagopal, Kappaganthu, Yang, Upadhyay, Faruqui, and
  {Mausam}}]{aggarwal2024automix}
Pranjal Aggarwal, Aman Madaan, Ankit Anand, Srividya~Pranavi Potharaju, Swaroop
  Mishra, Pei Zhou, Aditya Gupta, Dheeraj Rajagopal, Karthik Kappaganthu,
  Yiming Yang, Shyam Upadhyay, Manaal Faruqui, and {Mausam}. 2024.
\newblock \href {https://arxiv.org/abs/2310.12963} {{AutoMix}: Automatically
  mixing language models}.
\newblock In \emph{Advances in Neural Information Processing Systems 37
  (NeurIPS 2024)}.

\bibitem[{Aggarwal et~al.(2023)Aggarwal, Madaan, Yang, and
  Mausam}]{aggarwal2023adaptive}
Pranjal Aggarwal, Aman Madaan, Yiming Yang, and Mausam. 2023.
\newblock \href {https://doi.org/10.18653/v1/2023.emnlp-main.761} {Let's sample
  step by step: Adaptive-consistency for efficient reasoning and coding with
  {LLM}s}.
\newblock In \emph{Proceedings of the 2023 Conference on Empirical Methods in
  Natural Language Processing}, pages 12375--12396.

\bibitem[{Card et~al.(2020)Card, Henderson, Khandelwal, Jia, Mahowald, and
  Jurafsky}]{card-etal-2020-little}
Dallas Card, Peter Henderson, Urvashi Khandelwal, Robin Jia, Kyle Mahowald, and
  Dan Jurafsky. 2020.
\newblock \href {https://doi.org/10.18653/v1/2020.emnlp-main.745} {With little
  power comes great responsibility}.
\newblock In \emph{Proceedings of the 2020 Conference on Empirical Methods in
  Natural Language Processing (EMNLP)}, pages 9263--9274. Association for
  Computational Linguistics.

\bibitem[{Chen et~al.(2024{\natexlab{a}})Chen, Saha, and
  Bansal}]{chen2024reconcile}
Justin Chen, Swarnadeep Saha, and Mohit Bansal. 2024{\natexlab{a}}.
\newblock \href {https://doi.org/10.18653/v1/2024.acl-long.381} {{R}e{C}oncile:
  Round-table conference improves reasoning via consensus among diverse
  {LLM}s}.
\newblock In \emph{Proceedings of the 62nd Annual Meeting of the Association
  for Computational Linguistics (Volume 1: Long Papers)}, pages 7066--7085,
  Bangkok, Thailand. Association for Computational Linguistics.

\bibitem[{Chen et~al.(2024{\natexlab{b}})Chen, Davis, Hanin, Bailis, Stoica,
  Zaharia, and Zou}]{chen2024compound}
Lingjiao Chen, Jared~Quincy Davis, Boris Hanin, Peter Bailis, Ion Stoica, Matei
  Zaharia, and James Zou. 2024{\natexlab{b}}.
\newblock Are more {LM} calls all you need? {T}owards the scaling properties of
  compound {AI} systems.
\newblock In \emph{Advances in Neural Information Processing Systems 37
  (NeurIPS 2024)}.

\bibitem[{Chen et~al.(2024{\natexlab{c}})Chen, Zaharia, and
  Zou}]{chen2024frugalgpt}
Lingjiao Chen, Matei Zaharia, and James Zou. 2024{\natexlab{c}}.
\newblock \href {https://arxiv.org/abs/2305.05176} {Frugal{GPT}: How to use
  large language models while reducing cost and improving performance}.
\newblock \emph{Transactions on Machine Learning Research}.
\newblock Featured Certification.

\bibitem[{Chen et~al.(2023)Chen, Ma, Wang, and Cohen}]{chen2023pot}
Wenhu Chen, Xueguang Ma, Xinyi Wang, and William~W. Cohen. 2023.
\newblock Program of thoughts prompting: Disentangling computation from
  reasoning for numerical reasoning tasks.
\newblock \emph{Transactions on Machine Learning Research}.

\bibitem[{Chen et~al.(2021)Chen, Chen, Smiley, Shah, Borova, Langdon, Moussa,
  Beane, Huang, Routledge, and Wang}]{chen2021finqa}
Zhiyu Chen, Wenhu Chen, Charese Smiley, Sameena Shah, Iana Borova, Dylan
  Langdon, Reema Moussa, Matt Beane, Ting-Hao Huang, Bryan Routledge, and
  William~Yang Wang. 2021.
\newblock \href {https://doi.org/10.18653/v1/2021.emnlp-main.300} {{F}in{QA}: A
  dataset of numerical reasoning over financial data}.
\newblock In \emph{Proceedings of the 2021 Conference on Empirical Methods in
  Natural Language Processing}, pages 3697--3711, Online and Punta Cana,
  Dominican Republic. Association for Computational Linguistics.

\bibitem[{Condorcet(1785)}]{condorcet1785essai}
Marquis~de Condorcet. 1785.
\newblock \emph{Essai sur l'application de l'analyse \`a la probabilit\'e des
  d\'ecisions rendues \`a la pluralit\'e des voix}.
\newblock Imprimerie Royale, Paris.

\bibitem[{Dekoninck et~al.(2025)Dekoninck, Baader, and
  Vechev}]{dekoninck2025unified}
Jasper Dekoninck, Maximilian Baader, and Martin Vechev. 2025.
\newblock \href {https://proceedings.mlr.press/v267/dekoninck25a.html} {A
  unified approach to routing and cascading for {LLM}s}.
\newblock In \emph{Proceedings of the 42nd International Conference on Machine
  Learning}, volume 267 of \emph{Proceedings of Machine Learning Research},
  pages 12987--13010.

\bibitem[{Du et~al.(2024)Du, Li, Torralba, Tenenbaum, and
  Mordatch}]{du2024debate}
Yilun Du, Shuang Li, Antonio Torralba, Joshua~B. Tenenbaum, and Igor Mordatch.
  2024.
\newblock \href {https://arxiv.org/abs/2305.14325} {Improving factuality and
  reasoning in language models through multiagent debate}.
\newblock In \emph{Proceedings of the 41st International Conference on Machine
  Learning}, volume 235 of \emph{Proceedings of Machine Learning Research},
  pages 11733--11763. PMLR.

\bibitem[{Efron and Tibshirani(1993)}]{efron1993bootstrap}
Bradley Efron and Robert~J. Tibshirani. 1993.
\newblock \href {https://doi.org/10.1007/978-1-4899-4541-9} {\emph{An
  Introduction to the Bootstrap}}.
\newblock Chapman and Hall/CRC, New York.

\bibitem[{Fatemi and Hu(2024)}]{fatemi2024finqaagents}
Sorouralsadat Fatemi and Yuheng Hu. 2024.
\newblock \href {https://doi.org/10.1145/3677052.3698686} {Enhancing financial
  question answering with a multi-agent reflection framework}.
\newblock In \emph{Proceedings of the 5th ACM International Conference on AI in
  Finance (ICAIF '24)}, pages 530--537, Brooklyn, NY, USA. Association for
  Computing Machinery.

\bibitem[{Gupta et~al.(2024)Gupta, Narasimhan, Jitkrittum, Rawat, Menon, and
  Kumar}]{gupta2024cascades}
Neha Gupta, Harikrishna Narasimhan, Wittawat Jitkrittum, Ankit~Singh Rawat,
  Aditya~Krishna Menon, and Sanjiv Kumar. 2024.
\newblock Language model cascades: Token-level uncertainty and beyond.
\newblock In \emph{International Conference on Learning Representations
  (ICLR)}.

\bibitem[{Holm(1979)}]{holm1979simple}
Sture Holm. 1979.
\newblock \href {https://www.jstor.org/stable/4615733} {A simple sequentially
  rejective multiple test procedure}.
\newblock \emph{Scandinavian Journal of Statistics}, 6(2):65--70.

\bibitem[{Huang et~al.(2024)Huang, Chen, Mishra, Zheng, Yu, Song, and
  Zhou}]{huang2024selfcorrect}
Jie Huang, Xinyun Chen, Swaroop Mishra, Huaixiu~Steven Zheng, Adams~Wei Yu,
  Xinying Song, and Denny Zhou. 2024.
\newblock Large language models cannot self-correct reasoning yet.
\newblock In \emph{International Conference on Learning Representations
  (ICLR)}.

\bibitem[{Jenq and Shen(2026)}]{jenq2026budgetverify}
Janet Jenq and Hongda Shen. 2026.
\newblock \href {https://arxiv.org/abs/2609.33052} {{BudgetVerify}:
  Budget-tiered verification for financial {QA}}.
\newblock \emph{arXiv preprint arXiv:2609.33052}.

\bibitem[{Kapoor et~al.(2025)Kapoor, Stroebl, Siegel, Nadgir, and
  Narayanan}]{kapoor2025agents}
Sayash Kapoor, Benedikt Stroebl, Zachary~S. Siegel, Nitya Nadgir, and Arvind
  Narayanan. 2025.
\newblock \href {https://arxiv.org/abs/2407.01502} {{AI} agents that matter}.
\newblock \emph{Transactions on Machine Learning Research}.

\bibitem[{Khatuya et~al.(2025)Khatuya, Naidu, Goyal, and Ganguly}]{finder2025}
Subhendu Khatuya, Shashwat Naidu, Pawan Goyal, and Niloy Ganguly. 2025.
\newblock \href {https://doi.org/10.18653/v1/2025.emnlp-main.1577} {Program of
  thoughts for financial reasoning: Leveraging dynamic in-context examples and
  generative retrieval}.
\newblock In \emph{Proceedings of the 2025 Conference on Empirical Methods in
  Natural Language Processing}, pages 31006--31018.

\bibitem[{Kim et~al.(2025)Kim, Garg, Peng, and Garg}]{kim2025correlated}
Elliot~Myunghoon Kim, Avi Garg, Kenny Peng, and Nikhil Garg. 2025.
\newblock \href {https://proceedings.mlr.press/v267/kim25e.html} {Correlated
  errors in large language models}.
\newblock In \emph{Proceedings of the 42nd International Conference on Machine
  Learning (ICML)}, volume 267 of \emph{Proceedings of Machine Learning
  Research}, pages 30038--30066.

\bibitem[{Kim et~al.(2026)Kim, Lee, and Lee}]{kim2026agreement}
Minje Kim, Keeheon Lee, and Chi-Guhn Lee. 2026.
\newblock \href {https://doi.org/10.18653/2026.emnlp-main.631} {Agreement is
  not truth: Characterizing and controlling consistent-but-wrong reasoning in
  {LLM}s}.
\newblock In \emph{Proceedings of the 2026 Conference on Empirical Methods in
  Natural Language Processing}, pages 14482--14521. Association for
  Computational Linguistics.

\bibitem[{Lai et~al.(2026)Lai, Chen, and Ye}]{lai2026equirouter}
Guannan Lai, Long Chen, and Han-Jia Ye. 2026.
\newblock \href {https://arxiv.org/abs/2602.03478v2} {When {LLM} routers
  overpay: The cost of strong-model preference}.
\newblock In \emph{Advances in Neural Information Processing Systems}.

\bibitem[{Li et~al.(2024{\natexlab{a}})Li, Zhang, Yu, Fu, and
  Ye}]{li2024moreagents}
Junyou Li, Qin Zhang, Yangbin Yu, Qiang Fu, and Deheng Ye. 2024{\natexlab{a}}.
\newblock \href {https://arxiv.org/abs/2402.05120} {More agents is all you
  need}.
\newblock \emph{Transactions on Machine Learning Research}.

\bibitem[{Li et~al.(2024{\natexlab{b}})Li, Yuan, Feng, Pan, Wang, Sun, Wang,
  and Li}]{li2024esc}
Yiwei Li, Peiwen Yuan, Shaoxiong Feng, Boyuan Pan, Xinglin Wang, Bin Sun, Heda
  Wang, and Kan Li. 2024{\natexlab{b}}.
\newblock \href
  {https://proceedings.iclr.cc/paper_files/paper/2024/hash/3fe2a777282299ecb4f9e7ebb531f0ab-Abstract-Conference.html}
  {Escape sky-high cost: Early-stopping self-consistency for multi-step
  reasoning}.
\newblock In \emph{International Conference on Learning Representations
  (ICLR)}.

\bibitem[{{Liepin}(2026)}]{liepin2026analyst}
{Liepin}. 2026.
\newblock \href {https://www.liepin.com/city-bj/zpjinrongfenxi/xinzi/} {Salary
  statistics for financial-analysis positions in {Beijing}}.
\newblock Average advertised monthly salary from 68,188 job postings, in
  Chinese. Accessed 21 November 2026.

\bibitem[{Liu et~al.(2025)Liu, Liu, Zhu, Fei, and Mahanti}]{liu2025finman}
Chenghao Liu, Qian Liu, Ziqin Zhu, Hao Fei, and Aniket Mahanti. 2025.
\newblock \href {https://doi.org/10.18653/v1/2025.findings-emnlp.225} {David
  vs. goliath: Cost-efficient financial {QA} via cascaded multi-agent
  reasoning}.
\newblock In \emph{Findings of the Association for Computational Linguistics:
  EMNLP 2025}, pages 4212--4229.

\bibitem[{{National Bureau of Statistics of China}(2026)}]{nbs2026wages}
{National Bureau of Statistics of China}. 2026.
\newblock \href
  {https://www.stats.gov.cn/sj/zxfb/202605/t20260515_1963707.html} {Average
  annual wages of employed persons in urban units in 2025}.
\newblock Released 15 May 2026, in Chinese. Finance-sector rows of Table 2
  (non-private units) and Table 5 (private units).

\bibitem[{Ong et~al.(2025)Ong, Almahairi, Wu, Chiang, Wu, Gonzalez, Kadous, and
  Stoica}]{ong2025routellm}
Isaac Ong, Amjad Almahairi, Vincent Wu, Wei-Lin Chiang, Tianhao Wu, Joseph~E.
  Gonzalez, M.~Waleed Kadous, and Ion Stoica. 2025.
\newblock \href {https://arxiv.org/abs/2406.18665} {Route{LLM}: Learning to
  route {LLM}s from preference data}.
\newblock In \emph{International Conference on Learning Representations
  (ICLR)}.

\bibitem[{Smit et~al.(2024)Smit, Grinsztajn, Duckworth, Barrett, and
  Pretorius}]{smit2024mad}
Andries~Petrus Smit, Nathan Grinsztajn, Paul Duckworth, Thomas~D. Barrett, and
  Arnu Pretorius. 2024.
\newblock \href {https://arxiv.org/abs/2311.17371} {Should we be going {MAD}?
  {A} look at multi-agent debate strategies for {LLM}s}.
\newblock In \emph{Proceedings of the 41st International Conference on Machine
  Learning}, volume 235 of \emph{Proceedings of Machine Learning Research},
  pages 45883--45905. PMLR.

\bibitem[{Snell et~al.(2025)Snell, Lee, Xu, and Kumar}]{snell2025testtime}
Charlie Snell, Jaehoon Lee, Kelvin Xu, and Aviral Kumar. 2025.
\newblock Scaling {LLM} test-time compute optimally can be more effective than
  scaling model parameters.
\newblock In \emph{International Conference on Learning Representations
  (ICLR)}.

\bibitem[{Srivastava et~al.(2024)Srivastava, Malik, Gupta, Ganu, and
  Roth}]{srivastava2024financial}
Pragya Srivastava, Manuj Malik, Vivek Gupta, Tanuja Ganu, and Dan Roth. 2024.
\newblock \href {https://doi.org/10.18653/v1/2024.findings-acl.231} {Evaluating
  {LLM}s' mathematical reasoning in financial document question answering}.
\newblock In \emph{Findings of the Association for Computational Linguistics:
  ACL 2024}, pages 3853--3878.

\bibitem[{Tan et~al.(2025)Tan, Sun, Liu, Su, Cao, Chen, Wang, Cai, Wang, Shen,
  and Cheng}]{tan2025consistent}
Hexiang Tan, Fei Sun, Sha Liu, Du~Su, Qi~Cao, Xin Chen, Jingang Wang, Xunliang
  Cai, Yuanzhuo Wang, Huawei Shen, and Xueqi Cheng. 2025.
\newblock \href {https://doi.org/10.18653/v1/2025.emnlp-main.238} {Too
  consistent to detect: A study of self-consistent errors in {LLM}s}.
\newblock In \emph{Proceedings of {EMNLP} 2025}, pages 4755--4765. Association
  for Computational Linguistics.

\bibitem[{Wang et~al.(2024)Wang, Wang, Su, Tong, and Song}]{wang2024rethinking}
Qineng Wang, Zihao Wang, Ying Su, Hanghang Tong, and Yangqiu Song. 2024.
\newblock \href {https://doi.org/10.18653/v1/2024.acl-long.331} {Rethinking the
  bounds of {LLM} reasoning: Are multi-agent discussions the key?}
\newblock In \emph{Proceedings of the 62nd Annual Meeting of the Association
  for Computational Linguistics (Volume 1: Long Papers)}, pages 6106--6131,
  Bangkok, Thailand. Association for Computational Linguistics.

\bibitem[{Wang(2026)}]{wang2026confidently}
Richard~Zhe Wang. 2026.
\newblock \href {https://doi.org/10.1145/3858063.3858685} {Confidently wrong:
  Detecting hallucinations in financial question answering from {LLM} internal
  states}.
\newblock In \emph{Proceedings of the 7th ACM International Conference on AI in
  Finance (ICAIF)}.

\bibitem[{Wang et~al.(2023)Wang, Wei, Schuurmans, Le, Chi, Narang, Chowdhery,
  and Zhou}]{wang2023selfconsistency}
Xuezhi Wang, Jason Wei, Dale Schuurmans, Quoc Le, Ed~Chi, Sharan Narang,
  Aakanksha Chowdhery, and Denny Zhou. 2023.
\newblock \href {https://arxiv.org/abs/2203.11171} {Self-consistency improves
  chain of thought reasoning in language models}.
\newblock In \emph{International Conference on Learning Representations
  (ICLR)}.

\bibitem[{Wellek(2010)}]{wellek2010equivalence}
Stefan Wellek. 2010.
\newblock \href {https://doi.org/10.1201/EBK1439808184} {\emph{Testing
  Statistical Hypotheses of Equivalence and Noninferiority}}, 2nd edition.
\newblock Chapman and Hall/CRC, Boca Raton, FL.

\bibitem[{Yue et~al.(2024)Yue, Zhao, Zhang, Du, and Yao}]{yue2024mot}
Murong Yue, Jie Zhao, Min Zhang, Liang Du, and Ziyu Yao. 2024.
\newblock \href
  {https://proceedings.iclr.cc/paper_files/paper/2024/file/5de11e930c1bbfda5d4fc9d2b0924032-Paper-Conference.pdf}
  {Large language model cascades with mixture of thought representations for
  cost-efficient reasoning}.
\newblock In \emph{International Conference on Learning Representations
  (ICLR)}.

\bibitem[{Zellinger and Thomson(2025)}]{zellinger2025economic}
Michael~J. Zellinger and Matt Thomson. 2025.
\newblock \href {https://arxiv.org/abs/2507.03834} {Economic evaluation of
  {LLM}s}.
\newblock \emph{arXiv preprint arXiv:2507.03834}.

\bibitem[{Zhang et~al.(2025)Zhang, Cui, Chen, Wang, Zhang, Wang, Wu, and
  Hu}]{zhang2025stopovervaluing}
Hangfan Zhang, Zhiyao Cui, Jianhao Chen, Xinrun Wang, Qiaosheng Zhang, Zhen
  Wang, Dinghao Wu, and Shuyue Hu. 2025.
\newblock Stop overvaluing multi-agent debate -- we must rethink evaluation and
  embrace model heterogeneity.
\newblock \emph{arXiv preprint arXiv:2502.08788}.
\newblock V3; v1 was titled ``If Multi-Agent Debate is the Answer, What is the
  Question?''.

\bibitem[{Zhu et~al.(2021)Zhu, Lei, Huang, Wang, Zhang, Lv, Feng, and
  Chua}]{zhu2021tatqa}
Fengbin Zhu, Wenqiang Lei, Youcheng Huang, Chao Wang, Shuo Zhang, Jiancheng Lv,
  Fuli Feng, and Tat-Seng Chua. 2021.
\newblock \href {https://doi.org/10.18653/v1/2021.acl-long.254} {{TAT}-{QA}: A
  question answering benchmark on a hybrid of tabular and textual content in
  finance}.
\newblock In \emph{Proceedings of the 59th Annual Meeting of the Association
  for Computational Linguistics and the 11th International Joint Conference on
  Natural Language Processing (Volume 1: Long Papers)}, pages 3277--3287,
  Online. Association for Computational Linguistics.

\end{thebibliography}

\appendix
\raggedbottom
\setcounter{topnumber}{4}\setcounter{bottomnumber}{3}\setcounter{totalnumber}{6}
\setcounter{dbltopnumber}{4}
\renewcommand{\topfraction}{0.95}\renewcommand{\bottomfraction}{0.85}
\renewcommand{\dbltopfraction}{0.82}\renewcommand{\textfraction}{0.12}
\renewcommand{\floatpagefraction}{0.75}\renewcommand{\dblfloatpagefraction}{0.90}
\makeatletter
\setlength{\@fptop}{0pt}
\setlength{\@fpsep}{6pt}
\setlength{\@fpbot}{0pt plus 1fil}
\setlength{\@dblfptop}{0pt}
\setlength{\@dblfpsep}{8pt}
\setlength{\@dblfpbot}{0pt plus 1fil}
\makeatother
\section{Prompt and Output Format}
\label{app:prompts}
All models and methods use the same user message. The evidence is the pre-text, the table (one row per line, cells
separated by ``\texttt{|}'') and the post-text of the FinQA item (Prompt~1). In round 2 of discussion the same
message is followed by Prompt~2. Box~1 shows one dev question with logged outputs.

\begin{promptbox}{Prompt 1: Answer prompt (single, vote, discussion round 1)}
\ttfamily\raggedright
Solve the financial question. Return only a JSON object with "answer" (a single final number, with \% for
percentages and the units requested) and "extracted\_operands" (an object with meaningful labels and only the
numbers used). Use only the evidence provided.\\[3pt]
\{evidence\}\\
QUESTION: \{question\}
\end{promptbox}

\begin{promptbox}{Prompt 2: Appended in discussion round 2}
\ttfamily\raggedright
Review these first-round candidates against the evidence. Recalculate independently and return your own final
JSON.\\[3pt] \{the three first-round answers and operands as JSON\}
\end{promptbox}

\section{Formal Definitions for Setup, Discussion and Voting}
\label{app:formal}
\begin{table*}[tbp]
\centering\small
\setlength{\tabcolsep}{3.5pt}
\begin{adjustbox}{max width=\linewidth}
\begin{tabular}{lrrrrrrrr}
\toprule
 & \multicolumn{4}{c}{FinQA main ($n=1{,}047$, L2)} & \multicolumn{4}{c}{TAT-QA main ($n=695$, T2)} \\
\cmidrule(lr){2-5}\cmidrule(lr){6-9}
Model / Pair & $2$+W ($q$) & W-maj (\%) & Pair (\%) & 3-unan (\%) & $2$+W ($q$) & W-maj (\%) & Pair (\%) & 3-unan (\%) \\
\midrule
Qwen & 156 & 63.5 & 49.0 & 39.7 & 84 & 76.2 & 70.5 & 66.7 \\
DeepSeek & 160 & 78.8 & 69.2 & 62.7 & 84 & 90.5 & 76.4 & 67.6 \\
GLM & 94 & 81.9 & 67.1 & 56.2 & 60 & 85.0 & 69.9 & 57.9 \\
Kimi & 105 & 93.3 & 85.3 & 80.0 & 52 & 98.1 & 96.5 & 95.6 \\
GPT & 87 & 98.9 & 94.8 & 92.6 & 56 & 100.0 & 98.7 & 98.0 \\
\midrule
\multicolumn{9}{l}{\emph{Cross-model single-answer same-wrong-value rate (among jointly wrong pairs with valid numeric outputs)}} \\
Pair & Joint W ($n$) & Same ($n$) & Valid (\%) & All (\%) & Joint W ($n$) & Same ($n$) & Valid (\%) & All (\%) \\
\midrule
Qwen / DeepSeek & 88 & 41 & 46.6 & 38.7 & 54 & 37 & 68.5 & 62.7 \\
Qwen / GLM & 71 & 28 & 39.4 & 35.9 & 38 & 20 & 52.6 & 42.6 \\
Qwen / Kimi & 71 & 34 & 47.9 & 41.0 & 40 & 24 & 60.0 & 53.3 \\
Qwen / GPT & 63 & 20 & 31.7 & 27.4 & 42 & 22 & 52.4 & 47.8 \\
DeepSeek / GLM & 63 & 21 & 33.3 & 27.3 & 39 & 24 & 61.5 & 46.2 \\
DeepSeek / Kimi & 64 & 27 & 42.2 & 32.9 & 44 & 31 & 70.5 & 60.8 \\
DeepSeek / GPT & 58 & 16 & 27.6 & 21.3 & 42 & 27 & 64.3 & 54.0 \\
GLM / Kimi & 59 & 23 & 39.0 & 34.8 & 31 & 22 & 71.0 & 50.0 \\
GLM / GPT & 59 & 26 & 44.1 & 39.4 & 34 & 23 & 67.6 & 50.0 \\
Kimi / GPT & 66 & 46 & 69.7 & 50.5 & 41 & 34 & 82.9 & 69.4 \\
\bottomrule
\end{tabular}
\end{adjustbox}
\caption{Multi-class wrong-answer concentration replacing the binary Beta-Binomial approximation. Top (within-model 3-sample votes): $2$+W = questions with $\ge 2$ valid wrong draws; W-maj = share forming a wrong majority; Pair = share of valid wrong pairs matching identically; 3-unan = share of 3-valid-wrong items that are unanimous. Bottom (cross-model single answers): columns show jointly wrong valid pairs ($n$), exact same-wrong-value count, share of valid joint errors (\%), and share of all joint errors (\%).}
\label{tab:wrong-concentration}
\end{table*}

\begin{promptboxsolid}[float=t]{Box 1: Example with logged outputs (FinQA dev, HOLX/2007/page\_129.pdf-2)}
\textbf{Evidence (excerpt).} \emph{text:} the initial aggregate purchase price for Suros of approximately \$248,100
(subject to adjustment) consisted of 2,300 shares \ldots\ \emph{table:} the goodwill \ldots\ is 202,000;
the estimated purchase price \ldots\ is \$267,100.\\[2pt]
\textbf{Question.} What portion of the total acquisition price of Suros is dedicated to goodwill?\\[2pt]
\textbf{Reference.} \texttt{divide(202000, 267100)} = 75.6\%.
\tcbline
{\raggedright\textbf{GLM vote}, samples 1--2:\\
{\footnotesize\ttfamily \{"answer": "75.6\%", "extracted\_operands": \{"goodwill": 202000,
"estimated\_purchase\_price": 267100\}\}}\\[2pt]
\textbf{GLM vote}, sample 3:\\
{\footnotesize\ttfamily \{"answer": "81.6\%", "extracted\_operands": \{"goodwill": 202000,
"initial\_aggregate\_purchase\_price": 248100\}\}}\\[2pt]
\par}
\textbf{Qwen vote.} All three samples return 75.63\% with operands 202,000 and 267,100.
\tcbline
\textbf{Outcome.} The majority is correct. GLM sample 3 takes the initial purchase price from the text
instead of the table total.
\end{promptboxsolid}
For any question set $Q$ and method $m$, accuracy, mean API cost per question, and call-level token cost are defined as
\begin{equation}
\medmuskip=2mu\thinmuskip=1.5mu
\begin{aligned}
\mathrm{Acc}(m) &= \tfrac{1}{|Q|}\textstyle\sum_{i\in Q} I_{m,i},\;\; \bar c(m) = \tfrac{1}{|Q|}\textstyle\sum_{i\in Q} c_{m,i},\\
c_{m,i} &= \textstyle\sum_{j\in\mathcal{C}_{m,i}}\bigl(p^{\mathrm{in}}x^{\mathrm{in}}_j + p^{\mathrm{hit}}x^{\mathrm{hit}}_j + p^{\mathrm{out}}x^{\mathrm{out}}_j\bigr),
\end{aligned}
\label{eq:acc-cost}
\end{equation}
where $I_{m,i}\in\{0,1\}$ is correctness, $\mathcal{C}_{m,i}$ is the set of calls actually executed, $x$ are logged
input, cached-hit, and output token counts, and $p$ are frozen official list prices.
The cascade non-inferiority hypothesis against baseline $\mathrm{B}^*$ is
\begin{equation}
\begin{aligned}
H_0:\ \mathrm{Acc}(r)-\mathrm{Acc}(\mathrm{B}^*)&\le-\delta,\\
H_1:\ \mathrm{Acc}(r)-\mathrm{Acc}(\mathrm{B}^*)&>-\delta,
\end{aligned}
\label{eq:noninf}
\end{equation}
For P1--P3 and S2, $\delta=3$ pt and the cost condition is $\bar c(r)\le\kappa\,\bar c(\mathrm{B}^*)$. For S1, $\delta=0$ and the cost cap is Kimi single.
In round 2 of two-round discussion, each agent answers after seeing the three round-1 outputs, yielding candidates
$y^{(2)}_1, y^{(2)}_2, y^{(2)}_3$. Using the strict-majority operator in Eq.~(\ref{eq:vote}), the discussion
prediction falls back to round 1 when round 2 has no majority:
\begin{equation}
\hat y_{\mathrm{disc}} =
\begin{cases}
\mathrm{vote}(y^{(2)}_1, y^{(2)}_2, y^{(2)}_3) & \text{if }\neq\varnothing,\\
\mathrm{vote}(y^{(1)}_1, y^{(1)}_2, y^{(1)}_3) & \text{otherwise.}
\end{cases}
\label{eq:discuss}
\end{equation}
By Condorcet's jury theorem \citep{condorcet1785essai}, binary independent votes with accuracy $p>0.5$ amplify correctness;
however, empirical pairwise error correlations across a model's own three vote samples are high on FinQA
($\phi_{\mathrm{within}}=0.640$ for GLM, $0.791$ Qwen, $0.837$ DeepSeek, $0.839$ Kimi, $0.942$ GPT under L2) and TAT-QA
($\phi_{\mathrm{within}}=0.627$--$0.914$ under T2).
Because numerical QA answers are multi-valued rather than binary, Table~\ref{tab:wrong-concentration} measures
\emph{multi-class wrong-answer concentration} directly: (a) within-model across valid wrong vote draws, models form a
wrong majority on 63.5--98.9\% (FinQA) and 76.2--100.0\% (TAT-QA) of multi-error items, with 39.7--92.6\% (FinQA) and
66.7--98.0\% (TAT-QA) unanimous across three wrong draws; (b) cross-model across single-answer joint errors with valid
numeric outputs, pairs emit the exact same wrong number on 27.6--69.7\% (FinQA) and 52.4--82.9\% (TAT-QA) of items.

\section{Model Settings and Prices}
\label{app:settings}
\begin{table}[ht]
\centering\small
\setlength{\tabcolsep}{3.5pt}
\begin{tabular}{lrrrl}
\toprule
Model & Input & Output & Cached input & Reasoning \\
\midrule
qwen3.8-flash & 0.8 & 2.7 & 0.16 (20\%) & off \\
deepseek-flash & 1.0 & 4.0 & 0.02 (2\%) & off \\
glm-5.3 & 8.0 & 28.0 & 2.00 (25\%) & low \\
kimi-k3.1-pro & 13.0 & 68.0 & 1.30 (10\%) & low \\
gpt-6.1-sol & 13.4 & 66.9 & 0.67 (5\%) & low \\
\bottomrule
\end{tabular}
\caption{Frozen official list prices in CNY per million tokens (verified 2026-11-12; USD equivalents at 6.6929 CNY/USD:
\$0.12/0.40, \$0.15/0.60, \$1.20/4.18, \$1.94/10.16, and \$2.00/10.00 input/output per 1M tokens). Left column gives the
exact API \codeid{model} identifier strings sent in \codeid{POST /chat/completions}. Main tables use off-peak pricing
(all 15,002 FinQA DeepSeek dev/test calls ran 23:50--00:31 UTC+8; all 6,990 TAT-QA DeepSeek calls ran during daytime
peak hours at $2\times$ billing, reported as a sensitivity in Appendix~\ref{app:tatqa}).}
\label{tab:prices}
\end{table}
Qwen and DeepSeek: thinking disabled, temperature 0 (single) or 0.7 (vote, discussion), at most 512 output tokens.
GLM: reasoning effort low, default temperature, at most 4,096 output tokens.
Kimi: reasoning effort low, temperature fixed at 1.0 by the API, at most 4,096 output tokens.
GPT: reasoning effort low, no temperature or seed, at most 1,024 output tokens.
Transport failures were retried up to 8 times per call and rate-limit errors up to 40 times; a question that still
failed was re-collected as a whole, and failed calls are excluded from all results. For GPT, the first completed
response in each call slot is retained.
All models are called through the chat-completions API (\codeid{POST /chat/completions}):
DeepSeek through \codeid{api.deepseek.com}, Qwen through Alibaba Cloud Model Studio (Beijing region,
OpenAI-compatible mode), GLM through the Zhipu open platform (\codeid{open.bigmodel.cn}), Kimi through the Moonshot
open platform (\codeid{api.moonshot.cn}), and GPT through an OpenAI-compatible chat-completions API.
Table~\ref{tab:dates} gives the collection dates, and Table~\ref{tab:finqa-quality} details per-model truncations, JSON/schema
failures, normalization errors, and three-way ties on the 1,047-question FinQA main split.
\begin{table}[t]
\centering\small
\setlength{\tabcolsep}{4pt}
\begin{adjustbox}{max width=\linewidth}
\begin{tabular}{llrrrrr}
\toprule
Model & Group & Trunc. & JSON & Norm & 3-ties & Inc. \\
\midrule
\multirow{4}{*}{Qwen} & Single & 1 & 1 & 6 & -- & -- \\
 & Vote & 0 & 10 & 19 & 87 & 11 \\
 & Disc. R1 & 3 & 7 & 18 & 83 & 8 \\
 & Disc. R2 & 1 & 9 & 18 & 4 & 8 \\
\midrule
\multirow{4}{*}{DeepSeek} & Single & 0 & 0 & 30 & -- & -- \\
 & Vote & 0 & 0 & 84 & 51 & 34 \\
 & Disc. R1 & 0 & 0 & 89 & 59 & 32 \\
 & Disc. R2 & 0 & 2 & 72 & 5 & 24 \\
\midrule
\multirow{4}{*}{GLM} & Single & 0 & 0 & 10 & -- & -- \\
 & Vote & 0 & 0 & 36 & 69 & 14 \\
 & Disc. R1 & 0 & 1 & 29 & 75 & 9 \\
 & Disc. R2 & 0 & 0 & 22 & 11 & 7 \\
\midrule
\multirow{4}{*}{Kimi} & Single & 0 & 0 & 26 & -- & -- \\
 & Vote & 0 & 0 & 70 & 7 & 24 \\
 & Disc. R1 & 0 & 2 & 70 & 11 & 25 \\
 & Disc. R2 & 0 & 0 & 63 & 2 & 20 \\
\midrule
\multirow{4}{*}{GPT} & Single & 0 & 4 & 23 & -- & -- \\
 & Vote & 0 & 11 & 76 & 1 & 30 \\
 & Disc. R1 & 0 & 9 & 78 & 2 & 29 \\
 & Disc. R2 & 0 & 0 & 85 & 0 & 28 \\
\bottomrule
\end{tabular}
\end{adjustbox}
\caption{FinQA main-split ($n=1{,}047$) response quality and tie counts under L2 normalization. All 1,047 single slots and 3,141 vote/discussion slots completed except GPT Disc.\ R2 (3,138/3,141; one item missing round~2). Trunc.: non-\texttt{stop} finish reason; JSON: malformed/schema-invalid JSON; Norm: unparsable numeric/unit answer; 3-ties: valid three-way distinct ties; Inc.: no-majority questions with $<3$ valid draws.}
\label{tab:finqa-quality}
\end{table}

\begin{table}[ht]
\centering\small
\begin{tabular}{lll}
\toprule
Model & Dev & Test \\
\midrule
qwen3.8-flash & Nov 13 & Nov 16 \\
deepseek-flash & Nov 13 & Nov 6 \\
glm-5.3 & Nov 13 & Nov 16--17 \\
kimi-k3.1-pro & Nov 13--14 & Nov 17--19 \\
gpt-6.1-sol & Nov 14--15 & Nov 11, 12, 14 \\
\bottomrule
\end{tabular}
\caption{Collection dates in 2026 (UTC+8), from the request timestamps in the logs.}
\label{tab:dates}
\end{table}

\section{Cost Details}
\label{app:cost}
\begin{table*}[tbp]
\centering\small
\setlength{\tabcolsep}{4pt}
\begin{adjustbox}{max width=\linewidth}
\begin{tabular}{llrrrrcc}
\toprule
Benchmark & Rule & Acc. (\%) & $\Delta$ vs.\ B$^*$ (pt) & Holm $p$ & No-cache cost (\% B$^*$) [95\% CI] & Cap ok & Pass \\
\midrule
\multirow{5}{*}{FinQA (L0)} & P1 & 62.85 & $-$1.81 & 0.335 & 46.1 [44.4, 48.0] & -- & -- \\
 & P2 & 62.08 & $-$2.58 & 0.679 & 34.9 [34.6, 35.2] & -- & -- \\
 & P3 & 61.32 & $-$3.34 & 0.679 & 37.4 [36.8, 38.2] & -- & -- \\
 & S1 & 64.57 & $-$0.10 & 0.563 & 327.4 [322.0, 333.1] & -- & -- \\
\rowcolor{posbg} & S2 & 63.51 & $-$1.15 & 0.017 & 48.5 [45.8, 51.4] & \textcolor{passcol}{\checkmark} & \textcolor{passcol}{\checkmark} \\
\midrule
\multirow{5}{*}{FinQA (L2)} & P1 & 85.29 & $-$3.25 & 1.000 & 46.1 [44.4, 48.0] & -- & -- \\
 & P2 & 86.34 & $-$2.20 & 0.604 & 34.9 [34.6, 35.2] & -- & -- \\
 & P3 & 85.48 & $-$3.06 & 1.000 & 37.4 [36.8, 38.2] & -- & -- \\
 & S1 & 89.88 & +1.34 & 0.050 & 327.4 [322.0, 333.1] & -- & -- \\
\rowcolor{posbg} & S2 & 88.35 & $-$0.19 & $<$0.001 & 48.5 [45.8, 51.4] & \textcolor{passcol}{\checkmark} & \textcolor{passcol}{\checkmark} \\
\midrule
\multirow{5}{*}{TAT-QA (T2)} & P1 & 87.77 & $-$0.58 & 0.017 & 40.8 [39.5, 42.3] & -- & -- \\
 & P2 & 89.06 & +0.72 & 0.002 & 35.6 [35.3, 35.9] & -- & -- \\
 & P3 & 88.78 & +0.43 & 0.004 & 36.8 [36.1, 37.4] & -- & -- \\
 & S1 & 90.65 & +2.30 & 0.006 & 330.0 [322.5, 338.1] & -- & -- \\
\rowcolor{posbg} & S2 & 89.35 & +1.01 & $<$0.001 & 41.6 [38.5, 44.7] & \textcolor{passcol}{\checkmark} & \textcolor{passcol}{\checkmark} \\
\bottomrule
\end{tabular}
\end{adjustbox}
\caption{No-cache full list-price sensitivity (ignoring prompt-cache discounts for all five models). B$^*$ (GLM single) no-cache cost is \$1.43$\times10^{-3}$/q on FinQA and \$0.87$\times10^{-3}$/q on TAT-QA. Without cache discounts, P1--P3 exceed the 30\% cap on both FinQA (34.9--46.1\%) and TAT-QA (35.6--40.8\%), while S2 stays under its 50\% cap (48.5\% FinQA, 41.6\% TAT-QA).}
\label{tab:nocache-routes}
\end{table*}

\begin{table}[ht]
\centering\small
\setlength{\tabcolsep}{3.5pt}
\begin{adjustbox}{max width=\linewidth}
\begin{tabular}{lrrrr}
\toprule
Model & Slots & No cache & With cache & Excluded \\
\midrule
Qwen & 11,470 & 1.91 (12.77) & 1.23 (8.21) & 0.00 (0.02) \\
DeepSeek & 11,470 & 2.08 (13.94) & 0.74 (4.94) & 0.00 (0.00) \\
GLM & 11,470 & 17.11 (114.53) & 9.74 (65.19) & 0.01 (0.07) \\
Kimi & 11,470 & 42.93 (287.32) & 24.87 (166.44) & 0.02 (0.12) \\
GPT & 11,467 & 31.29 (209.39) & 20.03 (134.06) & 0.46 (3.10) \\
\bottomrule
\end{tabular}
\end{adjustbox}
\caption{Total test-set cost in USD (CNY in parentheses, at 6.6929 CNY/USD) over all 1,147 questions and three methods. ``No cache'' prices every input
token at the full rate. ``Excluded'' is the priced cost of calls not used in any result (early failures, calls before
a question was re-collected, duplicate returns). GPT reports cache fields on 4,642 of its slots; missing fields count
as no cache.}
\label{tab:cost}
\end{table}
Table~\ref{tab:cost} gives the totals. Each model needs 11,470 call slots on test (1 + 3 + 6 calls per question). GPT misses the three round-2 calls of one
discussion question. Without cache discounts, GPT single costs $\$2.69\times10^{-3}$ (18.02$\times10^{-3}$ CNY) instead of
$\$1.92\times10^{-3}$ (12.87$\times10^{-3}$ CNY) per question. Table~\ref{tab:nocache-routes} evaluates all five cascades
without prompt-cache discounts across all models on both FinQA (L0/L2) and TAT-QA (T2): P1--P3 all exceed the 30\% cap
(34.9--46.1\% FinQA, 35.6--40.8\% TAT-QA) and S1 jumps to 327.4--330.0\% (exceeding Kimi single), while S2 remains under
its 50\% cap (48.5\% FinQA, 41.6\% TAT-QA).

\section{Freezing and the M3 Fix}
\label{app:freeze}
We froze the analysis plan before the main test-set cascade analysis, on 2026-11-15.
On 2026-11-16 at 00:53 (UTC+8) the dev selection was run and the SHA-256
hashes of the plan, the selection script and the selected-rule file were recorded in a timestamped execution log.
{\raggedright
\begin{itemize}
\item Plan: \texttt{874e6aed\ldots 3c2d82}.
\item Original rule file (2026-11-16): \texttt{9649bf19\ldots 4b7284}.
\item Rule file after the M3 fix (2026-11-19): \texttt{694289d7\ldots 8edb}.
\end{itemize}
\par}
The local execution record preserves the full hashes. The original M3 implementation discarded invalid votes and accepted two
matching valid votes; the plan requires escalation whenever any vote is invalid. After the fix, 9 of 160 rules still
meet the primary cost cap on dev, and the same five rules and the same baseline are selected.
Table~\ref{tab:m3fix} shows that no test decision changes.
\begin{table}[t]
\centering\small
\setlength{\tabcolsep}{3.5pt}
\begin{adjustbox}{max width=\linewidth}
\begin{tabular}{lllll}
\toprule
Rule & Correct & Cost (\%) & Holm $p$ & Decision \\
\midrule
P1 & 654 $\rightarrow$ 658 & 21.4 $\rightarrow$ 22.3 & 0.625 $\rightarrow$ 0.335 & fail $\rightarrow$ fail \\
P2 & 650 $\rightarrow$ 650 & 22.6 $\rightarrow$ 22.7 & 0.679 $\rightarrow$ 0.679 & fail $\rightarrow$ fail \\
P3 & 642 $\rightarrow$ 642 & 23.1 $\rightarrow$ 23.2 & 0.679 $\rightarrow$ 0.679 & fail $\rightarrow$ fail \\
S1 & 681 $\rightarrow$ 676 & 181.0 $\rightarrow$ 185.0 & 0.347 $\rightarrow$ 0.563 & fail $\rightarrow$ fail \\
S2 & 665 $\rightarrow$ 665 & 40.9 $\rightarrow$ 40.9 & 0.017 $\rightarrow$ 0.017 & pass $\rightarrow$ pass \\
\bottomrule
\end{tabular}
\end{adjustbox}
\caption{Main-split results under the original and the corrected M3 implementation (original $\rightarrow$ corrected). Correct out of 1,047; cost relative to B$^*$.}
\label{tab:m3fix}
\end{table}

\section{Test Information Seen Before Freezing}
\label{app:prior}
Before the plan was frozen we had seen:
(1) accuracy and cost of DeepSeek's three fixed methods on all 1,147 test questions, accuracy of GPT's three fixed
methods, and a per-question comparison of the two models' single answers;
(2) per-question results of both models on the 100-question pilot subset and simulated results of a few cascades on
it (these questions are removed from the main split);
(3) DeepSeek same-model cascades on the full test set, including that single-answer accuracy was 68.4\% when its three
vote samples agreed and 47.2\% when they did not. This result influenced signals A2 and A3. The 50\% cap was also set after reviewing dev results, so we report S2 as exploratory.

\section{Contamination Check}
\label{app:contamination}
FinQA has been public since 2021, so its test questions may appear in model training data. We ran a
perturbation check with DeepSeek single answers (same prompt, temperature 0, 512 output tokens) on 150 test
questions whose programs could be re-executed safely. Each perturbed question keeps the table layout, row
labels, units and question text, and changes at least one cell that enters the reference program; the new gold
answer is the original program run on the new values. In 103 questions we perturbed a single operand and
updated any dependent totals, in 32 we scaled all non-percentage values by a common factor, and 15 come from an
earlier pilot built the same way. Identity checks on row and column totals were run when the questions were built, and we recorded the skipped candidates
and the reasons for exclusion. Questions were taken in a fixed order from the 163 eligible ones without
looking at model correctness.

After the run, a manual check of the constructions found one perturbed question whose table total was no longer
consistent with its parts. We then scanned all 150 tables automatically: a construction is excluded if a
perturbed cell belongs to a row or column sum that holds in the original table but fails after perturbation.
The rule uses only the tables, not model outputs. It excludes 10 questions, on 7 of which DeepSeek's perturbed
answer was scored correct. A manual check of 34 constructions (30 drawn at random and four whose recomputed answers had been corrected
offline) rejected two, both for a broken table total and both among the 10 excluded by the scan; the other 32
were confirmed for the perturbation, table consistency, the recomputed answer and its unit.

On the 140 retained questions DeepSeek answered 106 originals (75.7\%) and 102 perturbed versions (72.9\%)
correctly, a drop of 2.9 points. Eleven questions flipped from correct to wrong and seven from wrong to correct
(exact McNemar $p=0.48$); two of the 11 repeat the answer to the original question. On all 150 constructions
the figures are 76.7\% and 72.7\% ($p=0.26$). The drop is small and not distinguishable from sampling noise at
this size. The eligible subset is easier than the full test set, and the check covers one model.

\section{Dev Results}
\label{app:dev}
\begin{table}[t]
\centering\small
\begin{adjustbox}{max width=\linewidth}
\begin{tabular}{llrrr}
\toprule
Model & Method & Correct & Acc. (\%) & Cost \\
\midrule
Qwen & Single & 529 & 59.91 & 0.14 \\
Qwen & Vote & 500 & 56.63 & 0.31 \\
DeepSeek & Single & 516 & 58.44 & 0.09 \\
DeepSeek & Vote & 496 & 56.17 & 0.19 \\
GLM & Single & 566 & 64.10 & 1.40 \\
GLM & Vote & 546 & 61.83 & 2.35 \\
Kimi & Single & 546 & 61.83 & 3.69 \\
Kimi & Vote & 543 & 61.49 & 6.24 \\
GPT & Single & 545 & 61.72 & 2.33 \\
GPT & Vote & 541 & 61.27 & 5.94 \\
\bottomrule
\end{tabular}
\end{adjustbox}
\caption{Fixed methods on FinQA dev (883 questions), used to choose B$^*$ and the cascade rules. Cost in $10^{-3}$ USD per question (6.6929 CNY/USD). Discussion was not run on dev.}
\label{tab:dev}
\end{table}

\begin{table*}[tbp]
\centering\small
\setlength{\tabcolsep}{3pt}
\begin{adjustbox}{max width=\linewidth}
\begin{tabular}{llrlrll}
\toprule
Setting & Rule / Router & Acc. (\%) & $\Delta$ vs.\ GLM single [95\% CI] & Cost (\%) & $\Delta$NV ($k_{\mathrm{err}}{=}5$) [95\% CI] & Note \\
\midrule
\multicolumn{7}{l}{\emph{Panel A: L2-ordered dev-to-test Pareto rules (FinQA $n=1{,}047$, excluding inverted Qwen$\rightarrow$DeepSeek chains)}} \\
\rowcolor{negbg}Dev $\le$30\% (P1) & DeepSeek $\rightarrow$ GLM (M3) & 85.29 & $-$3.25 [$-$5.16, $-$1.34] & 22.3 & $-$17.2 [$-$27.9, $-$6.4] & 25.6\% dev \\
Dev $\le$40\% & Qwen $\rightarrow$ GLM (M3) & 87.97 & $-$0.57 [$-$2.20, +1.05] & 32.9 & $-$2.3 [$-$11.4, +6.8] & 36.4\% dev \\
Dev $\le$50\% & Qwen $\rightarrow$ GPT (M3) & 87.87 & $-$0.67 [$-$2.48, +1.05] & 37.6 & $-$2.9 [$-$13.1, +6.8] & 45.2\% dev \\
Dev $\le$70\% & Qwen $\rightarrow$ GLM $\rightarrow$ Kimi (M3) & 88.16 & $-$0.38 [$-$2.20, +1.34] & 46.9 & $-$1.4 [$-$11.6, +8.3] & 58.4\% dev \\
Dev $\le$100\% & Qwen $\rightarrow$ GLM $\rightarrow$ Kimi (A2) & 88.83 & +0.29 [$-$1.34, +1.91] & 73.6 & +2.0 [$-$7.1, +11.1] & 83.7\% dev \\
\rowcolor{posbg}Min. $\Delta$NV$>0$ & Qwen $\rightarrow$ GLM $\rightarrow$ GPT (O3) & 90.26 & +1.72 [+0.10, +3.34] & 120.2 & \textbf{+9.4 [+0.2, +18.5]} & Pareto \\
\midrule
\multicolumn{7}{l}{\emph{Panel B: Zero-API-cost 1-call learned feature router (Qwen single $\rightarrow$ GLM single, FinQA $n=1{,}047$)}} \\
Cap 25\% & Qwen 1-call $\rightarrow$ GLM & 88.35 & $-$0.19 [$-$1.81, +1.43] & 25.2 & $-$0.0 [$-$9.2, +9.1] & 13.6\% esc \\
Cap 30\% & Qwen 1-call $\rightarrow$ GLM & 88.92 & +0.38 [$-$1.24, +1.91] & 30.0 & +3.1 [$-$6.0, +11.7] & 17.9\% esc \\
Cap 40\% & Qwen 1-call $\rightarrow$ GLM & 89.21 & +0.67 [$-$0.76, +2.10] & 40.7 & +4.6 [$-$3.5, +12.6] & 28.0\% esc \\
Cap 50\% & Qwen 1-call $\rightarrow$ GLM & 89.40 & +0.86 [$-$0.38, +2.10] & 53.8 & +5.5 [$-$1.5, +12.4] & 40.8\% esc \\
\midrule
\multicolumn{7}{l}{\emph{Panel C: Offline CoT / Thinking cascades (matched 300-question subset vs.\ GLM plain single 87.00\%)}} \\
300-q offline & Qwen CoT A2 $\rightarrow$ GLM Plain & 89.00 & +2.00 [$-$0.67, +4.67] & 44.0 & +12.0 [$-$2.9, +27.0] & 12.7\% esc \\
300-q offline & Qwen CoT M3 $\rightarrow$ GLM Plain & 89.00 & +2.00 [$-$1.00, +5.00] & 50.2 & +11.9 [$-$4.9, +28.8] & 4.0\% esc \\
\rowcolor{posbg}300-q offline & Qwen CoT A3 $\rightarrow$ GLM Plain & 89.33 & +2.33 [$-$0.00, +5.00] & 66.6 & \textbf{+13.6 [+0.4, +28.5]} & 20.3\% esc \\
300-q offline & Qwen CoT A2 $\rightarrow$ GPT Thinking & 89.67 & +2.67 [$-$0.33, +5.67] & 57.7 & +15.5 [$-$1.2, +32.4] & 12.7\% esc \\
300-q offline & DeepSeek CoT A2 $\rightarrow$ GLM Plain & 86.33 & $-$0.67 [$-$4.00, +2.67] & 47.4 & $-$3.0 [$-$21.7, +15.6] & 26.0\% esc \\
300-q offline & DeepSeek Thinking A2 $\rightarrow$ GPT Thinking & 88.67 & +1.67 [$-$1.67, +5.00] & 84.0 & +9.6 [$-$9.2, +28.4] & 18.7\% esc \\
\bottomrule
\end{tabular}
\end{adjustbox}
\caption{Extended cascade diagnostics under post-hoc L2 scoring. Panel A excludes inverted Qwen$\rightarrow$DeepSeek chains and selects the top dev rule per cost cap; only cascades above 100\% GLM cost achieve strictly positive net-value CIs. Panel B trains an L2-regularized logistic router on FinQA dev ($n=883$) using question, table, and Qwen single-call operand-grounding features: at 30\% cost it outperforms 3-call M3 cascades (+2.6 to +3.6~pt) yet remains statistically indistinguishable from GLM single. Panel C replays CoT and Thinking logs on the 300-question subset (87.00\% GLM plain single, \$1.36$\times10^{-3}$/q).}
\label{tab:cascades-extended}
\end{table*}

Table~\ref{tab:dev} gives the fixed methods on dev. GLM single is the most accurate (64.10\%) and becomes
\Bstar{}; its dev cost, $\$1.40\times10^{-3}$ (9.34$\times10^{-3}$ CNY) per question, sets the 30\% cap at
$\$0.42\times10^{-3}$ (2.80$\times10^{-3}$ CNY).

\paragraph{Offline operand-grounding check and detector ceiling.}
To verify whether lightweight evidence checks can rescue cheap cascades without extra calls, we checked cheap-model
vote operands on FinQA dev ($n=883$, frozen scorer) and forced escalation whenever any reported operand was absent from
the evidence text/table or failed arithmetic recomputation to the stated answer. Table~\ref{tab:dev-opcheck} shows that
across P1, P2, and S2, grounding raises accuracy by at most $+6$ questions (P1: $537\to 543$, $60.82\%\to 61.49\%$, vs.\
GLM 64.10\%) while inflating P1 cost from 25.6\% to 36.2\% of GLM single; P2 and S2 lose 3 and 2 net items from false
escalations. Moreover, even an oracle detector catching all accepted wrong answers could repair at most 60/300 (P1) or
32/229 (S2) via GLM single.
\begin{table}[ht]
\centering\small
\setlength{\tabcolsep}{2.8pt}
\begin{adjustbox}{max width=\linewidth}
\begin{tabular}{lrrrrrr}
\toprule
Rule & Acc.\ (\%) & Cost (\%) & Flag W & Flag R & Wr.\ acc. & GLM fix \\
\midrule
P1 & 60.82$\to$61.49 & 25.6$\to$36.2 & 43 (15) & 48 (9) & 300 & 60 \\
P2 & 60.48$\to$60.14 & 22.8$\to$23.4 & 38 (6) & 44 (9) & 272 & 33 \\
S2 & 63.31$\to$63.08 & 42.6$\to$48.3 & 22 (3) & 26 (5) & 229 & 32 \\
\bottomrule
\end{tabular}
\end{adjustbox}
\caption{Offline operand-grounding and recomputation filter on FinQA dev (883 items, L0; Section~\ref{sec:cascade-results}).
Flag W / Flag R: wrong accepted answers flagged (parentheses: repaired by the strong model) and right accepted
answers falsely escalated (parentheses: broken by the strong model). Wr.\ acc.\ and GLM fix: total wrong answers accepted by the
first level and the upper bound fixable by escalating to the strong model.}
\label{tab:dev-opcheck}
\end{table}

\paragraph{L2-ordered Pareto cascades, 1-call feature router, and CoT/thinking offline cascades.}
Table~\ref{tab:cascades-extended} reports three post-hoc L2 extensions: (A) dev rules ordered by L2 accuracy/cost (no Qwen$\to$DeepSeek), (B) an L2 logistic router on FinQA dev ($n=883$) using question, table, and Qwen grounding features, and (C) 300-question CoT/Thinking replays.

\section{Results on All 1,147 Test Questions}
\label{app:full}
\begin{figure}[t]
  \centering
  \includegraphics[width=\columnwidth]{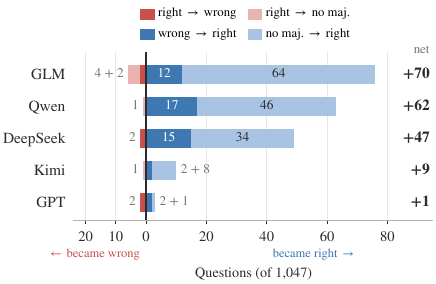}
  \caption{Per-model round-1 to round-2 correctness changes of discussion on the main split under post-hoc L2
  (counts from Table~\ref{tab:transitions}). Grey numbers label segments too short to annotate; the right column gives
  the net change in correct answers. No-majority-to-wrong changes are omitted.}
  \label{fig:transitions}
\end{figure}

The full split includes the 100 pilot items shown to the team before freezing. We report it as a sensitivity
alongside the main split. Table~\ref{tab:fixed-full} reports L2 accuracy on all 1,147 items, and
Table~\ref{tab:routes-full} reports cascade results under both L0 and L2; under both scorers, all three primary
rules again fail and S2 again meets its exploratory criterion (Tables~\ref{tab:fixed-full}--\ref{tab:transitions-full};
Figure~\ref{fig:transitions} plots the main-split discussion changes).
\paragraph{Reconciling Eq.~(\ref{eq:discuss}) fallback vs.\ legacy all-invalid fallback.}
An earlier FinQA script fell back to round~1 only when all three round-2 calls were invalid (legacy counts:
5, 21, 4, 20, 27 on main\_1047), missing C$\rightarrow\varnothing$ items (1, 0, 4, 1, 0 under L2; 1, 0, 3, 1, 0 under L0).
Aligning FinQA with Eq.~(\ref{eq:discuss}) and TAT-QA yields exact Eq.~(\ref{eq:discuss}) fallback counts of 12, 29, 18, 22, 28
and lifts L2 main\_1047 discussion by $+1$ Qwen ($913\to 914$), $+4$ GLM ($945\to 949$), and $+1$ Kimi ($933\to 934$);
full\_1147 shifts identically ($998\to 999$, $1034\to 1038$, $1021\to 1022$). Tables~\ref{tab:fixed}, \ref{tab:fixed-full},
\ref{tab:transitions-full}, \ref{tab:netvalue}, \ref{tab:netvalue-all}, and \ref{tab:subset} report Eq.~(\ref{eq:discuss})
throughout (Table~\ref{tab:adjudication} uses legacy fallback at all four scorer settings to isolate scorer effects).
\begin{table}[t]
\centering\small
\setlength{\tabcolsep}{4pt}
\begin{adjustbox}{max width=\linewidth}
\begin{tabular}{llrrrrrr}
\toprule
Model & Method & Correct & Acc. (\%) & Tie fb.$^\dagger$ & Plu.$^\ddagger$ & Cost & $\times$single \\
\midrule
Qwen & Single & 972 & 84.74 & -- & -- & 0.15 & 1.00$\times$ \\
 & Vote & 930 & 81.08 & 84.57 & 85.00 & 0.30 & 2.00$\times$ \\
 & Discussion & 999 & 87.10 & -- & -- & 0.62 & 4.19$\times$ \\
\midrule
DeepSeek & Single & 948 & 82.65 & -- & -- & 0.10 & 1.00$\times$ \\
 & Vote & 911 & 79.42 & 81.60 & 82.13 & 0.17 & 1.76$\times$ \\
 & Discussion & 963 & 83.96 & -- & -- & 0.37 & 3.79$\times$ \\
\midrule
\rowcolor{refbg}\textbf{GLM} & \textbf{Single} & \textbf{1,013} & \textbf{88.32} & -- & -- & \textbf{1.36} & \textbf{1.00$\times$} \\
 & Vote & 964 & 84.05 & 89.19 & 89.97 & 2.14 & 1.57$\times$ \\
 & Discussion & 1,038 & 90.50 & -- & -- & 4.99 & 3.66$\times$ \\
\midrule
Kimi & Single & 1,016 & 88.58 & -- & -- & 3.75 & 1.00$\times$ \\
 & Vote & 1,003 & 87.45 & 87.62 & 88.14 & 6.28 & 1.67$\times$ \\
 & Discussion & 1,022 & 89.10 & -- & -- & 11.65 & 3.11$\times$ \\
\midrule
GPT & Single & 1,015 & 88.49 & -- & -- & 1.97 & 1.00$\times$ \\
 & Vote & 1,017 & 88.67 & 88.67 & 88.93 & 5.55 & 2.81$\times$ \\
 & Discussion & 1,014 & 88.40 & -- & -- & 9.94 & 5.04$\times$ \\
\bottomrule
\end{tabular}
\end{adjustbox}
\caption{Fixed methods on all 1,147 test questions under post-hoc L2 (supplementary). Cost in $10^{-3}$ USD. Discussion uses Eq.~(\ref{eq:discuss}); $^\dagger$tie fallback and $^\ddagger$plurality as in Table~\ref{tab:fixed}. Per-question oracle (cheapest correct fixed method for each question): 1,097/1,147 (95.64\%).}
\label{tab:fixed-full}
\end{table}

\begin{table*}[tbp]
\centering\small
\setlength{\tabcolsep}{4.5pt}
\begin{adjustbox}{max width=\linewidth}
\begin{tabular}{lllrlrlrrc}
\toprule
Rule & Chain & Signal & Acc. (\%) & $\Delta$ vs.\ B$^*$ (pt) [95\% CI] & Holm $p$ & Cost (\% of B$^*$) [95\% CI] & Cap & Esc.\ (\%) & Pass \\
\midrule
\multicolumn{10}{l}{\emph{L0 (prespecified scorer)}} \\
P1 & DeepSeek $\rightarrow$ GLM & M3 & 63.47 & $-$1.83 [$-$3.66, +0.00] & 0.326 & 22.9 [21.0, 24.8] & 30 & 9.3 & -- \\
P2 & Qwen $\rightarrow$ DeepSeek & M3 & 62.86 & $-$2.44 [$-$4.45, $-$0.44] & 0.572 & 22.6 [22.1, 23.2] & 30 & 10.0 & -- \\
P3 & Qwen $\rightarrow$ DeepSeek (vote) & M3 & 61.99 & $-$3.31 [$-$5.32, $-$1.31] & 0.616 & 23.2 [22.6, 23.7] & 30 & 10.0 & -- \\
S1$^\dagger$ & GLM $\rightarrow$ Kimi & M3 & 65.04 & $-$0.26 [$-$1.83, +1.31] & 0.645 & 186.4 [180.2, 193.0] & 275 & 9.5 & -- \\
\rowcolor{posbg}S2 (expl.) & Qwen $\rightarrow$ GLM & A2 & 64.43 & $-$0.87 [$-$2.35, +0.61] & 0.004 & 41.0 [38.3, 43.6] & 50 & 25.0 & \textcolor{passcol}{\checkmark} \\
\midrule
\multicolumn{10}{l}{\emph{Post-hoc L2}} \\
P1 & DeepSeek $\rightarrow$ GLM & M3 & 85.18 & $-$3.14 [$-$4.97, $-$1.31] & 1.000 & 22.9 [21.0, 24.8] & 30 & 9.3 & -- \\
P2 & Qwen $\rightarrow$ DeepSeek & M3 & 86.14 & $-$2.18 [$-$4.01, $-$0.35] & 0.555 & 22.6 [22.1, 23.2] & 30 & 10.0 & -- \\
P3 & Qwen $\rightarrow$ DeepSeek (vote) & M3 & 85.27 & $-$3.05 [$-$4.97, $-$1.13] & 1.000 & 23.2 [22.6, 23.7] & 30 & 10.0 & -- \\
S1$^\dagger$ & GLM $\rightarrow$ Kimi & M3 & 89.45 & +1.13 [$-$0.35, +2.53] & 0.067 & 186.4 [180.2, 193.0] & 275 & 9.5 & -- \\
\rowcolor{posbg}S2 (expl.) & Qwen $\rightarrow$ GLM & A2 & 88.32 & +0.00 [$-$1.31, +1.31] & $<$0.001 & 41.0 [38.3, 43.6] & 50 & 25.0 & \textcolor{passcol}{\checkmark} \\
\bottomrule
\end{tabular}
\end{adjustbox}
\caption{Cascade test on all 1,147 test questions (supplementary; same rules and procedure as Table~\ref{tab:routes}).}
\label{tab:routes-full}
\end{table*}

\begin{table*}[tbp]
\centering\small
\begin{adjustbox}{max width=\linewidth}
\begin{tabular}{lrrrrrrrrrrr}
\toprule
Model & $n$ & C$\rightarrow$C & C$\rightarrow$W & C$\rightarrow$$\varnothing$ & W$\rightarrow$C & W$\rightarrow$W & W$\rightarrow$$\varnothing$ & $\varnothing$$\rightarrow$C & $\varnothing$$\rightarrow$W & $\varnothing$$\rightarrow$$\varnothing$ & Fallback \\
\midrule
Qwen & 1,047 & 850 & 0 & 1 & 17 & 86 & 2 & 46 & 36 & 9 & 12 \\
DeepSeek & 1,047 & 833 & 2 & 0 & 15 & 104 & 2 & 34 & 30 & 27 & 29 \\
GLM & 1,047 & 869 & 2 & 4 & 12 & 74 & 2 & 64 & 8 & 12 & 18 \\
Kimi & 1,047 & 923 & 0 & 1 & 2 & 85 & 0 & 8 & 7 & 21 & 22 \\
GPT & 1,046 & 925 & 2 & 0 & 2 & 86 & 1 & 1 & 2 & 27 & 28 \\
\bottomrule
\end{tabular}
\end{adjustbox}
\caption{Full round-1 to round-2 transitions of discussion on the main split (C = correct, W = wrong, $\varnothing$ = no valid majority). Fallback = questions where round~2 had no valid majority (C$\rightarrow\varnothing$ + W$\rightarrow\varnothing$ + $\varnothing\rightarrow\varnothing$) and Eq.~(\ref{eq:discuss}) fell back to round~1 (aligned with TAT-QA Table~\ref{tab:tatqa-transitions-full}; legacy all-invalid round-2 counts are 5, 21, 4, 20, 27).}
\label{tab:transitions-full}
\end{table*}

\section{Error Co-occurrence}
\label{app:errors}
Table~\ref{tab:errors} counts paired single-answer correctness under post-hoc L2 ($\phi=0.45$--$0.57$ across
non-Kimi/GPT pairs; $0.75$ between Kimi and GPT). Separately, for the operand-replay attribution analysis on the 1,798
residual errors after rounding-aware scoring, we exclude answers accepted by the rounding replay and execute the FinQA
reference program with decimal arithmetic. We require consistency with the stored execution result and the reference answer or its display
precision. We match replayed results to normalized logged outputs using the frozen numerical tolerance.
The original tests match 146 errors through a single reported-operand substitution and 63 through a
one-step formula change with reported operands compatible with the reference.

We refine an original match when every matching transformation supports the same subtype. The scale/unit
subtype requires a scale difference consistent with the question's unit context or a factor of 100 with an
explicit percent operand. The sign/direction subtype covers negated operands and operand swaps that negate
the program result. An adjacent-cell subtype requires uniquely located numerical cells, one row or column
apart on the same axis. For example, one response reports 2016 net sales (13,981.9) in place of 2017 net sales
(12,988.7). Substituting that denominator yields 16.64\% after rounding.
Other original matches retain their single-substitution or one-step formula labels.

For previously unmatched numeric responses, we test final-output sign and scale changes with compatible
reported operands. Scale factors are derived from the question's quantity context or the percent-to-ratio
conversion. We also replay pairs of substitutions at distinct slots using two distinct reported operand entries.
Each substitution must fail on its own, and the reported values must cover the other nontrivial reference
operands. If multiple new categories match, the response stays unattributed. The actual operations used by the
model remain unobserved.

Of the 1,475 unattributed errors, 861 fail the reference-program or scoring-context checks, 101 lack a
usable final answer, and 513 have insufficient evidence for a tested transformation. The last group includes
31 unconfirmed near-value arithmetic candidates. The original jointly wrong and discussion counts use the
single-substitution rule. For each model pair, 16--23 jointly wrong answers have single-substitution matches for
both models, and in 15--22 of them both models replace the same reference slot with the same value. Of 113 first-round discussion responses with a single-substitution match, six become
correct in round two across the five models.
\begin{table}[t]
\centering\small
\setlength{\tabcolsep}{4pt}
\begin{adjustbox}{max width=\linewidth}
\begin{tabular}{lrrrrr}
\toprule
Pair (L / R) & Both W & Only L & Only R & Both C & $\phi$ \\
\midrule
Qwen / DeepSeek & 106 & 51 & 71 & 819 & 0.567 \\
Qwen / GLM & 78 & 79 & 42 & 848 & 0.504 \\
Qwen / Kimi & 83 & 74 & 35 & 855 & 0.552 \\
Qwen / GPT & 73 & 84 & 43 & 847 & 0.474 \\
DeepSeek / GLM & 77 & 100 & 43 & 827 & 0.454 \\
DeepSeek / Kimi & 82 & 95 & 36 & 834 & 0.500 \\
DeepSeek / GPT & 75 & 102 & 41 & 829 & 0.450 \\
GLM / Kimi & 66 & 54 & 52 & 875 & 0.498 \\
GLM / GPT & 66 & 54 & 50 & 877 & 0.503 \\
Kimi / GPT & 91 & 27 & 25 & 904 & 0.750 \\
\bottomrule
\end{tabular}
\end{adjustbox}
\caption{Single-answer error co-occurrence on the main split. $\phi$ is the Pearson correlation of the two error indicators.}
\label{tab:errors}
\end{table}

\section{Human Timing Study}
\label{app:human}
Participants were seven economics, finance and accounting students (six third- or fourth-year undergraduates
and one graduate student). Questions were drawn with a fixed seed from a 50-question pool of FinQA dev and stratified by the number of operations (seven one-step,
four two-step, one with three or more) and by evidence source (seven table only, three text only, two both).
All participants saw the same 12 questions in a different order, after one warm-up question.
Timing ran from the moment the question appeared to the submission of a final number and included reading, locating
numbers, computing and checking.
Internet, help from others, answer keys and AI tools were not allowed.
Answers were scored with the model tolerance (relative error at most 0.5\%, absolute error at most 0.01 near zero).
Of 84 records, we removed 6 under 20 seconds and 3 above $3\times$ the upper quartile (4.64 minutes), leaving 75 (median 1.17 minutes, 81.3\% accuracy).
Median time rises with the number of steps: 1.10, 1.17 and 1.67 minutes for one, two and three or more steps.
Comparing a recorded answer with the gold answer shown next to it took a median of 0.735 seconds per record
(two reviewers, 168 checks, timed with a stopwatch); this measures grading against a key, not checking an answer
without one.
Without question T03, whose gold answer is disputed, 69 records remain, with 82.6\% accuracy and a median of 1.13
minutes.

\paragraph{Wage scenarios.}
The cost of a human answer is $T_h/60 \times P$, where $T_h$ is the median time in minutes and $P$ the hourly
labour cost.
We derive $P$ from public salary data as annual salary $/\,2{,}000$ hours $\times\,1.35$, where 1.35 is our estimate of
the employer's additional cost for social insurance and housing fund, and 2,000 working hours per year is a model
assumption.
\begin{itemize}
\item Low, \$14.16/h (94.8 CNY/h): average 2025 wage in private urban units in finance, 140,451 CNY/yr
\citep{nbs2026wages}.
\item Base, \$21.30/h (142.5 CNY/h): average 2025 wage in non-private urban units in finance, 211,164 CNY/yr
\citep{nbs2026wages}.
\item High, \$32.57/h (218.0 CNY/h): average advertised salary of financial-analysis positions in Beijing on
Liepin, 26,917 CNY/month over 68,188 postings \citep{liepin2026analyst} (used only as an upper scenario).
\end{itemize}
With $T_h = 1.13$ minutes (main comparison without T03) these give \$0.27, \$0.40, and \$0.61 (1.79, 2.68, and 4.11 CNY)
per question.

\section{Human Answer Check and L2 Scorer Audit}
\label{app:adjudication}
\begin{table*}[tbp]
\centering\small
\setlength{\tabcolsep}{3pt}
\begin{adjustbox}{max width=\linewidth}
\begin{tabular}{lrrrrrrrrrrrr}
\toprule
 & \multicolumn{3}{c}{Frozen (L0)} & \multicolumn{3}{c}{+ gold audit (L1)} & \multicolumn{3}{c}{Post-hoc L2} & \multicolumn{3}{c}{L2, no ambiguous} \\
\cmidrule(lr){2-4}\cmidrule(lr){5-7}\cmidrule(lr){8-10}\cmidrule(lr){11-13}
Model & Single & Vote & Disc. & Single & Vote & Disc. & Single & Vote & Disc. & Single & Vote & Disc. \\
\midrule
Qwen & 60.55 & $-$2.29 & +1.81 & 77.36 & $-$3.53 & +1.72 & 85.00 & $-$3.82 & +2.20 & 84.93 & $-$3.74 & +2.30 \\
DeepSeek & 60.65 & $-$2.10 & +0.00 & 77.36 & $-$3.34 & $-$0.29 & 83.09 & $-$3.25 & +1.15 & 83.01 & $-$3.26 & +1.15 \\
GLM & 64.66 & $-$2.96 & +0.57 & 81.38 & $-$4.30 & +0.38 & 88.54 & $-$3.82 & +1.72 & 88.48 & $-$3.84 & +1.73 \\
Kimi & 61.60 & $-$0.10 & +0.76 & 78.89 & $-$0.48 & +0.57 & 88.73 & $-$1.05 & +0.38 & 88.68 & $-$0.96 & +0.48 \\
GPT & 62.18 & $-$0.19 & $-$0.10 & 79.27 & $-$0.19 & $-$0.19 & 88.92 & $-$0.10 & $-$0.29 & 88.87 & $-$0.10 & $-$0.29 \\
\midrule
Rule & \multicolumn{2}{c}{$\Delta$ (Holm $p$)} & Dec. & \multicolumn{2}{c}{$\Delta$ (Holm $p$)} & Dec. & \multicolumn{2}{c}{$\Delta$ (Holm $p$)} & Dec. & \multicolumn{2}{c}{$\Delta$ (Holm $p$)} & Dec. \\
\midrule
P1 & \multicolumn{2}{r}{$-$1.81 (0.335)} & fail & \multicolumn{2}{r}{$-$2.39 (0.807)} & fail & \multicolumn{2}{r}{$-$3.25 (1.000)} & fail & \multicolumn{2}{r}{$-$3.26 (1.000)} & fail \\
P2 & \multicolumn{2}{r}{$-$2.58 (0.679)} & fail & \multicolumn{2}{r}{$-$2.67 (0.807)} & fail & \multicolumn{2}{r}{$-$2.20 (0.604)} & fail & \multicolumn{2}{r}{$-$2.21 (0.613)} & fail \\
P3 & \multicolumn{2}{r}{$-$3.34 (0.679)} & fail & \multicolumn{2}{r}{$-$3.63 (0.807)} & fail & \multicolumn{2}{r}{$-$3.06 (1.000)} & fail & \multicolumn{2}{r}{$-$3.07 (1.000)} & fail \\
S1 & \multicolumn{2}{r}{$-$0.10 (0.563)} & fail & \multicolumn{2}{r}{$-$0.19 (0.607)} & fail & \multicolumn{2}{r}{+1.34 (0.050)} & fail & \multicolumn{2}{r}{+1.34 (0.049)} & \textcolor{passcol}{pass} \\
S2 & \multicolumn{2}{r}{$-$1.15 (0.017)} & \textcolor{passcol}{pass} & \multicolumn{2}{r}{$-$0.96 (0.008)} & \textcolor{passcol}{pass} & \multicolumn{2}{r}{$-$0.19 ($<$0.001)} & \textcolor{passcol}{pass} & \multicolumn{2}{r}{$-$0.19 ($<$0.001)} & \textcolor{passcol}{pass} \\
\bottomrule
\end{tabular}
\end{adjustbox}
\caption{Scorer sensitivity on the main split (1,047 questions; 1,042 without the five ambiguous ones). Fixed methods show single-answer accuracy (\%),
then change from single to vote and legacy-fallback discussion (points). Routes show accuracy difference in points from the GLM
single baseline scored the same way, Holm-adjusted $p$ in parentheses, and the test decision (same frozen rules).
L1 adds the audited gold answers of the 200 checked questions; L2 adds the uniform format rule. S2 is exploratory.}
\label{tab:adjudication}
\end{table*}

\paragraph{Post-hoc L2 audit (2026-11-27).}
After the L0 test evaluation we used three human checks to construct L2 and recorded the scorer's
SHA-256 before replay (\codeid{primary_scorer.py}, \codeid{81f830c5...977eff}).
(1) An audit by two annotators blinded to each other's judgments on 200 main-split test items---all 183 items where all five models unanimously
gave the same value (up to rounding or percent--decimal form) yet were scored wrong under L0 plus 17 additional items
where at least two models shared an L0-wrong answer (\codeid{gold_audit_200_frozen.json}, \codeid{8c4f33eb...21a3d4}): two annotators agreed on 196/200 items ($P_o=98.0\%$, Cohen's $\kappa=0.961$), and third-annotator
adjudication yielded 66 gold errors (correct answer replaces the erroneous gold and disables scale normalization on
that item), 121 format-only differences (shared model format accepted), 5 ambiguous items (both interpretations
accepted), 7 model errors, and 1 undecidable item (\codeid{ALXN/2016/page_153.pdf-2}, kept as original gold).
This sample targets potential L0 false negatives among model consensus items.
(2) A uniform format-equivalence rule applied to all non-gold-error items accepting the unrounded reference-program
result, $\times/\div 100$ percent--decimal conversions, and $10^{\pm 3, \pm 6, \pm 9}$ scale conversions. On a
50-item uniform spot check, both blind annotators agreed on all 50: 47 exact equivalents, 2 flawed questions
(\codeid{AES/2002/page_128.pdf-2}, \codeid{AWK/2014/page_121.pdf-3}), and 1 genuine unit/scale error
(\codeid{MRO/2013/page_19.pdf-1}, DeepSeek only), passing our pre-set $\le 2$ acceptance threshold. We also disclose
that \codeid{DVN/2014/page_87.pdf-2} (in the 1,047 split, outside the 300-question ablation subset) was flagged as a
published percentage-scaling error (410.08 vs.\ 4.1008 million); per our frozen protocol it was left untouched in
scoring (at most 0.10 points on 1,047 items).
(3) Re-checking 50 human-experiment references confirmed 47 reliable items and corrected 3 (\texttt{A-09},
\texttt{C-04}, \texttt{T07}); this caused 0/36 A/B/C label flips and confirmed that timing scoring already used the
corrected key (130) for \texttt{T07}, leaving all human rates unchanged. Table~\ref{tab:adjudication} traces the full scorer sensitivity from
L0 (frozen) $\to$ L1 (+200-item audit) $\to$ L2 (post-hoc) $\to$ L2 without the 5 ambiguous items ($n=1{,}042$).

\paragraph{Two-sided audit (2026-11-29).}
\label{app:twosided}
The 200-item audit only examines likely L0 false negatives. To measure L0 errors in both directions, we drew 120 items
from each of two disjoint main-split strata with a fixed seed (\codeid{random.Random(20261129)}): items where GLM single
is correct under L0 (frame 677), and items where it is wrong under L0 and that were outside the 200-item audit (frame 175).
The sampling plan and item packets were hashed (SHA-256) before annotation. In stage 1, two annotators solved each item
from its question, text, and table without seeing the gold answer, model answers, or stratum, and recorded every
acceptable reading or marked the item undecidable. In stage 2, they labelled each of up to six anonymized, deduplicated
candidate answers per item (504 in total) as correct, wrong, or undecidable. Stage-2 agreement was 405/504 (80.4\%,
Cohen's $\kappa=0.43$). A third annotator adjudicated the 120 stage-1 items and 102 stage-2 candidates flagged for review, giving 401 correct, 79 wrong, and 24 undecidable candidates. A candidate counts as correct if it
matches any reasonable reading of the item, a looser criterion than L2; for example, it accepts answers that differ from
the gold only in the sign of a percentage change. The protocol deviated from the plan in two ways: the stage-1 annotators
used different category schemes, so the planned four-way category $\kappa$ cannot be computed, and the adjudicator used
categories outside the plan (e.g., ``needs an explicit convention'', ``estimable'').
Table~\ref{tab:twosided} gives the results. Inference covers the 852 items in the two frames and excludes the 195
L0-wrong items already in the 200-item audit. Assigning all undecidable labels to either extreme leaves the GLM plurality
and discussion net-value ranges spanning zero. The 5-model plurality interval lies above zero on these 852 items, but L0 and L2
disagree on its sign over the full split, so we treat it as exploratory.
\begin{table}[t]
\centering\small
\setlength{\tabcolsep}{3pt}
\begin{adjustbox}{max width=\linewidth}
\begin{tabular}{lrr}
\toprule
L0 stratum (frame) & Human flips & Rate, \% (95\% CI) \\
\midrule
GLM correct (677) & 8/118 to wrong & 6.8 [3.5, 12.8] \\
GLM wrong, not audited (175) & 85/112 to correct & 75.9 [67.2, 82.9] \\
\midrule
GLM comparison (852 items) & $\Delta$Acc, pt & $\Delta$NV, \$/1k q \\
\midrule
Plurality vs.\ single & $+0.79$ [$-2.5$, $+4.0$] & $+3.7$ [$-14.6$, $+21.9$] \\
Discussion vs.\ single & $+2.32$ [$-0.8$, $+5.6$] & $+9.4$ [$-8.4$, $+27.7$] \\
Plurality vs.\ first draw & $-0.49$ [$-3.0$, $+1.8$] & $-4.0$ [$-18.0$, $+9.0$] \\
Tie-fallback vs.\ first draw & $-0.86$ [$-3.3$, $+1.3$] & $-6.1$ [$-20.0$, $+6.3$] \\
5-model plurality vs.\ single & $+3.49$ [$+1.2$, $+6.3$] & $+13.6$ [$+0.8$, $+29.2$] \\
\bottomrule
\end{tabular}
\end{adjustbox}
\caption{Two-sided human audit of 240 FinQA main-split items. Top: GLM single answers whose L0 label the audit reverses, with Wilson intervals over decidable items. Bottom: paired differences weighted by stratum frame size, with stratified bootstrap intervals (20,000 resamples) at $h=\$0.56$.}
\label{tab:twosided}
\end{table}

\paragraph{External execution-result reference.}
We adapt FinQA's official execution metric \citep{chen2021finqa} to logged final answers. The official
evaluator rounds program outputs to five decimal places and checks equality with the released
\texttt{exe\_ans}. We keep answer extraction and aggregation fixed, express quantity outputs in the
question's units, and apply the same comparison. GLM single reaches 27.22\% under this sensitivity.
The three 30\%-cap cascades fail non-inferiority under L0 and L2. Under the execution-result comparison,
P1 still fails, while P2 and P3 pass with Holm-adjusted $p<.001$. Table~\ref{tab:execution-ref}
reports the paired differences on 1,047 questions.
\begin{table}[ht]
\centering\small
\begin{tabular}{lrrr}
\toprule
Method vs. GLM single & L0 & L2 & Execution \\
\midrule
GLM plurality & +1.34 & +2.01 & +0.76 \\
GLM discussion (Eq.~\ref{eq:discuss}) & +0.86 & +2.10 & +0.86 \\
Five-model plurality & $-$0.57 & +2.39 & +2.10 \\
P1 & $-$1.81 & $-$3.25 & $-$1.81 \\
P2 & $-$2.58 & $-$2.20 & +0.19 \\
P3 & $-$3.34 & $-$3.06 & 0.00 \\
\bottomrule
\end{tabular}
\caption{FinQA paired accuracy differences (percentage points) under three scorers. Under the external
reference, the 95\% accuracy intervals for GLM plurality and discussion span zero.}
\label{tab:execution-ref}
\end{table}

\section{Voting and Rounding Sensitivities}
\label{app:review-sensitivity}
\begin{table*}[tbp]
\centering\small
\begin{adjustbox}{max width=\linewidth}
\begin{tabular}{llrrrrrl}
\toprule
Scorer & Model & Standalone & Strict vote & First sample & Tie fallback & Plurality & Fallback $-$ first [95\% CI] \\
\midrule
Frozen & Qwen & 60.55 & 58.26 & 60.17 & 60.94 & 61.13 & +0.76 [$-$0.19, +1.72] \\
 & DeepSeek & 60.65 & 58.55 & 59.22 & 59.89 & 60.17 & +0.67 [$-$0.29, +1.62] \\
 & GLM & 64.66 & 61.70 & 65.33 & 65.52 & 66.00 & +0.19 [$-$0.76, +1.15] \\
 & Kimi & 61.60 & 61.51 & 61.51 & 61.51 & 61.80 & +0.00 [$-$0.86, +0.86] \\
 & GPT & 62.18 & 61.99 & 61.80 & 61.99 & 62.18 & +0.19 [$-$0.29, +0.67] \\
\midrule
Post-hoc L2 & Qwen & 85.00 & 81.18 & 83.95 & 84.53 & 85.00 & +0.57 [$-$0.29, +1.43] \\
 & DeepSeek & 83.09 & 79.85 & 81.28 & 81.95 & 82.43 & +0.67 [$-$0.19, +1.53] \\
 & GLM & 88.54 & 84.72 & 89.11 & 89.78 & 90.54 & +0.67 [$-$0.19, +1.53] \\
 & Kimi & 88.73 & 87.68 & 87.68 & 87.77 & 88.25 & +0.10 [$-$0.96, +1.15] \\
 & GPT & 88.92 & 88.83 & 88.92 & 88.83 & 89.11 & $-$0.10 [$-$0.76, +0.48] \\
\bottomrule
\end{tabular}
\end{adjustbox}
\caption{Voting-policy and matched-sampling sensitivity, main split. Accuracy in percent and paired differences
in points. The first sample uses the vote settings. Tie fallback answers with agent~1 only when all three distinct
answers are valid. Plurality returns the earliest valid leader even with fewer than three valid samples.}
\label{tab:vote-sensitivity}
\end{table*}

\begin{table*}[t]
\centering\scriptsize
\setlength{\tabcolsep}{3.5pt}
\begin{tabular*}{\linewidth}{@{\extracolsep{\fill}}llrrrrrr}
\multicolumn{8}{@{}l}{\emph{(a) Fixed methods}} \\
\toprule
Split ($n$) & Model & Single (\%) & Strict vote $-$ single & Tie fb. $-$ single & Plurality $-$ single & Discussion $-$ single & MDE \\
\midrule
\multirow{5}{*}{Main L0 (1,047)} & Qwen & 60.55 & $-$2.29 [$-$3.63, $-$0.96] & +0.38 [$-$0.67, +1.53] & +0.57 [$-$0.48, +1.72] & +1.91 [+0.57, +3.25] & 1.9 \\
 & DeepSeek & 60.65 & $-$2.10 [$-$3.25, $-$0.96] & $-$0.76 [$-$1.72, +0.19] & $-$0.48 [$-$1.43, +0.48] & +0.00 [$-$1.24, +1.24] & 1.8 \\
 & GLM & 64.66 & $-$2.96 [$-$4.97, $-$0.96] & +0.86 [$-$0.86, +2.58] & +1.34 [$-$0.38, +3.06] & +0.86 [$-$0.76, +2.48] & 2.3 \\
 & Kimi & 61.60 & $-$0.10 [$-$1.15, +0.96] & $-$0.10 [$-$1.15, +0.96] & +0.19 [$-$0.86, +1.34] & +0.86 [$-$0.10, +1.81] & 1.3 \\
 & GPT & 62.18 & $-$0.19 [$-$0.76, +0.29] & $-$0.19 [$-$0.76, +0.29] & +0.00 [$-$0.57, +0.57] & $-$0.10 [$-$0.57, +0.38] & 0.7 \\
\midrule
\multirow{5}{*}{Cons. L0 (813)} & Qwen & 71.22 & $-$2.21 [$-$3.81, $-$0.62] & +0.98 [$-$0.37, +2.34] & +1.11 [$-$0.25, +2.46] & +2.71 [+1.11, +4.43] & 2.4 \\
 & DeepSeek & 71.34 & $-$2.46 [$-$3.94, $-$1.11] & $-$0.86 [$-$2.09, +0.37] & $-$0.49 [$-$1.72, +0.74] & $-$0.62 [$-$2.09, +0.86] & 2.1 \\
 & GLM & 76.14 & $-$3.81 [$-$6.27, $-$1.48] & +0.62 [$-$1.35, +2.71] & +1.23 [$-$0.74, +3.32] & +0.98 [$-$0.98, +2.95] & 2.8 \\
 & Kimi & 72.20 & $-$0.12 [$-$1.48, +1.23] & $-$0.12 [$-$1.48, +1.23] & +0.12 [$-$1.23, +1.48] & +0.74 [$-$0.37, +1.85] & 1.6 \\
 & GPT & 72.45 & $-$0.12 [$-$0.74, +0.49] & $-$0.12 [$-$0.74, +0.49] & +0.00 [$-$0.62, +0.74] & $-$0.12 [$-$0.74, +0.49] & 0.9 \\
\midrule
\multirow{5}{*}{Main L2 (1,047)} & Qwen & 85.00 & $-$3.82 [$-$5.35, $-$2.39] & $-$0.48 [$-$1.62, +0.67] & +0.00 [$-$1.15, +1.15] & +2.29 [+0.96, +3.63] & 1.9 \\
 & DeepSeek & 83.09 & $-$3.25 [$-$4.58, $-$1.91] & $-$1.15 [$-$2.20, $-$0.10] & $-$0.67 [$-$1.81, +0.38] & +1.15 [$-$0.10, +2.39] & 1.8 \\
 & GLM & 88.54 & $-$3.82 [$-$5.83, $-$1.81] & +1.24 [$-$0.29, +2.87] & +2.01 [+0.48, +3.53] & +2.10 [+0.67, +3.53] & 2.1 \\
 & Kimi & 88.73 & $-$1.05 [$-$2.20, +0.10] & $-$0.96 [$-$2.10, +0.19] & $-$0.48 [$-$1.62, +0.67] & +0.48 [$-$0.38, +1.34] & 1.2 \\
 & GPT & 88.92 & $-$0.10 [$-$0.76, +0.57] & $-$0.10 [$-$0.76, +0.57] & +0.19 [$-$0.48, +0.86] & $-$0.29 [$-$0.86, +0.29] & 0.8 \\
\midrule
\multirow{5}{*}{Cons. L2 (813)} & Qwen & 85.12 & $-$2.83 [$-$4.31, $-$1.35] & +0.86 [$-$0.25, +2.09] & +0.98 [$-$0.12, +2.21] & +2.83 [+1.23, +4.43] & 2.3 \\
 & DeepSeek & 84.75 & $-$2.95 [$-$4.43, $-$1.60] & $-$0.74 [$-$1.72, +0.25] & $-$0.12 [$-$1.23, +0.98] & +0.98 [$-$0.37, +2.46] & 2.0 \\
 & GLM & 89.91 & $-$3.81 [$-$6.15, $-$1.60] & +1.11 [$-$0.62, +2.95] & +1.97 [+0.25, +3.69] & +2.21 [+0.49, +3.94] & 2.5 \\
 & Kimi & 89.79 & $-$1.11 [$-$2.46, +0.25] & $-$0.98 [$-$2.34, +0.37] & $-$0.49 [$-$1.85, +0.86] & +0.37 [$-$0.62, +1.35] & 1.4 \\
 & GPT & 89.79 & $-$0.25 [$-$0.98, +0.49] & $-$0.25 [$-$0.98, +0.49] & +0.00 [$-$0.86, +0.86] & $-$0.37 [$-$1.11, +0.37] & 1.0 \\
\bottomrule
\end{tabular*}

\vspace{5pt}
\begin{tabular*}{\linewidth}{@{\extracolsep{\fill}}lrrrrr}
\multicolumn{6}{@{}l}{\emph{(b) Cascade accuracy minus GLM single}} \\
\toprule
Split & P1 & P2 & P3 & S1 & S2 \\
\midrule
Main L0 & $-$1.81 [$-$3.72, +0.10] & $-$2.58 [$-$4.58, $-$0.57] & $-$3.34 [$-$5.44, $-$1.24] & $-$0.10 [$-$1.72, +1.53] & $-$1.15 [$-$2.67, +0.38] \\
Cons. L0 & $-$2.34 [$-$4.67, +0.00] & $-$2.71 [$-$5.17, $-$0.37] & $-$3.69 [$-$6.27, $-$1.23] & $-$0.37 [$-$2.46, +1.72] & $-$0.86 [$-$2.58, +0.86] \\
Main L2 & $-$3.25 [$-$5.16, $-$1.34] & $-$2.20 [$-$4.11, $-$0.29] & $-$3.06 [$-$5.06, $-$1.05] & +1.34 [$-$0.19, +2.87] & $-$0.19 [$-$1.53, +1.15] \\
Cons. L2 & $-$2.09 [$-$4.18, +0.00] & $-$2.58 [$-$4.80, $-$0.49] & $-$3.69 [$-$5.91, $-$1.48] & +0.98 [$-$0.74, +2.83] & $-$0.37 [$-$1.72, +1.11] \\
\bottomrule
\end{tabular*}
\caption{Main split versus the reference-consistent subset (questions whose FinQA program re-executes to the stored result and matches the published answer or its rounding) under confirmatory L0 and post-hoc L2, using Eq.~(\ref{eq:discuss}) discussion and the exact paired bootstrap RNG seed of Table~\ref{tab:routes} (20,000 resamples). MDE: minimum detectable discussion effect at two-sided $\alpha=0.05$ and 80\% power. Bottom: cascade accuracy minus GLM single on the same questions.}
\label{tab:subset}
\end{table*}

In this post-hoc analysis, we compare strict majority voting with a three-way-tie fallback that returns agent~1
when all three answers are valid and distinct, and plurality with the earliest valid sample among tied leaders.
With three or more distinct outputs, an exact match after normalization defines agreement.
For Qwen and DeepSeek, vote samples use temperature 0.7; for the other models they use their native settings in
Appendix~\ref{app:settings}. Each vote-sample index separately supplies a same-setting single baseline. In
Table~\ref{tab:vote-sensitivity}, the paired interval compares the fallback to the first logged draw (20,000
bootstrap resamples, descriptive).
For the five-model pool we fix tie order by ascending list input price. Under post-hoc L2, five-model
plurality reaches 90.93\% (952/1,047), versus 88.54\% for GLM single ($+2.39$ points at \$7.30 vs.\ \$1.37 $\times 10^{-3}$/q,
or 0.04888 vs.\ 0.00915 CNY/q). In an earlier automatic rounding-only sensitivity on the frozen scorer (without the human
gold audit), five-model plurality reached 68.58\% versus 67.91\% for GLM single ($+0.67$ points, 95\% CI $[-0.86, +2.20]$),
whereas under unweighted frozen L0 five-model plurality is 64.09\% vs.\ 64.66\%.

That automatic rounding replay preserves frozen verdicts and adds credit only for a finer prediction in the same unit:
the executed program must match FinQA's stored execution result, round to the published nonzero decimal
reference and reproduce the prediction at its finer precision. The projection tests the original numeric
scale and percent/ratio conversions. Voting still groups equal normalized answers and the original cascade
rules are replayed without re-selection. Of 384 eligible reference values on the main split, 51 change at
least one frozen fixed-method correctness verdict, with fixed-method gains of 2.67--4.58 points.

\section{Net Value Details}
\label{app:netvalue}
\begin{table}[t]
\centering\small
\begin{adjustbox}{max width=\linewidth}
\begin{tabular}{rrrr}
\toprule
 & \multicolumn{3}{c}{Human benchmark} \\
\cmidrule(lr){2-4}
$k_{\mathrm{err}}$ & Error-free & $a_H=82.6\%, d_H=d$ & $a_H=82.6\%, d_H=0$ \\
\midrule
1 & 59.8 & 71.6 & 71.6 \\
5 & 56.7 & 73.2 & 115.6 \\
10 & 52.8 & 75.2 & 170.7 \\
20 & 45.0 & 79.2 & 280.9 \\
\bottomrule
\end{tabular}
\end{adjustbox}
\caption{Break-even source review time (seconds) for GLM single, L2 accuracy, under three assumptions about
the human benchmark.}
\label{tab:netvalue-abs}
\end{table}

\begin{table*}[tbp]
\centering\footnotesize
\renewcommand{\arraystretch}{0.83}
\setlength{\tabcolsep}{3.5pt}
\begin{adjustbox}{max width=\linewidth}
\begin{tabular}{lrrrr@{\;\;}lr@{\;\;}lr@{\;\;}l}
\toprule
Method & $\Delta$Acc. & $\Delta$Cost & Break-even $h$ & \multicolumn{6}{c}{$\Delta$NV [95\% CI]} \\
\cmidrule(lr){5-10}
 & (pt) & ($10^{-3}$ USD) & (USD/error) & \multicolumn{2}{c}{$k_{\mathrm{err}}=1$} & \multicolumn{2}{c}{$k_{\mathrm{err}}=5$} & \multicolumn{2}{c}{$k_{\mathrm{err}}=20$} \\
\midrule
\rowcolor{negbg}Qwen single & $-$3.53 & $-$1.22 & $<0.034$ & $-$13.0 & [$-$21.4, $-$4.9] & $-$18.6 & [$-$30.4, $-$7.4] & $-$39.9 & [$-$64.3, $-$16.6] \\
\rowcolor{negbg}Qwen vote & $-$7.35 & $-$1.07 & $<0.015$ & $-$28.4 & [$-$37.6, $-$19.6] & $-$40.2 & [$-$53.1, $-$27.9] & $-$84.5 & [$-$111.1, $-$58.9] \\
\rowcolor{negbg}Qwen tie fallback & $-$4.01 & $-$1.07 & $<0.027$ & $-$15.0 & [$-$23.4, $-$7.0] & $-$21.5 & [$-$33.3, $-$10.2] & $-$45.6 & [$-$70.0, $-$22.2] \\
\rowcolor{negbg}Qwen plurality & $-$3.53 & $-$1.07 & $<0.030$ & $-$13.1 & [$-$21.5, $-$5.1] & $-$18.8 & [$-$30.6, $-$7.5] & $-$40.0 & [$-$64.5, $-$16.7] \\
Qwen discussion & $-$1.24 & $-$0.74 & $<0.060$ & $-$4.2 & [$-$11.9, +3.1] & $-$6.2 & [$-$16.9, +4.0] & $-$13.7 & [$-$35.9, +7.4] \\
\addlinespace[1.5pt]
\rowcolor{negbg}DeepSeek single & $-$5.44 & $-$1.27 & $<0.023$ & $-$20.6 & [$-$29.7, $-$11.8] & $-$29.3 & [$-$42.2, $-$17.0] & $-$62.1 & [$-$88.7, $-$36.5] \\
\rowcolor{negbg}DeepSeek vote & $-$8.69 & $-$1.19 & $<0.014$ & $-$33.7 & [$-$43.2, $-$24.1] & $-$47.6 & [$-$61.0, $-$34.2] & $-$99.9 & [$-$127.7, $-$72.1] \\
\rowcolor{negbg}DeepSeek tie fallback & $-$6.59 & $-$1.19 & $<0.018$ & $-$25.2 & [$-$34.4, $-$16.4] & $-$35.8 & [$-$48.7, $-$23.5] & $-$75.5 & [$-$102.1, $-$49.9] \\
\rowcolor{negbg}DeepSeek plurality & $-$6.11 & $-$1.19 & $<0.020$ & $-$23.3 & [$-$32.5, $-$14.5] & $-$33.1 & [$-$46.0, $-$20.8] & $-$69.9 & [$-$96.5, $-$44.4] \\
\rowcolor{negbg}DeepSeek discussion & $-$4.30 & $-$0.99 & $<0.023$ & $-$16.2 & [$-$25.0, $-$7.8] & $-$23.1 & [$-$35.5, $-$11.3] & $-$49.0 & [$-$74.5, $-$24.6] \\
\addlinespace[1.5pt]
\rowcolor{refbg}GLM single & +0.00 & +0.00 & ref. & 0 & (ref.) & 0 & (ref.) & 0 & (ref.) \\
\rowcolor{negbg}GLM vote & $-$3.82 & +0.77 & never & $-$16.1 & [$-$24.2, $-$8.0] & $-$22.2 & [$-$33.5, $-$10.9] & $-$45.2 & [$-$68.6, $-$21.9] \\
GLM tie fallback & +1.24 & +0.77 & $>0.062$ & +4.2 & [$-$2.3, +10.7] & +6.2 & [$-$2.9, +15.3] & +13.7 & [$-$5.2, +32.5] \\
\rowcolor{posbg}GLM plurality & +2.01 & +0.77 & $>0.038$ & +7.3 & [+1.1, +13.4] & \textbf{+10.5} & \textbf{[+1.9, +19.1]} & +22.6 & [+4.8, +40.3] \\
\rowcolor{posbg}GLM discussion & +2.10 & +3.64 & $>0.17$ & +4.8 & [$-$1.0, +10.6] & \textbf{+8.2} & \textbf{[+0.1, +16.3]} & +20.8 & [+4.1, +37.5] \\
\addlinespace[1.5pt]
Kimi single & +0.19 & +2.40 & $>1.25$ & $-$1.6 & [$-$9.3, +6.0] & $-$1.3 & [$-$12.1, +9.4] & $-$0.2 & [$-$22.4, +22.1] \\
Kimi vote & $-$0.86 & +4.92 & never & $-$8.4 & [$-$16.0, $-$0.7] & $-$9.7 & [$-$20.5, +1.0] & $-$14.9 & [$-$37.1, +7.3] \\
Kimi tie fallback & $-$0.76 & +4.92 & never & $-$8.0 & [$-$15.7, $-$0.3] & $-$9.2 & [$-$20.0, +1.5] & $-$13.8 & [$-$36.0, +8.4] \\
Kimi plurality & $-$0.29 & +4.92 & never & $-$6.1 & [$-$13.7, +1.6] & $-$6.5 & [$-$17.2, +4.2] & $-$8.3 & [$-$30.5, +13.9] \\
Kimi discussion & +0.67 & +10.32 & $>1.54$ & $-$7.6 & [$-$15.2, $-$0.2] & $-$6.6 & [$-$17.2, +3.8] & $-$2.5 & [$-$24.7, +18.7] \\
\addlinespace[1.5pt]
GPT single & +0.38 & +0.56 & $>0.15$ & +1.0 & [$-$6.7, +8.6] & +1.6 & [$-$9.1, +12.3] & +3.9 & [$-$18.3, +26.1] \\
GPT vote & +0.29 & +4.07 & $>1.42$ & $-$2.9 & [$-$10.6, +4.7] & $-$2.5 & [$-$13.2, +8.2] & $-$0.7 & [$-$23.0, +21.4] \\
GPT tie fallback & +0.29 & +4.07 & $>1.42$ & $-$2.9 & [$-$10.6, +4.7] & $-$2.5 & [$-$13.2, +8.2] & $-$0.7 & [$-$23.0, +21.4] \\
GPT plurality & +0.57 & +4.07 & $>0.71$ & $-$1.8 & [$-$9.4, +5.8] & $-$0.9 & [$-$11.6, +9.8] & +2.6 & [$-$19.6, +24.7] \\
GPT discussion & +0.10 & +8.28 & $>8.67$ & $-$7.9 & [$-$15.6, $-$0.3] & $-$7.7 & [$-$18.5, +3.0] & $-$7.2 & [$-$29.4, +15.0] \\
\midrule
\rowcolor{negbg}5-model majority & $-$5.25 & +5.94 & never & $-$27.0 & [$-$35.4, $-$18.9] & $-$35.4 & [$-$47.2, $-$24.1] & $-$67.0 & [$-$91.4, $-$43.7] \\
5-model plurality & +2.39 & +5.94 & $>0.25$ & +3.6 & [$-$2.5, +9.8] & +7.5 & [$-$1.1, +16.0] & +21.8 & [+4.1, +39.6] \\
\midrule
\rowcolor{negbg}P1 cascade & $-$3.25 & $-$1.06 & $<0.033$ & $-$12.0 & [$-$19.6, $-$4.3] & $-$17.2 & [$-$27.9, $-$6.4] & $-$36.7 & [$-$58.9, $-$14.5] \\
\rowcolor{negbg}P2 cascade & $-$2.20 & $-$1.06 & $<0.048$ & $-$7.8 & [$-$15.4, $-$0.1] & $-$11.3 & [$-$22.0, $-$0.6] & $-$24.5 & [$-$46.7, $-$2.3] \\
\rowcolor{negbg}P3 cascade & $-$3.06 & $-$1.05 & $<0.034$ & $-$11.2 & [$-$19.2, $-$3.5] & $-$16.1 & [$-$27.4, $-$5.4] & $-$34.5 & [$-$57.8, $-$12.3] \\
S1 cascade & +1.34 & +1.16 & $>0.087$ & +4.2 & [$-$2.0, +10.3] & +6.3 & [$-$2.3, +14.9] & +14.4 & [$-$3.4, +32.2] \\
Exploratory S2 & $-$0.19 & $-$0.81 & $<0.42$ & +0.0 & [$-$5.3, +5.4] & $-$0.3 & [$-$7.8, +7.2] & $-$1.4 & [$-$17.0, +14.1] \\
\bottomrule
\end{tabular}
\end{adjustbox}
\caption{Net value relative to GLM single for all 32 L2-scored methods (fixed, Eq.~(\ref{eq:discuss}) discussion, tie fallbacks, pluralities, 5-model pools, and cascades on the main split; ``never'': worse and costlier; same notation as Table~\ref{tab:netvalue}).}
\label{tab:netvalue-all}
\end{table*}

\begin{figure}[ht]
\centering
\includegraphics[width=\columnwidth]{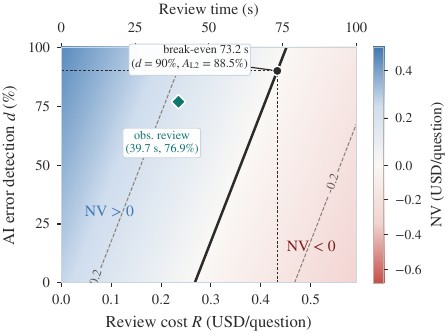}
\caption{GLM single versus manual answering under post-hoc L2 at $k_{\mathrm{err}}=5$, $a_H=57/69$,
$d_H=90\%$, $f=0$, and \$21.30/h (142.5 CNY/h). The solid line is $\mathrm{NV}=0$, grey dashed lines are
$\mathrm{NV}=+0.2, -0.2, -0.4$ USD, dotted lines mark the 73.2-second break-even scenario at $d=90\%$,
and the diamond marks the observed source-review median (39.7~s, $d=76.9\%$).}
\label{fig:review-scan}
\end{figure}

\paragraph{Full accounting against manual answering.}
Let $c$ be the API cost, $a$ AI accuracy, $a_H$ human accuracy, $d_H$ the detection rate for human errors,
$R=P T_r/3600$ the cost of reviewing every AI answer at hourly wage $P$ and review time $T_r$ seconds, and
$f=\Pr(\text{reject}\mid\text{AI correct})$. The net value of an AI method over manual answering is
\begin{align*}
 \mathrm{NV} &= V+(1-a_H)h(d_H)\\
 &\quad -c-(1-a)h(d)-R-Vaf .
\end{align*}
\paragraph{Break-even against manual answering.}
Under post-hoc L2 at $k_{\mathrm{err}}=5$ and $d=90\%$, GLM single (88.54\%) breaks even at 56.7 seconds per
review with an error-free human benchmark, 73.2 seconds with $a_H=82.6\%$ and $d_H=90\%$, and 115.6 seconds with
$a_H=82.6\%$ and $d_H=0$.
Figure~\ref{fig:review-scan} varies AI review cost $R$ and detection $d$ at fixed $d_H=90\%$.

\paragraph{Source-based review.}
Campus volunteers unacquainted with the authors checked GLM answers against the report excerpt without a
reference answer (forms A, B, C; 13 wrong and 23 correct AI answers in total; protocol below).
All 36 scored items were completed and none was excluded.
Median review times for forms A, B and C were 56.0, 39.7 and 34.7 seconds, respectively (pooled median 39.7,
interquartile range 29.6--72.7). Reviewers detected 10/13 known wrong answers (76.9\%; 95\% Wilson CI
[49.7, 91.8]) and rejected 6/23 known correct answers (26.1\%); no item was marked undecided.
At pooled detection $d=76.9\%$ under post-hoc L2, the break-even review time ($f=0$) is 69.1 seconds, so the
medians of forms A, B and C give $+\$0.08$, $+\$0.17$, and $+\$0.20$ ($+0.52$, $+1.16$, $+1.36$ CNY) per question at $f=0$.
Using the pooled mean time of 56.0 seconds and including the false-rejection cost $Vaf = \$0.093$ (0.620 CNY) per question,
the estimated net value is $-\$0.015$ ($-0.10$ CNY) per question. With 13 wrong and 23 correct items, these figures are
descriptive.

The accounting compares human labour and residual error cost with API cost, AI error cost and full review
labour. Section~\ref{sec:netvalue} sets one rework pass per detected error and varies $k_{\mathrm{err}}$ from
1 to 20 in the table; when accounting for false rejections ($f=6/23=26.1\%$), the effective accuracy slope is
$h_{\mathrm{eff}}(d)=h(d)-Vf$ ($\$0.46$ at $d=0.9$, $\$0.67$ at $d=76.9\%$ for $k_{\mathrm{err}}=5$).
The base wage is \$21.30/h (142.5 CNY/h).
Table~\ref{tab:netvalue-all} compares all 32 L2-scored methods (fixed methods, Eq.~(\ref{eq:discuss}) discussion,
tie fallbacks, pluralities, 5-model pools, and cascades) with GLM single.
Paired resamples preserve each question's API cost and correctness for both methods. Review cost, detection
and wage parameters are fixed within each scenario. For GLM, the direct tie-fallback comparison with the
first vote draw at $k_{\mathrm{err}}=5$ is $+\$0.0025$ ($+0.017$ CNY; 95\% CI $[-\$0.0023, +\$0.0073]$).
Under post-hoc L2, GLM single, GLM plurality ($+\$10.5\times 10^{-3}$ $[+\$1.9, +\$19.1]$), GLM discussion
($+\$8.2\times 10^{-3}$ $[+\$0.1, +\$16.3]$), and GLM tie fallback all beat P1, P2, and P3 across $k_{\mathrm{err}}=1, 5, 20$
with 95\% confidence intervals strictly above zero.
Table~\ref{tab:netvalue-abs} reports the maximum review time for GLM single under three human-error scenarios.

\paragraph{A/B/C reviewers.}
Reviewers were student volunteers recruited on campus who had no prior acquaintance with the authors and were
not told the research hypotheses or how many AI answers in each form were wrong. Each form shows the question,
the report excerpt and the AI answer without a reference answer; reviewers check the numbers, units and
calculation against the excerpt and say whether the answer can be used.

\paragraph{A/B/C scoring.}
Each form has 12 scored items and one warm-up, which is excluded. Detection is the share of known wrong items
explicitly rejected, with a two-sided 95\% Wilson interval; the false-rejection rate is the share of known
correct items rejected. The economic estimate costs review labour at the pooled mean time and includes $Vaf$
at the pooled false-rejection rate.

\section{300-Question Ablations: CoT, Thinking Mode and Heterogeneous Discussion}
\label{app:ablations}
\begin{figure*}[tbp]
\centering
\includegraphics[width=\textwidth]{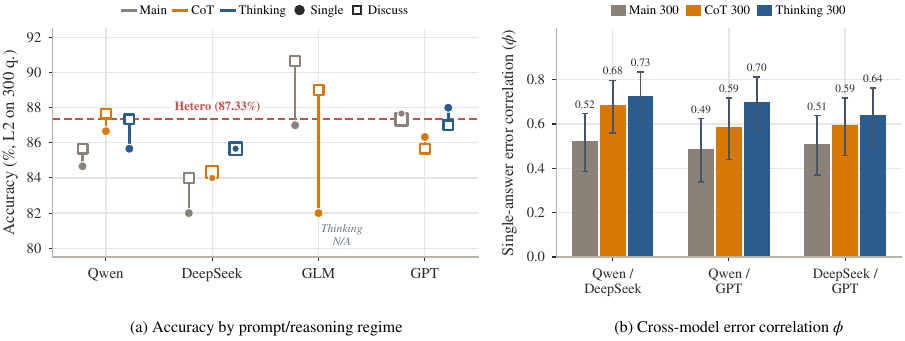}
\caption{Matched 300-question subset under post-hoc L2 comparing Plain main-split logs, zero-shot CoT
(Prompt~1C/2C), native Thinking mode, and Stage-4 heterogeneous Thinking discussion (Qwen + DeepSeek + GPT).
Error correlation $\phi$ rises from 0.49--0.52 (Plain) to 0.59--0.68 (CoT) and 0.64--0.73 (Thinking); error bars in (b) show 95\% bootstrap CIs (overlapping across regimes).}
\label{fig:ablation300}
\end{figure*}
\begin{table}[t]
\centering\small
\renewcommand{\arraystretch}{0.91}
\setlength{\tabcolsep}{3.5pt}
\begin{adjustbox}{max width=\linewidth}
\begin{tabular}{llrrrrr}
\toprule
Model & Setting & Single & Tie fb. & Disc. & \multicolumn{2}{c}{Cost ($10^{-3}$ USD)} \\
\cmidrule(lr){6-7}
 & & (\%) & vote (\%) & (\%) & single & disc. \\
\midrule
\multirow{3}{*}{Qwen} & Plain & 84.67 & 83.33 & 85.67 & 0.15 & 0.63 \\
 & CoT & 86.67 & 87.67 & 87.67 & 0.25 & 1.41 \\
 & Thinking & 85.67 & 86.33 & 87.33 & 0.73 & 3.06 \\
\midrule
\multirow{3}{*}{DeepSeek} & Plain & 82.00 & 81.00 & 84.00 & 0.10 & 0.37 \\
 & CoT & 84.00 & 82.67 & 84.33 & 0.17 & 0.93 \\
 & Thinking & 85.67 & 86.67 & 85.67 & 0.39 & 1.54 \\
\midrule
\multirow{3}{*}{GLM} & Plain & 87.00 & 90.00 & 90.67 & 1.36 & 4.99 \\
 & CoT & 82.00 & 82.67 & 89.00 & 2.13 & 7.64 \\
 & Thinking & -- & -- & -- & -- & -- \\
\midrule
\multirow{3}{*}{GPT} & Plain & 87.67 & 87.00 & 87.33 & 1.98 & 9.90 \\
 & CoT & 86.33 & 86.67 & 85.67 & 3.64 & 16.49 \\
 & Thinking & 88.00 & 88.00 & 87.00 & 2.72 & 12.70 \\
\midrule
Hetero. & Thinking & -- & 87.67 & 87.33 & -- & 8.00 \\
\bottomrule
\end{tabular}
\end{adjustbox}
\caption{The 300-question matched subset under post-hoc L2. Plain = main-experiment logs on the same questions; CoT = reasoning field in the JSON answer; Thinking = provider reasoning mode on. Heterogeneous discussion: Qwen, DeepSeek and GPT agents with Thinking on; its vote column is the round-1 tie-fallback vote across the three models. Single-answer error correlation $\phi$ for Qwen/DeepSeek, Qwen/GPT, DeepSeek/GPT rises from 0.52, 0.49, 0.51 (plain) to 0.68, 0.59, 0.59 (CoT) and 0.73, 0.70, 0.64 (Thinking).}
\label{tab:ablation300}
\end{table}

Both 300-question ablations evaluate the same frozen 300-item stratified FinQA test manifest using post-hoc L2.
\paragraph{Settings, completion, and cost.}
In the CoT ablation (Qwen, DeepSeek, GLM, GPT; identical temperature and reasoning settings as the main experiment),
we set the output cap to 8,192 tokens (the rounded P99 from a 20-item dev pilot). All $4 \times 3{,}000 = 12{,}000$
call slots completed at a logged cost of \$13.66 (91.45 CNY; 8 truncations on GLM = 0.27\%, zero elsewhere).
In the native Thinking ablation (Qwen, DeepSeek, GPT with provider reasoning mode enabled; output cap 11,264 tokens)
plus Stage-4 heterogeneous three-model discussion, all $3 \times 3{,}000 + 1{,}800 = 10{,}800$ call slots completed
at a logged cost of \$11.81 (79.01 CNY; 30 truncations on Qwen, zero on DeepSeek, GPT, or heterogeneous discussion).
Table~\ref{tab:ablation300} and Figure~\ref{fig:ablation300} compare accuracy, cost, and single-answer error
correlation $\phi$ across Plain, CoT, and Thinking regimes; Table~\ref{tab:cascades-extended} (Panel~C) reports offline
CoT/thinking cascades on the same 300 items.

\begin{promptbox}{Prompt 1C: CoT answer prompt (single, vote, discussion round 1)}
\ttfamily\raggedright
Solve the financial question. First reason step by step: identify the numbers needed from the evidence (with their year, row and unit), write the calculation, and compute the result. Then give the final answer.
Return only a JSON object with "reasoning" (your step-by-step work as a string), "answer" (a single final number, with \% for percentages and the units requested) and "extracted\_operands" (an object with meaningful labels and only the numbers used). Use only the evidence provided.\\[3pt]
\{evidence\}\\
QUESTION: \{question\}
\end{promptbox}

\begin{promptbox}{Prompt 2C: CoT discussion round-2 prompt}
\ttfamily\raggedright
Review these first-round candidates against the evidence, including their reasoning. Check each step, recalculate independently, and return your own final JSON in the same format.\\[3pt]
\{the three first-round JSON objects, including reasoning\}
\end{promptbox}

\paragraph{Paired error correlation and reported operands.}
We resample the same 300 question indices for both Plain and CoT and all three model pairs (20,000 draws,
seed 20261126). CoT minus Plain $\phi$ is $+0.162$, $+0.099$, and $+0.084$ for Qwen/DeepSeek, Qwen/GPT,
and DeepSeek/GPT. Pointwise 95\% percentile intervals are $[0.019,0.307]$, $[-0.029,0.226]$, and
$[-0.048,0.216]$. Bonferroni-adjusted intervals are $[-0.014,0.338]$, $[-0.058,0.258]$, and $[-0.074,0.246]$.
Among CoT single-answer pairs with the exact same normalized wrong number, 12/19, 9/14, and 14/20 report
identical nonempty operand multisets, including the same explicit unit or percentage markers when present.
This diagnostic uses self-reported operands from the completed CoT logs. It does not identify calculation paths.
The offline check is \codeid{check_cot_error_overlap.py}.

\paragraph{CoT cascade replay.}
CoT narrows the Qwen--GLM accuracy gap on these items from 2.33 to 0.33 pt by lifting Qwen's single
accuracy to 86.67\%. In offline replay, Qwen CoT A3 $\to$ GLM plain reaches 89.33\% at 66.6\% of GLM plain
cost, with net value $+\$13.6$ per 1,000 questions ($[+\$0.4,+\$28.5]$, exploratory 95\% CI,
Table~\ref{tab:cascades-extended}C).

\paragraph{GLM CoT regression diagnosis.}
On the 300-question CoT run, GLM suffers 20 format/schema/normalization failures on single answers (10 JSON/schema errors,
9 normalization errors, 1 truncation) and 67 across 900 vote slots (34 JSON/schema, 31 normalization, 2 truncations),
often caused by prose or multiple values inside the JSON \texttt{answer} field when reasoning inline.
Of GLM's 30 \texttt{Plain=C}$\to$\texttt{CoT=W} single regressions, 17/30 (57\%) stem from format/schema failures rather
than wrong calculations; of its 30 tie-fallback regressions, 24/30 (80\%) occur because a single invalid sample in the
three-draw tuple blocks tie fallback.

\section{TAT-QA Setup and Results}
\label{app:tatqa}
\begingroup
\setlength{\dblfloatsep}{6pt}
\setlength{\dbltextfloatsep}{7pt}
\setlength{\floatsep}{5pt}
\setlength{\textfloatsep}{7pt}
\setlength{\abovecaptionskip}{3.5pt}
\setlength{\belowcaptionskip}{0pt}
\renewcommand{\arraystretch}{0.85}
\begin{table}[tbp]
\centering\small
\setlength{\tabcolsep}{4pt}
\begin{adjustbox}{max width=\linewidth}
\begin{tabular}{llrrrrr}
\toprule
Model & Method & Correct & Acc. (\%) & Tie fb.$^\dagger$ & Cost & $\times$single \\
\midrule
Qwen & Single & 607 & 87.34 & -- & 0.09 & 1.00$\times$ \\
 & Vote & 603 & 86.76 & 87.63 & 0.27 & 2.92$\times$ \\
 & Discussion & 623 & 89.64 & -- & 0.60 & 6.37$\times$ \\
\midrule
DeepSeek & Single & 602 & 86.62 & -- & 0.09 & 1.00$\times$ \\
 & Vote & 601 & 86.47 & 86.62 & 0.20 & 2.24$\times$ \\
 & Discussion & 602 & 86.62 & -- & 0.37 & 4.18$\times$ \\
\midrule
\rowcolor{refbg}\textbf{GLM} & \textbf{Single} & \textbf{614} & \textbf{88.35} & -- & \textbf{0.63} & \textbf{1.00$\times$} \\
 & Vote & 612 & 88.06 & 88.49 & 1.49 & 2.37$\times$ \\
 & Discussion & 634 & 91.22 & -- & 3.33 & 5.29$\times$ \\
\midrule
Kimi & Single & 628 & 90.36 & -- & 2.43 & 1.00$\times$ \\
 & Vote & 634 & 91.22 & 91.37 & 6.13 & 2.52$\times$ \\
 & Discussion & 633 & 91.08 & -- & 10.86 & 4.47$\times$ \\
\midrule
GPT & Single & 625 & 89.93 & -- & 1.68 & 1.00$\times$ \\
 & Vote & 627 & 90.22 & 90.22 & 4.99 & 2.97$\times$ \\
 & Discussion & 630 & 90.65 & -- & 10.21 & 6.08$\times$ \\
\bottomrule
\end{tabular}
\end{adjustbox}
\caption{Fixed methods on the 695-question TAT-QA main split under T2 scoring (off-peak DeepSeek price, 6.6929 CNY/USD; cost in $10^{-3}$ USD). $^\dagger$Tie fallback (agent~1). Per-question oracle (cheapest correct fixed method for each question): 667/695 (95.97\%).}
\label{tab:tatqa-fixed}
\end{table}

\begin{table}[tbp]
\centering\footnotesize
\setlength{\tabcolsep}{2.5pt}
\begin{adjustbox}{max width=\linewidth}
\begin{tabular}{lrrrrrrr}
\toprule
Category & Total & \% & Qwen & DS & GLM & Kimi & GPT \\
\midrule
Other single subst. & 42 & 10.5 & 8 & 15 & 6 & 6 & 7 \\
Adjacent table cell & 8 & 2.0 & 4 & 1 & 1 & 1 & 1 \\
Two operand substitutions & 27 & 6.8 & 6 & 9 & 4 & 3 & 5 \\
Other one-step formula change & 1 & 0.3 & 0 & 1 & 0 & 0 & 0 \\
Scale / unit & 1 & 0.3 & 0 & 0 & 0 & 0 & 1 \\
Sign / direction & 126 & 31.6 & 27 & 25 & 27 & 23 & 24 \\
Unattributed & 194 & 48.6 & 43 & 42 & 43 & 34 & 32 \\
\midrule
Total single errors & 399 & 100.0 & 88 & 93 & 81 & 67 & 70 \\
\bottomrule
\end{tabular}
\end{adjustbox}
\caption{DS denotes DeepSeek. Derivation-replay attribution of all 399 single-answer errors on TAT-QA (695-question main split, T2 scorer; 205/399 = 51.4\% attributed).}
\label{tab:tatqa-attribution}
\end{table}

\begin{table*}[tbp]
\centering\small
\setlength{\tabcolsep}{4.5pt}
\begin{adjustbox}{max width=\linewidth}
\begin{tabular}{lllrlrlrrc}
\toprule
Rule & Chain & Signal & Acc. (\%) & $\Delta$ vs.\ B$^*$ (pt) [95\% CI] & Holm $p$ & Cost (\% of B$^*$) [95\% CI] & Cap & Esc.\ (\%) & Pass \\
\midrule
\multicolumn{10}{l}{\emph{T0 scorer (strict scale/percent)}} \\
P1 & DeepSeek $\rightarrow$ GLM & M3 & 59.42 & $-$6.62 [$-$9.78, $-$3.31] & 0.988 & 34.0 [32.5, 35.8] & 30 & 2.9 & -- \\
P2 & Qwen $\rightarrow$ DeepSeek & M3 & 75.40 & +9.35 [+5.90, +12.66] & $<$0.001 & 43.9 [42.5, 45.3] & 30 & 4.2 & -- \\
P3 & Qwen $\rightarrow$ DeepSeek (vote) & M3 & 75.25 & +9.21 [+5.76, +12.52] & $<$0.001 & 44.6 [43.1, 46.1] & 30 & 4.2 & -- \\
S1$^\dagger$ & GLM $\rightarrow$ Kimi & M3 & 65.61 & $-$0.43 [$-$3.45, +2.59] & 0.628 & 272.3 [260.4, 285.1] & 386 & 7.9 & -- \\
\rowcolor{posbg}S2 (expl.) & Qwen $\rightarrow$ GLM & A2 & 74.68 & +8.63 [+5.76, +11.51] & $<$0.001 & 47.8 [44.6, 51.2] & 50 & 17.8 & \textcolor{passcol}{\checkmark} \\
\midrule
\multicolumn{10}{l}{\emph{T2 scorer (uniform format equivalence)}} \\
P1 & DeepSeek $\rightarrow$ GLM & M3 & 87.77 & $-$0.58 [$-$2.88, +1.58] & 0.017 & 34.0 [32.5, 35.8] & 30 & 2.9 & -- \\
P2 & Qwen $\rightarrow$ DeepSeek & M3 & 89.06 & +0.72 [$-$1.44, +3.02] & 0.002 & 43.9 [42.5, 45.3] & 30 & 4.2 & -- \\
P3 & Qwen $\rightarrow$ DeepSeek (vote) & M3 & 88.78 & +0.43 [$-$1.87, +2.73] & 0.004 & 44.6 [43.1, 46.1] & 30 & 4.2 & -- \\
\rowcolor{posbg}S1$^\dagger$ & GLM $\rightarrow$ Kimi & M3 & 90.65 & +2.30 [+0.58, +4.03] & 0.006 & 272.3 [260.4, 285.1] & 386 & 7.9 & \textcolor{passcol}{\checkmark} \\
\rowcolor{posbg}S2 (expl.) & Qwen $\rightarrow$ GLM & A2 & 89.35 & +1.01 [$-$0.72, +2.88] & $<$0.001 & 47.8 [44.6, 51.2] & 50 & 17.8 & \textcolor{passcol}{\checkmark} \\
\bottomrule
\end{tabular}
\end{adjustbox}
\caption{Frozen FinQA cascade rules transferred without re-selection to TAT-QA (695-question main split, off-peak DeepSeek pricing). B$^*$ = GLM single (66.04\% T0, 88.35\% T2; \$0.63$\times10^{-3}$ / 4.22$\times10^{-3}$ CNY per question). Final stage is single unless marked (vote); $^\dagger$S1 tests superiority, all others test non-inferiority. Paired bootstrap (20,000 resamples, one-sided Holm within each family).}
\label{tab:tatqa-routes}
\end{table*}

\begin{table*}[tbp]
\centering\small
\begin{adjustbox}{max width=\linewidth}
\begin{tabular}{llrrrrrl}
\toprule
Scorer & Model & Standalone & Strict vote & First sample & Tie fallback & Plurality & Fallback $-$ first [95\% CI] \\
\midrule
T0 & Qwen & 72.09 & 73.96 & 73.53 & 74.24 & 74.24 & +0.72 [$-$1.01, +2.59] \\
 & DeepSeek & 58.42 & 58.56 & 58.42 & 58.71 & 58.85 & +0.29 [$-$1.58, +2.16] \\
 & GLM & 66.04 & 65.47 & 68.06 & 65.90 & 67.34 & $-$2.16 [$-$4.32, +0.00] \\
 & Kimi & 48.78 & 49.21 & 48.78 & 49.21 & 49.35 & +0.43 [$-$0.43, +1.44] \\
 & GPT & 49.35 & 49.35 & 49.50 & 49.35 & 49.64 & $-$0.14 [$-$1.01, +0.72] \\
\midrule
T2 & Qwen & 87.34 & 86.76 & 87.19 & 87.63 & 87.77 & +0.43 [$-$0.43, +1.29] \\
 & DeepSeek & 86.62 & 86.47 & 85.90 & 86.62 & 86.91 & +0.72 [$-$0.43, +1.87] \\
 & GLM & 88.35 & 88.06 & 88.92 & 88.49 & 90.36 & $-$0.43 [$-$1.73, +0.86] \\
 & Kimi & 90.36 & 91.22 & 90.36 & 91.37 & 92.09 & +1.01 [+0.14, +2.01] \\
 & GPT & 89.93 & 90.22 & 90.65 & 90.22 & 90.65 & $-$0.43 [$-$1.15, +0.14] \\
\bottomrule
\end{tabular}
\end{adjustbox}
\caption{Voting-policy and matched-sampling sensitivity on TAT-QA (695-question main split). Accuracy in percent and paired differences in points (20,000 paired bootstrap draws).}
\label{tab:tatqa-vote-sensitivity}
\end{table*}

\begin{table*}[tbp]
\centering\small
\setlength{\tabcolsep}{4.5pt}
\begin{adjustbox}{max width=\linewidth}
\begin{tabular}{lllrlrlrrc}
\toprule
Rule & Chain & Signal & Acc. (\%) & $\Delta$ vs.\ B$^*$ (pt) [95\% CI] & Holm $p$ & Cost (\% of B$^*$) [95\% CI] & Cap & Esc.\ (\%) & Pass \\
\midrule
\multicolumn{10}{l}{\emph{T2, all 699 questions (missing counted wrong)}} \\
P1 & DeepSeek $\rightarrow$ GLM & M3 & 87.84 & $-$0.14 [$-$2.43, +2.15] & 0.009 & 34.2 [32.7, 35.9] & 30 & 2.9 & -- \\
P2 & Qwen $\rightarrow$ DeepSeek & M3 & 89.13 & +1.14 [$-$1.14, +3.43] & 0.001 & 44.1 [42.7, 45.6] & 30 & 4.1 & -- \\
P3 & Qwen $\rightarrow$ DeepSeek (vote) & M3 & 88.84 & +0.86 [$-$1.43, +3.15] & 0.001 & 44.9 [43.4, 46.4] & 30 & 4.1 & -- \\
\rowcolor{posbg}S1$^\dagger$ & GLM $\rightarrow$ Kimi & M3 & 90.27 & +2.29 [+0.57, +4.01] & 0.006 & 272.4 [260.5, 285.0] & 386 & 8.3 & \textcolor{passcol}{\checkmark} \\
\rowcolor{posbg}S2 (expl.) & Qwen $\rightarrow$ GLM & A2 & 89.41 & +1.43 [$-$0.43, +3.29] & $<$0.001 & 48.0 [44.7, 51.4] & 50 & 17.7 & \textcolor{passcol}{\checkmark} \\
\midrule
\multicolumn{10}{l}{\emph{T2, 695 main split with actual peak DeepSeek billing (2x)}} \\
P1 & DeepSeek $\rightarrow$ GLM & M3 & 87.77 & $-$0.58 [$-$2.88, +1.58] & 0.017 & 65.1 [63.1, 67.4] & 30 & 2.9 & -- \\
P2 & Qwen $\rightarrow$ DeepSeek & M3 & 89.06 & +0.72 [$-$1.44, +3.02] & 0.002 & 44.5 [43.0, 46.0] & 30 & 4.2 & -- \\
P3 & Qwen $\rightarrow$ DeepSeek (vote) & M3 & 88.78 & +0.43 [$-$1.87, +2.73] & 0.004 & 46.0 [44.3, 47.8] & 30 & 4.2 & -- \\
\rowcolor{posbg}S1$^\dagger$ & GLM $\rightarrow$ Kimi & M3 & 90.65 & +2.30 [+0.58, +4.03] & 0.006 & 272.3 [260.4, 285.1] & 386 & 7.9 & \textcolor{passcol}{\checkmark} \\
\rowcolor{posbg}S2 (expl.) & Qwen $\rightarrow$ GLM & A2 & 89.35 & +1.01 [$-$0.72, +2.88] & $<$0.001 & 47.8 [44.6, 51.2] & 50 & 17.8 & \textcolor{passcol}{\checkmark} \\
\bottomrule
\end{tabular}
\end{adjustbox}
\caption{Sensitivity of transferred cascade rules on TAT-QA under T2 scoring: all 699 questions (top) and actual daytime $2\times$ DeepSeek pricing (bottom).}
\label{tab:tatqa-routes-sensitivity}
\end{table*}

\paragraph{Dataset, collection, and coverage.}
We extract all 699 arithmetic test questions from the official \codeid{tatqa_dataset_test_gold.json} (repository
revision \texttt{870accc4}; MIT license; scales: 284 \texttt{percent}, 179 \texttt{thousand}, 136 \texttt{million},
and 100 empty). All five models run with the identical prompts, JSON output format, temperatures, reasoning-effort
settings, and token caps as FinQA (Appendix~\ref{app:settings}; zero truncations across 34,884 completed calls).
Four questions are incomplete due to provider content-filter blocks (GLM and Kimi on three shared items; Qwen
discussion on one item); the remaining 695 items form the complete-coverage main split, and the 699-item split
counts missing runs as wrong at zero cost. Malformed/invalid JSON answers (GLM 40, Qwen 14, GPT 9 calls) count empty.

\paragraph{Frozen T0 and T2 scorers.}
TAT-QA stores numbers and unit scales separately, and both scorers use the released gold (no L1 layer).
Prior to computing any aggregate accuracy, we locked the TAT-QA scorer specification and SHA-256 hash on 2026-11-27:
\textbf{T0} strips currency prefixes and thousands separators, divides \texttt{\%}-suffixed predictions and
\texttt{scale=percent} gold values by 100, and checks $\le 0.5\%$ relative error ($\le 0.01$ number / $\le 0.0001$ percent
near zero).
\textbf{T2} (main TAT-QA scorer) adds uniform equivalence over $\times/\div 100$, $10^{\pm 3, \pm 6, \pm 9}$ scale factors,
and safe AST evaluation of the gold \texttt{derivation} when consistent with gold \texttt{answer}.
A 50-item audit of single calls passing T2 and failing T0 found 0/50 false positives (45 explicit scale matches, 3
omitted gold \texttt{scale} labels matching context, 1 gold 0.5-vs-50\% scaling defect, 1 unrounded derivation).

\begin{table*}[tbp]
\begin{minipage}[t]{0.48\textwidth}
\centering\small
\setlength{\tabcolsep}{3.5pt}
\begin{adjustbox}{max width=\linewidth}
\begin{tabular}{lrrrr}
\toprule
Model & A2 & A3 & M3 & O3 \\
\midrule
Qwen & \begin{tabular}[t]{@{}r@{}}+20.9 (82)\\[-1.5pt]\textcolor{black!60}{\scriptsize [13.1, 29.7]}\end{tabular} & \begin{tabular}[t]{@{}r@{}}+17.6 (75)\\[-1.5pt]\textcolor{black!60}{\scriptsize [11.1, 24.9]}\end{tabular} & \begin{tabular}[t]{@{}r@{}}+51.6 (96)\\[-1.5pt]\textcolor{black!60}{\scriptsize [33.3, 66.9]}\end{tabular} & \begin{tabular}[t]{@{}r@{}}+20.2 (73)\\[-1.5pt]\textcolor{black!60}{\scriptsize [13.9, 27.3]}\end{tabular} \\
\addlinespace[2.5pt]
DeepSeek & \begin{tabular}[t]{@{}r@{}}+20.8 (84)\\[-1.5pt]\textcolor{black!60}{\scriptsize [12.5, 30.2]}\end{tabular} & \begin{tabular}[t]{@{}r@{}}+17.1 (77)\\[-1.5pt]\textcolor{black!60}{\scriptsize [10.2, 24.8]}\end{tabular} & \begin{tabular}[t]{@{}r@{}}+63.4 (97)\\[-1.5pt]\textcolor{black!60}{\scriptsize [41.4, 77.4]}\end{tabular} & \begin{tabular}[t]{@{}r@{}}+18.8 (72)\\[-1.5pt]\textcolor{black!60}{\scriptsize [12.4, 25.8]}\end{tabular} \\
\addlinespace[2.5pt]
GLM & \begin{tabular}[t]{@{}r@{}}+15.7 (75)\\[-1.5pt]\textcolor{black!60}{\scriptsize [9.5, 22.8]}\end{tabular} & \begin{tabular}[t]{@{}r@{}}+13.9 (64)\\[-1.5pt]\textcolor{black!60}{\scriptsize [8.5, 19.7]}\end{tabular} & \begin{tabular}[t]{@{}r@{}}+24.9 (92)\\[-1.5pt]\textcolor{black!60}{\scriptsize [13.4, 38.2]}\end{tabular} & \begin{tabular}[t]{@{}r@{}}+14.2 (62)\\[-1.5pt]\textcolor{black!60}{\scriptsize [9.0, 19.8]}\end{tabular} \\
\addlinespace[2.5pt]
Kimi & \begin{tabular}[t]{@{}r@{}}+36.4 (94)\\[-1.5pt]\textcolor{black!60}{\scriptsize [22.2, 51.6]}\end{tabular} & \begin{tabular}[t]{@{}r@{}}+29.7 (92)\\[-1.5pt]\textcolor{black!60}{\scriptsize [17.9, 43.2]}\end{tabular} & \begin{tabular}[t]{@{}r@{}}+55.0 (97)\\[-1.5pt]\textcolor{black!60}{\scriptsize [32.8, 72.8]}\end{tabular} & \begin{tabular}[t]{@{}r@{}}+20.3 (81)\\[-1.5pt]\textcolor{black!60}{\scriptsize [13.2, 28.6]}\end{tabular} \\
\addlinespace[2.5pt]
GPT & \begin{tabular}[t]{@{}r@{}}+46.6 (95)\\[-1.5pt]\textcolor{black!60}{\scriptsize [30.3, 61.9]}\end{tabular} & \begin{tabular}[t]{@{}r@{}}+38.5 (94)\\[-1.5pt]\textcolor{black!60}{\scriptsize [24.1, 53.6]}\end{tabular} & \begin{tabular}[t]{@{}r@{}}+79.3 (98)\\[-1.5pt]\textcolor{black!60}{\scriptsize [55.6, 88.4]}\end{tabular} & \begin{tabular}[t]{@{}r@{}}+21.3 (87)\\[-1.5pt]\textcolor{black!60}{\scriptsize [12.7, 31.5]}\end{tabular} \\
\bottomrule
\end{tabular}
\end{adjustbox}
\caption{Self-consistency signals on TAT-QA (695-question main split, T2 scorer). Cell format matches Table~\ref{tab:signals}.}
\label{tab:tatqa-signals}
\end{minipage}\hfill
\begin{minipage}[t]{0.48\textwidth}
\centering\small
\setlength{\tabcolsep}{4pt}
\begin{adjustbox}{max width=\linewidth}
\begin{tabular}{lrrrrr}
\toprule
Pair (L / R) & Both W & Only L & Only R & Both C & $\phi$ \\
\midrule
Qwen / DeepSeek & 59 & 29 & 34 & 573 & 0.600 \\
Qwen / GLM & 47 & 41 & 34 & 573 & 0.495 \\
Qwen / Kimi & 45 & 43 & 22 & 585 & 0.535 \\
Qwen / GPT & 46 & 42 & 24 & 583 & 0.534 \\
DeepSeek / GLM & 52 & 41 & 29 & 573 & 0.542 \\
DeepSeek / Kimi & 51 & 42 & 16 & 586 & 0.602 \\
DeepSeek / GPT & 50 & 43 & 20 & 582 & 0.571 \\
GLM / Kimi & 44 & 37 & 23 & 591 & 0.550 \\
GLM / GPT & 46 & 35 & 24 & 590 & 0.564 \\
Kimi / GPT & 49 & 18 & 21 & 607 & 0.684 \\
\bottomrule
\end{tabular}
\end{adjustbox}
\caption{Single-answer error co-occurrence on TAT-QA (695-question main split, T2 scorer).}
\label{tab:tatqa-errors}
\end{minipage}
\end{table*}
\begin{table*}[tbp]
\centering\small
\begin{adjustbox}{max width=\linewidth}
\begin{tabular}{lrrrrrrrrrrr}
\toprule
Model & $n$ & C$\rightarrow$C & C$\rightarrow$W & C$\rightarrow$$\varnothing$ & W$\rightarrow$C & W$\rightarrow$W & W$\rightarrow$$\varnothing$ & $\varnothing$$\rightarrow$C & $\varnothing$$\rightarrow$W & $\varnothing$$\rightarrow$$\varnothing$ & Fallback \\
\midrule
Qwen & 695 & 601 & 2 & 0 & 9 & 57 & 0 & 13 & 8 & 5 & 5 \\
DeepSeek & 695 & 583 & 2 & 2 & 11 & 72 & 0 & 6 & 9 & 10 & 12 \\
GLM & 695 & 597 & 3 & 4 & 7 & 48 & 0 & 26 & 1 & 9 & 13 \\
Kimi & 695 & 630 & 3 & 0 & 1 & 50 & 2 & 2 & 1 & 6 & 8 \\
GPT & 695 & 626 & 0 & 0 & 2 & 51 & 0 & 2 & 1 & 13 & 13 \\
\bottomrule
\end{tabular}
\end{adjustbox}
\caption{Full $3\times 3$ round-1 to round-2 discussion transitions on TAT-QA (695-question main split, T2 scorer).}
\label{tab:tatqa-transitions-full}
\end{table*}

\begin{table*}[tbp]
\centering\footnotesize
\renewcommand{\arraystretch}{0.86}
\setlength{\tabcolsep}{3pt}
\begin{adjustbox}{max width=\linewidth}
\begin{tabular}{lrrrr@{\;\;}lr@{\;\;}lr@{\;\;}l}
\toprule
Method & $\Delta$Acc. & $\Delta$Cost & Break-even $h$ & \multicolumn{6}{c}{$\Delta$NV [95\% CI]} \\
\cmidrule(lr){5-10}
 & (pt) & ($10^{-3}$ USD) & (USD/error) & \multicolumn{2}{c}{$k_{\mathrm{err}}=1$} & \multicolumn{2}{c}{$k_{\mathrm{err}}=5$} & \multicolumn{2}{c}{$k_{\mathrm{err}}=20$} \\
\midrule
\rowcolor{refbg}GLM single & +0.00 & +0.00 & ref. & 0 & (ref.) & 0 & (ref.) & 0 & (ref.) \\
GLM tie fallback & +0.14 & +0.86 & $>0.60$ & $-$0.3 & [$-$8.4, +7.8] & $-$0.1 & [$-$11.4, +11.2] & +0.8 & [$-$22.6, +24.2] \\
GLM plurality & +2.01 & +0.86 & $>0.043$ & +7.2 & [$-$0.3, +14.7] & +10.5 & [$-$0.1, +21.0] & +22.6 & [+0.8, +44.3] \\
Qwen tie fallback & $-$0.72 & $-$0.36 & $<0.050$ & $-$2.5 & [$-$12.3, +7.3] & $-$3.7 & [$-$17.4, +10.0] & $-$8.0 & [$-$36.5, +20.4] \\
DeepSeek tie fallback & $-$1.73 & $-$0.43 & $<0.025$ & $-$6.5 & [$-$16.3, +3.3] & $-$9.3 & [$-$23.0, +4.5] & $-$19.6 & [$-$48.1, +8.8] \\
\rowcolor{posbg}Kimi tie fallback & +3.02 & +5.50 & $>0.18$ & +6.6 & [$-$1.5, +14.7] & \textbf{+11.5} & \textbf{[+0.2, +22.8]} & +29.6 & [+6.2, +53.1] \\
\rowcolor{posbg}Kimi plurality & +3.74 & +5.50 & $>0.15$ & +9.5 & [+1.4, +18.1] & \textbf{+15.5} & \textbf{[+4.1, +27.6]} & +38.0 & [+14.5, +63.1] \\
GPT tie fallback & +1.87 & +4.36 & $>0.23$ & +3.1 & [$-$5.5, +11.7] & +6.1 & [$-$5.9, +18.2] & +17.4 & [$-$7.7, +42.4] \\
\rowcolor{posbg}GLM discussion & +2.88 & +2.70 & $>0.094$ & +8.8 & [+1.3, +16.9] & \textbf{+13.5} & \textbf{[+2.9, +24.7]} & +30.8 & [+9.0, +54.2] \\
\rowcolor{posbg}5-model plurality & +3.60 & +4.29 & $>0.12$ & +10.1 & [+2.6, +17.7] & \textbf{+15.9} & \textbf{[+5.4, +26.5]} & +37.5 & [+15.8, +59.3] \\
\midrule
P1 cascade & $-$0.58 & $-$0.42 & $<0.072$ & $-$1.9 & [$-$11.1, +6.8] & $-$2.8 & [$-$15.7, +9.3] & $-$6.3 & [$-$33.0, +18.8] \\
P2 cascade & +0.72 & $-$0.35 & always & +3.2 & [$-$6.0, +12.5] & +4.4 & [$-$8.5, +17.3] & +8.7 & [$-$18.0, +35.5] \\
P3 cascade & +0.43 & $-$0.35 & always & +2.1 & [$-$7.2, +11.3] & +2.8 & [$-$10.2, +15.7] & +5.4 & [$-$21.4, +32.1] \\
\rowcolor{posbg}S1 cascade & +2.30 & +1.09 & $>0.047$ & +8.1 & [+1.3, +15.0] & \textbf{+11.8} & \textbf{[+2.2, +21.5]} & +25.7 & [+5.6, +45.7] \\
Exploratory S2 & +1.01 & $-$0.33 & always & +4.4 & [$-$3.1, +11.3] & +6.0 & [$-$4.5, +15.7] & +12.0 & [$-$9.7, +32.2] \\
\bottomrule
\end{tabular}
\end{adjustbox}
\caption{Net value relative to GLM single on TAT-QA (695-question main split, T2 scorer, off-peak DeepSeek pricing). Same economic parameters as Table~\ref{tab:netvalue} ($d=0.9$, $V=\$0.40$ / 2.68 CNY); ``always'' marks methods that are both more accurate and cheaper than GLM single.}
\label{tab:tatqa-netvalue}
\end{table*}

\begin{table*}[tbp]
\begin{minipage}[t]{0.48\textwidth}
\centering\small
\setlength{\tabcolsep}{4pt}
\begin{adjustbox}{max width=\linewidth}
\begin{tabular}{llrrrrr}
\toprule
Model & Method & Correct & Acc. (\%) & Tie fb. & Cost & $\times$single \\
\midrule
Qwen & Single & 501 & 72.09 & -- & 0.09 & 1.00$\times$ \\
 & Vote & 514 & 73.96 & 74.24 & 0.27 & 2.92$\times$ \\
 & Discussion & 506 & 72.81 & -- & 0.60 & 6.37$\times$ \\
\midrule
DeepSeek & Single & 406 & 58.42 & -- & 0.09 & 1.00$\times$ \\
 & Vote & 407 & 58.56 & 58.71 & 0.20 & 2.24$\times$ \\
 & Discussion & 374 & 53.81 & -- & 0.37 & 4.18$\times$ \\
\midrule
\rowcolor{refbg}\textbf{GLM} & \textbf{Single} & \textbf{459} & \textbf{66.04} & -- & \textbf{0.63} & \textbf{1.00$\times$} \\
 & Vote & 455 & 65.47 & 65.90 & 1.49 & 2.37$\times$ \\
 & Discussion & 442 & 63.60 & -- & 3.33 & 5.29$\times$ \\
\midrule
Kimi & Single & 339 & 48.78 & -- & 2.43 & 1.00$\times$ \\
 & Vote & 342 & 49.21 & 49.21 & 6.13 & 2.52$\times$ \\
 & Discussion & 336 & 48.35 & -- & 10.86 & 4.47$\times$ \\
\midrule
GPT & Single & 343 & 49.35 & -- & 1.68 & 1.00$\times$ \\
 & Vote & 343 & 49.35 & 49.35 & 4.99 & 2.97$\times$ \\
 & Discussion & 336 & 48.35 & -- & 10.21 & 6.08$\times$ \\
\bottomrule
\end{tabular}
\end{adjustbox}
\caption{Fixed methods on the 695-question TAT-QA main split under strict T0 scoring (supplementary; cost in $10^{-3}$ USD; same off-peak pricing and calls as Table~\ref{tab:tatqa-fixed}). Per-question oracle (cheapest correct fixed method for each question): 624/695 (89.78\%).}
\label{tab:tatqa-fixed-t0}
\end{minipage}\hfill
\begin{minipage}[t]{0.48\textwidth}
\centering\small
\setlength{\tabcolsep}{4pt}
\begin{adjustbox}{max width=\linewidth}
\begin{tabular}{llrrrrr}
\toprule
Model & Method & Correct & Acc. (\%) & Tie fb. & Cost & $\times$single \\
\midrule
Qwen & Single & 611 & 87.41 & -- & 0.09 & 1.00$\times$ \\
 & Vote & 607 & 86.84 & 87.70 & 0.27 & 2.92$\times$ \\
 & Discussion & 626 & 89.56 & -- & 0.59 & 6.36$\times$ \\
\midrule
DeepSeek & Single & 606 & 86.70 & -- & 0.09 & 1.00$\times$ \\
 & Vote & 605 & 86.55 & 86.70 & 0.20 & 2.24$\times$ \\
 & Discussion & 606 & 86.70 & -- & 0.37 & 4.18$\times$ \\
\midrule
\rowcolor{refbg}\textbf{GLM} & \textbf{Single} & \textbf{615} & \textbf{87.98} & -- & \textbf{0.63} & \textbf{1.00$\times$} \\
 & Vote & 613 & 87.70 & 88.13 & 1.48 & 2.37$\times$ \\
 & Discussion & 635 & 90.84 & -- & 3.32 & 5.29$\times$ \\
\midrule
Kimi & Single & 629 & 89.99 & -- & 2.42 & 1.00$\times$ \\
 & Vote & 635 & 90.84 & 90.99 & 6.11 & 2.52$\times$ \\
 & Discussion & 634 & 90.70 & -- & 10.81 & 4.47$\times$ \\
\midrule
GPT & Single & 629 & 89.99 & -- & 1.68 & 1.00$\times$ \\
 & Vote & 630 & 90.13 & 90.13 & 5.00 & 2.97$\times$ \\
 & Discussion & 633 & 90.56 & -- & 10.23 & 6.08$\times$ \\
\bottomrule
\end{tabular}
\end{adjustbox}
\caption{Fixed methods on all 699 TAT-QA arithmetic test questions under T2 scoring (cost in $10^{-3}$ USD; missing censored runs counted wrong at zero cost). Per-question oracle (cheapest correct fixed method for each question): 671/699 (95.99\%).}
\label{tab:tatqa-fixed-full699}
\end{minipage}
\end{table*}
\paragraph{Main and sensitivity results.}
Under T2, single accuracy ranges from 86.62\% to 90.36\% (oracle 95.97\%). Five-model majority and plurality reach
88.06\% and 91.94\%, respectively. Tie-fallback changes accuracy by $-0.43$ to $+1.01$ pt relative to the first draw.
Discussion corrects $1$--$11$ wrong majorities. The GLM and Qwen round-2 net gains ($+26$ and $+20$ items)
include $26$ and $13$ no-majority-to-correct transitions (Tables~\ref{tab:tatqa-fixed},
\ref{tab:tatqa-vote-sensitivity} and \ref{tab:tatqa-transitions-full}).

\newpage
All 20 agreement-signal gaps are positive; M3 passes on 92.1--97.7\% of items with 49--76 accepted errors. The 699-item split and $2\times$ daytime DeepSeek billing preserve the T2 pass/fail decisions (Tables~\ref{tab:tatqa-signals}, \ref{tab:tatqa-routes} and \ref{tab:tatqa-routes-sensitivity}). At the base error cost, P1 is $-\$2.82$ per 1,000 questions, but P1--P3 and S2 all have intervals spanning zero (Table~\ref{tab:tatqa-netvalue}).

\paragraph{Artifact.}
The TAT-QA reproducibility materials include \codeid{tatqa_scorer.py} (SHA-256 \codeid{5578608a...cacf}), \codeid{test_arithmetic.jsonl} (\codeid{aa7ffa68...1486}), 34,884 call logs, the audit CSV and scripts reproducing Tables~\ref{tab:tatqa-fixed}--\ref{tab:tatqa-fixed-full699}.

\endgroup

\end{document}